\documentclass[12pt]{article}

\usepackage[margin=1in]{geometry}
\usepackage[T1]{fontenc}
\usepackage{amsmath,amsthm,amssymb}
\usepackage{mathtools}
\usepackage{array}
\usepackage{booktabs}
\usepackage{algorithm}
\usepackage{algpseudocodex}
\usepackage{float}
\usepackage{bbm}
\usepackage{xcolor}
\usepackage{enumitem}
\usepackage{url}
\usepackage[normalem]{ulem}
\usepackage{stmaryrd}
\usepackage{mleftright}
\usepackage{adjustbox}
\usepackage{graphicx}
\usepackage{subcaption}
\usepackage{tikz}
\usetikzlibrary{calc}
\usepackage{pgfplots}
\pgfplotsset{compat=1.18}
\usetikzlibrary{positioning}
\usetikzlibrary{arrows.meta}
\usetikzlibrary{backgrounds}
\usepgfplotslibrary{patchplots}
\usepgfplotslibrary{fillbetween}
\pgfplotsset{%
    layers/standard/.define layer set={%
        background,axis background,axis grid,axis ticks,axis lines,axis tick labels,pre main,main,axis descriptions,axis foreground%
    }{
        grid style={/pgfplots/on layer=axis grid},%
        tick style={/pgfplots/on layer=axis ticks},%
        axis line style={/pgfplots/on layer=axis lines},%
        label style={/pgfplots/on layer=axis descriptions},%
        legend style={/pgfplots/on layer=axis descriptions},%
        title style={/pgfplots/on layer=axis descriptions},%
        colorbar style={/pgfplots/on layer=axis descriptions},%
        ticklabel style={/pgfplots/on layer=axis tick labels},%
        axis background@ style={/pgfplots/on layer=axis background},%
        3d box foreground style={/pgfplots/on layer=axis foreground},%
    },
}
\usepackage[round]{natbib}
\usepackage{aliascnt}
\usepackage[colorlinks=true, linkcolor=blue!60, citecolor=blue!60, urlcolor=blue!60]{hyperref}
\usepackage{cleveref}
\crefname{subsection}{section}{sections}
\Crefname{subsection}{Section}{Sections}

\DeclareMathOperator*{\argmax}{argmax}
\newcommand{\ind}[1]{\mathbf{1}\mleft[#1\mright]}

\newcommand{\sharedthm}[3]{%
  \newaliascnt{#1}{theorem}%
  \newtheorem{#1}[#1]{#2}%
  \aliascntresetthe{#1}%
  \crefname{#1}{#3}{#3s}%
  \Crefname{#1}{#2}{#2s}}

\theoremstyle{plain}
\newtheorem{theorem}{Theorem}[section]
\sharedthm{proposition}{Proposition}{proposition}
\sharedthm{corollary}{Corollary}{corollary}
\sharedthm{lemma}{Lemma}{lemma}

\theoremstyle{definition}
\sharedthm{remark}{Remark}{remark}
\sharedthm{example}{Example}{example}
\sharedthm{definition}{Definition}{definition}
\sharedthm{assumption}{Assumption}{assumption}
\sharedthm{model}{Model}{model}

\crefname{conjecture}{conjecture}{conjectures}
\Crefname{conjecture}{Conjecture}{Conjectures}

\date{}

\begin{document}
\title{ Noise Features as a Regularization Mechanism in Random Forests: A Population Analysis of Tree Complexity and MDI}
\author{%
  Florian Soonaye \quad Rafael Pinot \quad Erwan Scornet \\[0.5em]
  \normalsize Sorbonne Universit\'e, Universit\'e Paris Cit\'e, CNRS, \\
  \normalsize Laboratoire de Probabilit\'es, Statistique et Mod\'elisation, LPSM, Paris, France%
}
\maketitle

\begin{abstract}%
  Recent works have empirically shown improved predictive performance when random forests are trained on feature sets augmented with independent noise variables.
  In this paper, we provide a theoretical analysis of this paradoxical phenomenon for the population version of Breiman's random forest, assuming that the data distribution follows a linear regression model.
  We explain the improved performance via the implicit regularization at work when adding noise features, in conjunction with the initial feature subsampling mechanism inside random forests.
  First, we prove that tree complexity decreases  in random forests when input noise features are added to the input, thus establishing rigorously a regularization phenomenon. Second, we study the Mean Decrease in Impurity (MDI), a well-known tree-based variable importance measure, which corresponds to the variance explained by random forests. We prove that in some extreme cases, the MDI of the strongest input variable decreases, thus showing in another manner the regularization phenomenon. Our analysis is based on the fact that tree complexity and MDI can be modeled using Markov chains and branching processes, well-studied stochastic processes.
  A by-product of our analysis shows that adding noise variables to the input can help detect features with positive but low predictive strength.
  Experiments validate our theoretical analysis outside linear models, and show that adding noise features can help predictive performance on noisy real-world data sets.
\end{abstract}

\section{Introduction}\label{sec:introduction}

Random forests \citep{breiman2001random} are among the most widely used machine learning methods.
They perform well across many domains and work `off-the-shelf', with little hyperparameter tuning.
They are easily parallelizable, versatile enough to handle both classification and regression tasks and succeed in high-dimensional contexts.
In an extensive empirical survey covering 77 regression methods, \citet{fernandez2019regression} rank random forests among the best-performing approaches.
Random forests have had practical success in chemoinformatics \citep{svetnik2003random}, bioinformatics \citep{diaz2006gene}, ecology \citep{prasad2006newer, cutler2007random},  genetics \citep{goldstein2011random}, genomics \citep{qi2012random}, econometrics \citep{varian2014big}, finance \citep{khaidem2016predicting} and product recommendation \citep{sorokina2016amazon}.

In essence, random forests \citep[][]{breiman2001random} consist of independent and randomized CART \citep[a specific decision tree algorithm, see][]{breiman1984cart}, each trained on a different sample of the training dataset, whose predictions are then aggregated.
Random forests thus belong to the family of ensemble methods \citep{dietterich2000ensemble}.
Some fundamental ideas behind  random forests (selecting features at each node, aggregating many trees) can be found in the early work of \citet{kwok1988multiple}.
The development of random forests was influenced by the random subspace method of \citet{ho1995random}, the spatial feature selection of \citet{amit1997shape} and the random split selection of \citet{dietterich2000experimental}.

Despite more than two decades of empirical success, their theoretical properties are not yet fully understood.
This stems largely from the black-box nature of the algorithm, which combines multiple sources of randomization and a data-dependent split criterion in ways that are mathematically challenging to analyze.
A first line of work has sidestepped these difficulties by analyzing simplified models, mainly purely random forests, whose partitions do not depend on the training set \citep{biau2008consistency, biau2012analysis, arlot2014analysis, klusowski2021sharp}.
This has resulted in a notable gap between theory and practice.
A second line of work studies the convergence of procedures closer to Breiman's original algorithm \citep{scornet2015consistency, wager2018estimation, klusowski2024large}.
This line of research is active rather than settled, and we refer to \citet{biau2016random} and \citet{scornet2026} for recent surveys on the theoretical properties of random forests.

A different strand of the literature does not ask whether random forests converge, but rather how their randomness  helps at finite sample size.
Randomness in a forest arises from two distinct sources: each tree is grown on a bootstrap sample of the data, and at each node, only a random subset of \(\texttt{mtry}\) input features is eligible for splitting.
Despite being the distinguishing feature of random forests, \(\texttt{mtry}\) remains understudied \citep{biau2016random, probst2019hyperparameters}.
More recently, \citet{mentch2020randomization} argue that feature subsampling acts as an implicit regularizer.
They find that the optimal value of \(\texttt{mtry}\) is positively correlated with the signal-to-noise ratio (SNR): for low SNR, that is when the noise dominates, small values of \texttt{mtry}, which correspond to high randomization, should be preferred \citep[see also][]{liu2025randomization}.
Similarly, when subsampling without replacement is used in lieu of bootstrap, subsamples of small sizes should be preferred for low SNR \citep[see][]{duroux2018impact, klusowski2021sharp}.

Beyond data  and feature subsampling, it is natural to ask which other sources of randomness regularize the forest.
Adding features that carry no signal in the original input vector is another randomization mechanism and precisely the one studied in this paper.
Our starting point is the work of \citet{mentch2022getting}, who empirically observe
that degrading the design in this way can improve predictive accuracy of random forests, particularly in low signal-to-noise settings. They argue informally that noise features make each original feature less often eligible at a node, since at each node, \(\texttt{mtry}\) variables are selected among the augmented feature set. In this way, adding noise features seems to act as lowering  \(\texttt{mtry}\). The theoretical analysis of \citet{mentch2022getting} relies on linear predictors. Thus, no regularization effect associated with adding noise features has yet been proved for random forests.
A natural way to demonstrate such regularization is to analyse how tree complexity (measured via tree depth or number of leaves) varies when noise features are added as inputs.

The Mean Decrease in Impurity (MDI, see \citealp{breiman2003mdi}) offers another way to quantify the regularization induced by noise features, beyond the structure of the tree.
Indeed, in additive regression models, the MDI of a feature converges, as the depth grows, to the variance explained by this feature \citep{scornet2023trees}.
If noise features regularize a tree, a tree of fixed depth should explain less of this variance, and thus the MDI in the presence of noise variables should be reduced.
In this paper, we quantify the reduction of tree complexity and MDI in random forests as a function of the depth, \(\texttt{mtry}\) and the number of noise features.

Our analysis also sheds light on an interesting consequence of adding noise variables to the input.
In this setting, each original feature is eligible less often, and thus a weak original feature meets fewer stronger competitors. A weak original feature therefore has better chances of being split \citep{louppe2013understanding}.
Our MDI analysis shows that noise features can inflate the MDI of a weak original feature in shallow trees, thus decreasing the masking effects by which stronger features prevent a weaker one from being selected \citep{louppe2013understanding, louppe2014understanding}.

\subsection{Contributions}\label{subsec:contributions}

Throughout the paper, we study the regularization properties induced by the addition of independent input noise features in random forests.
As such ensemble methods are notoriously difficult to analyze because of their data-dependent split criterion, we resort to their theoretical counterpart, the so-called population random forests, already studied in \citet{louppe2013understanding}, \citet{scornet2015consistency}, \citet{ishwaran2015effect}, and \citet{elie-dit-cosaque_random_2022}.
More specifically, the regularization phenomenon arises from the interaction between noise augmentation and feature subsampling: for a fixed value of $\texttt{mtry}$, adding noise features changes the distribution of eligible signal variables.  We start by
deriving the full distribution of the eligible set under feature subsampling, which formalizes an observation of \citet{hastie2009ElementsStatisticalLearning}.
Our main contributions, detailed below, assume a linear regression model with independent and uniform features, a well-established framework in the theoretical literature on random forests \citep{biau2012analysis, ishwaran2015effect, scornet2023trees}.
\begin{itemize}
  \item
    We define noisy RF (resp. noisy CART) as the population RF (resp. population CART used in RF with feature subsampling) trained on the original feature set augmented with noise variables. We formalize how the complexity of noisy CART in noisy RF can be measured in the presence of noise variables. We prove that a tree grown with noise features and feature subsampling (via $\texttt{mtry}$) has fewer effective leaves (see the definition of $L_k$ in \Cref{sec:noisy_tree_complexity}), compared with a tree of the same depth grown on the signal features alone. This is the first result showing that adding input noise features regularizes population random forests.
  \item In the rest of the paper, we study the expectation of MDI of a noisy CART, with respect to the randomness of CART construction (via feature subsampling). This expectation corresponds to the MDI of an infinite forest (a forest whose number of trees tends to infinity), which models the behavior of the MDI of a forest with a large number of trees.

    \item When $\texttt{mtry} = 1$, we establish the first closed-form expression of the expected MDI of a noisy CART with continuous features at any depth (\Cref{sec:data_independent_case}).
    We show that a tree grown with noise features carries the expected MDI of a shallower tree grown on the signal features alone.
    This shows that, in terms of MDI computed via random forests, there is no benefit in adding noise features when there is no feature competition ($\texttt{mtry}=1$).
  \item
    We show that, along any branch, the split counts of the signal features form a Markov chain (\Cref{subsec:markov_chain}).
    Its transition kernel separates feature subsampling from the competition between signal features, and may be of independent interest for the analysis of random forests.
  \item
    Based on this connection to Markov chains, we establish upper and lower bounds on the expected MDI of every signal feature for any value of \(\texttt{mtry}\) (\Cref{subsec:bounds}).
    We prove that these bounds are tight: they cannot be improved without further assumptions on the model.
    Using these bounds, we prove that a regularization phenomenon (a reduction of the expectation of MDI) occurs when noise variables are added to the inputs. When the number of noise variables is allowed to tend to infinity, we prove that our lower and upper bounds match, which yields the exact asymptotic behavior of MDI.
    More precisely, in this setting, the expected MDI of every signal feature grows linearly with the depth, with a slope that depends on the corresponding model coefficient. Thus, even when numerous noise variables are added to the model, the expected MDIs of signal features are still correctly ordered (with respect to the magnitude of linear model coefficients).
  \item
    We show that noise features can inflate the expected MDI of a weak signal feature in random forests composed of shallow trees (\Cref{subsec:noisy_tree_vs_signal_only_tree}). Thus noise features can be used to dampen masking effects in random forests, thereby helping to identify all variables (even weakly) associated with the output.

  \item
    In \Cref{sec:simulations}, we validate our theory with numerical experiments on linear/nonlinear models and real-world datasets, following the empirical analysis developed in \citet{mentch2022getting}.
    We observe that noise features improve accuracy of random forests mostly at low SNR.
    This is the behavior expected from a regularization mechanism, which suggests that the regularization we prove for linear models also holds beyond them.
\end{itemize}

The remainder of this paper is laid out as follows.
\Cref{sec:theoretical_framework} recalls the construction of theoretical CART and random forests, together with the definition of MDI.
In \Cref{sec:noisy_trees}, we introduce the linear model, define noisy CART, noisy random forests, and establish results on tree complexity in this setting. In
\Cref{sec:mdi_analysis}, we study the expected MDI computed with noisy random forests.
Finally, \Cref{sec:simulations} illustrates our theoretical findings on both simulated and real data. Proofs and technical details are postponed to the appendices.

\subsection{Related work}\label{subsec:related_work}

\paragraph{Theory of random forests.}
A first line of work analyzes models whose partitions do not depend on the training set, mainly purely random forests, together with other tractable variants such as random survival forests \citep{ishwaran2010consistency} and online forests \citep{denil2013consistency, denil2014narrowing}.
For these models, consistency and rates of convergence are now well understood \citep{biau2008consistency, biau2012analysis, genuer2012consistency, arlot2014analysis, klusowski2021sharp}.
A second line of work targets procedures closer to the one used in practice.
\citet{scornet2015consistency} proved the consistency of Breiman's forests for additive regression models with trees that are not fully grown, and rates of convergence for CART and its ensembles were later obtained by \citet{klusowski2024large}.
Besides convergence, \citet{mentch2016quantifying} and \citet{wager2018estimation} established the asymptotic normality of random forest predictions.

\paragraph{Mean decrease in impurity.} Mean Decrease in Impurity \citep[MDI, see][]{breiman2003mdi} is a variable importance measure that can be computed only via tree-based methods.
In a decision tree, the MDI of a feature sums the impurity decreases of all splits performed along this feature.
It is computed during training at low cost, and is therefore widely used in practice despite well-documented limitations \citep{strobl2007bias, nicodemus2009predictor, nicodemus2011stability, boulesteix2012note, li2019debiased, zhou2021unbiased, scornet2023trees}.
We refer to \citet{scornet2026} for an in-depth review of this literature.
\citet{louppe2013understanding} derived the first exact expression of the population MDI, for totally randomized trees grown to full depth on categorical features.
\citet{louppe2014understanding} extends this decomposition, and \citet{sutera2021global} connects it to Shapley values.
\citet{scornet2023trees} considers instead continuous features in a regression setting.
For additive models, the population MDI of a theoretical CART converges, as the depth grows, to the variance of the corresponding component of the regression function.
On the empirical side, the MDI is biased towards features with many potential split points \citep{breiman1984cart, strobl2007bias}.
Even a feature independent of the output, whose population MDI is zero, receives a positive empirical MDI \citep{li2019debiased, zhou2021unbiased}.
This last bias grows as the tree gets deeper \citep{li2019debiased}.

\paragraph{Randomization as regularization.}
\citet{mentch2020randomization} draw a parallel between \(\texttt{mtry}\) and the shrinkage penalty \(\lambda\) of Lasso \citep{tibshirani96regression} or ridge \citep{hoerl1970ridge} in linear models.
They also show that this randomization reduces the degrees of freedom \citep{efron1986biased, tibshirani2015degrees} of the fitted predictor.
\citet{curth2024random} trace the self-regularizing behavior of tree ensembles back to the randomization used in their construction.
\citet{chi2022upper} further emphasize the influence of \(\texttt{mtry}\) in high-dimensional settings.

\paragraph{Noise injection and feature selection.}
\citet{bishop1995tikhonov} shows that training with additive noise on the inputs is equivalent to ridge regularization \citep{hoerl1970ridge}.
Dropout training \citep{srivastava2014dropout} instead applies a stochastic binary mask to the inputs, and yields an adaptive form of $L_2$ regularization \citep{wager2013dropout}.
These methods, however, perturb the informative features themselves.
In contrast, the augmentation of \citet{mentch2022getting}, which we further study here, leaves the original features untouched and only adds noise variables.
This runs against the common practice of  feature selection \citep{guyon2003introduction}, the process of identifying and removing irrelevant or redundant variables before training, which is a standard preprocessing step in applied machine learning \citep{dotto2017preprocessing,ahmad2019preprocessing}.
A common view is that a predictor learned on irrelevant variables will use that information on new data and generalize poorly \citep{chandrashekar2014survey}.
We prove instead that adding noise variables in random forests can act as a regularizer via feature subsampling.
Our experiments support that this regularization can improve predictive performance.

\section{Theoretical framework}\label{sec:theoretical_framework}
We consider a standard regression setting where observations are distributed as the generic pair \((\mathbf{X}, Y)\), where \(\mathbf{X} = (X^{(1)},\dots,X^{(d)}) \in  [0,1]^d\), and \(Y \in \mathbb{R}\) with \(\mathbb{E}[Y^2] < \infty\).
For any \(\mathbf{x} \in [0,1]^d\), our aim is to estimate the regression function \(m : [0,1]^d \to \mathbb{R}\), defined as \(m(\mathbf{x}) = \mathbb{E}[Y \mid \mathbf{X} = \mathbf{x}]\).

Throughout this paper, we study the  theoretical Breiman random forests, which average theoretical CART \citep{breiman1984cart}, following the framework of
\citet{louppe2013understanding}, \citet{scornet2015consistency}, \citet{ishwaran2015effect}, and \citet{elie-dit-cosaque_random_2022}.
Theoretical CART are built from the true distribution of \((\mathbf{X}, Y)\) rather than a finite sample.
At each node, they select the split that most reduces the true conditional variance of \(Y\) given \(\mathbf{X}\), a population impurity criterion which is nothing but the infinite-sample counterpart of the empirical criterion used in practice in standard CART. Thus, empirical CART can be seen as an estimated version of theoretical CART.
Studying theoretical CART is thus a first necessary step to understand the behavior of the more complex empirical CART used in practice (see \Cref{app:empirical} for details about the empirical procedure).

\begin{figure}[hbtp]
  \centering
  \adjustbox{max width=\linewidth}{\vspace{0.2cm}
\begin{tikzpicture}[scale=5.5, baseline=(current bounding box.center)]
  \draw[thick] (0,0) rectangle (1,1);

  \draw[thick, blue!25, line width=2pt] (0.45,0) -- (0.45,1);
  \draw[thick, red!25, line width=2pt] (0,0.3) -- (0.45,0.3);
  \draw[thick, green!25, line width=2pt] (0.75,0) -- (0.75,1);

  \node[font=\small, font=\bfseries] at (0.10,0.06) {$(2,0)$};
  \node[font=\small, font=\bfseries] at (0.10,0.93) {$(2,1)$};
  \node[font=\small, font=\bfseries] at (0.55,0.93) {$(2,2)$};
  \node[font=\small, font=\bfseries] at (0.85,0.93) {$(2,3)$};

  \node[below, font=\small] at (0.5,-0.1) {$X^{(1)}$};
  \node[left, font=\small] at (-0.1,0.5) {$X^{(2)}$};

  \node[below, font=\scriptsize] at (0.45,-0.01) {$0.45$};
  \node[left, font=\scriptsize] at (-0.01,0.3) {$0.3$};
  \node[below, font=\scriptsize] at (0.75,-0.01) {$0.75$};

  \node[below left, font=\scriptsize] at (0,-0.01) {$0$};
  \node[above left, font=\scriptsize] at (-0.01,1.01) {$1$};
  \node[below right, font=\scriptsize] at (1.01,-0.01) {$1$};
\end{tikzpicture}
\hspace{0.5cm}
\begin{tikzpicture}[
    level 1/.style={sibling distance=4cm, level distance=1.6cm},
    level 2/.style={sibling distance=2.2cm, level distance=1.6cm},
    every node/.style = {shape=rectangle, rounded corners, draw, align=center, font=\small, minimum width=1cm},
    baseline=(current bounding box.center)
  ]

  \node[fill=blue!25] {$X^{(1)} \leq 0.45$}
  child { node[fill=red!25] {$X^{(2)} \leq 0.3$}
    child { node[fill=gray!10] {$(2,0)$} }
    child { node[fill=gray!10] {$(2,1)$} }
  }
  child { node[fill=green!25] {$X^{(1)} \leq 0.75$}
    child { node[fill=gray!10] {$(2,2)$} }
    child { node[fill=gray!10] {$(2,3)$} }
  };

  \path[every node/.style={font=\scriptsize}]
  (-2,-0.8) node {Yes}
  (2,-0.8) node {No}
  (-3.1,-2.4) node {Yes}
  (-0.9,-2.4) node {No}
  (0.9,-2.4) node {Yes}
  (3.1,-2.4) node {No};

\end{tikzpicture}}
  \caption{A decision tree of depth \(K=2\) in dimension \(d=2\). Left: the feature space partition. Right: the corresponding decision tree.}
  \label{fig:cart_illustration}
\end{figure}
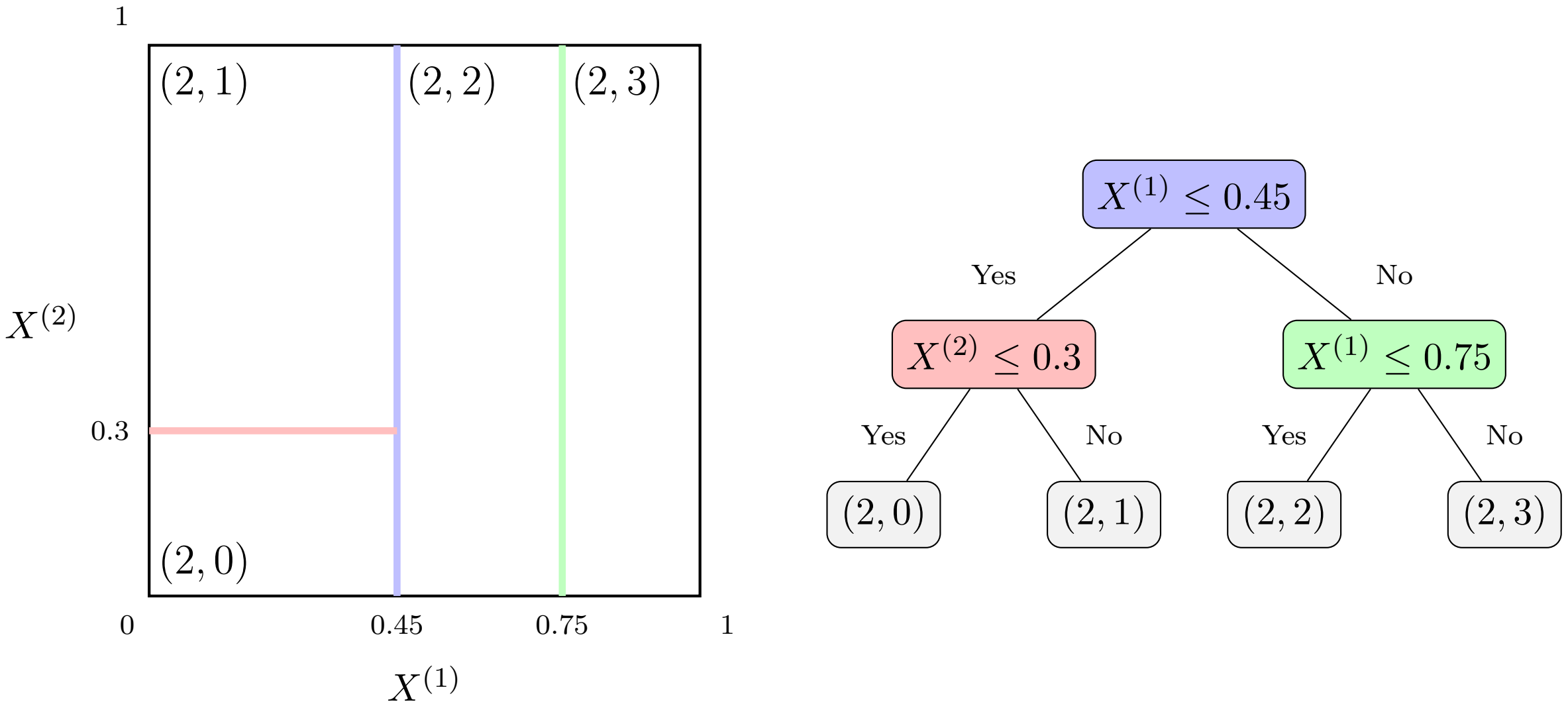

\paragraph{Decision Trees.} Classification and Regression Trees (CART), as introduced by \citet{breiman1984cart}, constitute the fundamental building blocks of random forests \citep{breiman2001random}.
CART are constructed recursively as follows.
Each node is associated with a cell\footnote{We will use the terms node and cell interchangeably throughout this paper.}, that is, a hyper-rectangle included in the feature space \([0,1]^d\).
Starting from the root node \([0,1]^d\), each node is split into two subcells following a split criterion.
The recursive process continues on the two newly created children, and stops when a stopping criterion is met.
This process creates a partition of the feature space, as illustrated in \Cref{fig:cart_illustration}.

\paragraph{Split criterion.}
The split criterion in CART is based on a notion of impurity, a function that associates an impurity score to any given cell.
In this paper, we measure the impurity in a cell $A$ as the conditional variance $\mathbb{V}(Y \mid \mathbf{X} \in A)$, a  standard choice for regression trees.
At each node, the CART algorithm seeks the split that maximizes the impurity reduction between the given  node and its children, among the set of feasible splits, as defined below.
Note that the CART-split criterion is greedy: it only accounts for the impurity reduction at the current node, and ignores the consequences of the split for the deeper nodes of the tree.

\begin{definition}[Set of feasible splits]\label{def:splits_set}
  Let \(d \in \mathbb{N}^{*}\) and \(A = \prod_{j = 1}^{d} [a^{j}, b^{j}] \subseteq [0,1]^{d}\) be a generic hyper-rectangular cell.
  A \emph{split} within \(A\) is a pair \((j,z)\), where \(j \in \{1,\ldots,d\}\) specifies the dimension and \(z \in [a^{j}, b^{j}]\) indicates the cut position along the \(j\)-th coordinate within the boundaries of \(A\).
  Let \(S \subset \{1, \dots, d\}\) be a subset of input variables.
  We call
  \[
    \mathcal{C}_{A}(S) = \bigsqcup_{j \in  S} \{(j,z) : z \in [a^{j}, b^{j}]\}
  \]
  the set of feasible splits in \(A\) along the variables in \(S\).
  We denote by \(\mathcal{C}_A = \mathcal{C}_{A}(\{1,\dots,d\})\) the set of all feasible splits in cell \(A\) along all the input variables.
\end{definition}
For any cell \(A\), for any candidate split \((j,z) \in \mathcal{C}_A\), the CART-split criterion is defined as
\begin{align} \label{eq:var_red}
  L_A(j, z) = \mathbb{V}(Y \mid \mathbf{X} \in A) & - \mathbb{P}(X^{(j)} < z \mid \mathbf{X} \in A) \mathbb{V}(Y \mid X^{(j)} < z, \mathbf{X} \in A) \nonumber \\
  & - \mathbb{P}(X^{(j)} \geq z \mid \mathbf{X} \in A) \mathbb{V}(Y \mid X^{(j)} \geq z, \mathbf{X} \in A).
\end{align}
The optimal split for each cell \(A\) in a theoretical CART is determined by maximizing \(L_A(j, z)\) over \(\mathcal{C}_A\), that is
\begin{equation}\label{eq:cart_split_criterion}
  (j^{\star}_{A}, z^{\star}_{A}) \in \argmax_{(j,z) \in \mathcal{C}_A} L_A(j, z).
\end{equation}
Throughout the paper, we denote by $\mathcal{T}$ a theoretical CART.

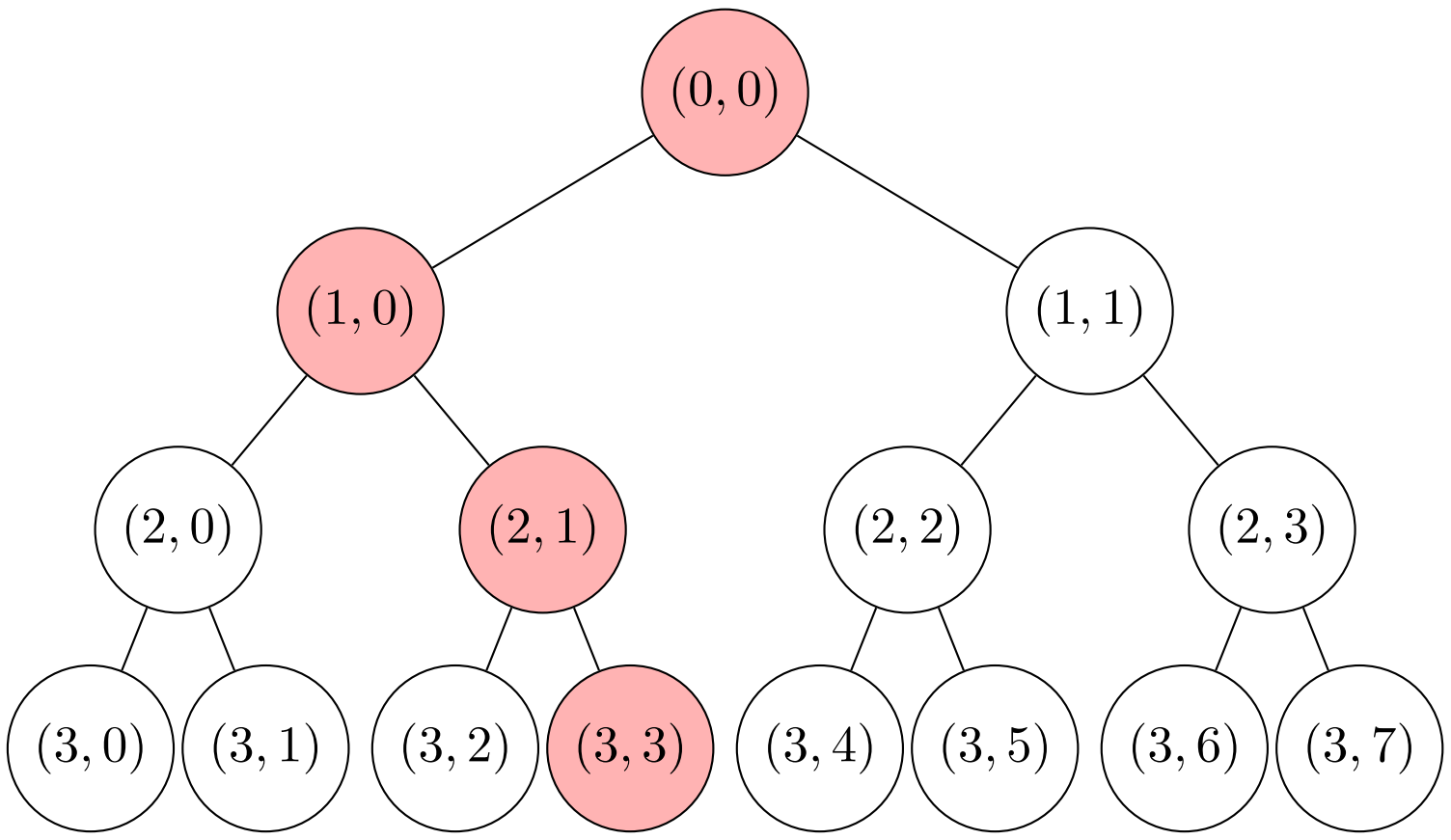
\begin{figure}[htbp]
  \centering
  \begin{tikzpicture}[
        level distance=1.5cm,
        level 1/.style={sibling distance=5cm},
        level 2/.style={sibling distance=2.5cm},
        level 3/.style={sibling distance=1.2cm},
        every node/.style={circle, draw, minimum size=0.5cm, font=\footnotesize, inner sep=3pt},
        highlighted/.style={circle, draw, fill=red!30, minimum size=0.6cm, font=\footnotesize, inner sep=3pt},
        path/.style={draw, red, very thick, behind path}
    ]
    \node[highlighted] {$(0,0)$}
    child {
            node[highlighted] {$(1,0)$}
            child {
                    node {$(2,0)$}
                    child {node {$(3,0)$}}
                    child {node {$(3,1)$}}
                }
            child {
                    node[highlighted] {$(2,1)$}
                    child {node {$(3,2)$}}
                    child {node[highlighted] {$(3,3)$}}
                }
        }
    child {
            node {$(1,1)$}
            child {
                    node {$(2,2)$}
                    child {node {$(3,4)$}}
                    child {node {$(3,5)$}}
                }
            child {
                    node {$(2,3)$}
                    child {node {$(3,6)$}}
                    child {node {$(3,7)$}}
                }
        };
\end{tikzpicture}
  \caption{A complete binary tree of depth 3. Highlighted nodes are the ancestors \(\tau_{(3,3)}(m)\), \(m \in \{0,\dots,3\}\), of the leaf \((3,3)\).}
  \label{fig:binary_tree_example}
\end{figure}

\paragraph{Tree structure.}
The construction of a theoretical tree is not based on any empirical data. Therefore, standard stopping rules, such as a minimum number of observations per leaf, cannot be applied to stop the construction of a theoretical tree. We use instead the tree depth, which is data-independent. More precisely,
for any \(K \in  \mathbb{N}\), let \(\mathcal{T}_K\) be the truncation of \(\mathcal{T}\) at depth \(K\).
Such a tree is thus a complete binary tree of depth \(K\).
We define
\[
  \mathcal{N}_{K} = \{(k,\ell) : 0 \leq k \leq K, \; 0\leq \ell \leq 2^{k}-1\},
\]
to be the set of nodes in \(\mathcal{T}_{K}\).
We write \(\mathcal{N} = \bigcup_{K \geq 0} \mathcal{N}_K\) for the full set of nodes of \(\mathcal{T}\).
In this indexing, \(k\) is the depth of the node, and \(\ell\) is its position at depth \(k\) numbered from left to right.
A node \((k,\ell)\) has left child \((k+1,2\ell)\) and right child \((k+1,2\ell+1)\), as illustrated in \Cref{fig:binary_tree_example}.
For any node \((k,\ell) \in \mathcal{N}_K\) and any \(m \in \{0,\dots,k\}\), we denote by \(\tau_{(k,\ell)}(m)\) the ancestor of \((k,\ell)\) at depth \(m\), formally defined in \Cref{app:notation}.

\paragraph{Random forests.}
Breiman's random forests \citep[][]{breiman2001random}, the most widely used random forest algorithm, randomize tree construction in two different manners:
\emph{data resampling via bootstrap} prior to each tree construction, and \emph{feature subsampling}, which operates in each node of each tree.
Since theoretical CART are not based on any data, we do not consider any data resampling mechanism in our analysis.
Thus, the randomization at work in theoretical random forests is solely based on feature subsampling, which we describe below.
Let \(\texttt{mtry} \in \{1,\dots,d\}\).
At each node \((k,\ell)\), the algorithm draws without replacement \(\texttt{mtry}\) candidate variables from the \(d\) original features.
The resulting subset is denoted \(\mathcal{M}_{\texttt{try}}(k,\ell) \subseteq \{1,\ldots,d\}\).
A variable is said to be eligible in a node $(k, \ell)$ if its index belongs to \(\mathcal{M}_{\texttt{try}}(k,\ell)\).
In a theoretical random forest, the CART-split criterion in any node $(k, \ell)$ is thus maximized only over all feasible splits on eligible variables, that is
\begin{equation}\label{eq:cart_split_criterion_mtry}
  (j^{\star}_{(k, \ell)}, z^{\star}_{(k, \ell)}) \in \argmax_{(j,z) \in \mathcal{C}_A(\mathcal{M}_{\texttt{try}}(k, \ell))} L_A(j, z),
\end{equation}
where \(A \subseteq [0,1]^{d}\) is the cell associated with node \((k, \ell)\).
The parameter \(\texttt{mtry}\) typically defaults to \(\lceil d/3 \rceil\) in regression settings \citep[][]{breiman2001random}.
As above, the tree construction is stopped at level $K$.
We call such a tree a theoretical CART and denote it by $\mathcal{T}_K$. Note that by taking $\texttt{mtry}=d$, we retrieve the first construction, where splits are optimized along all directions.

\paragraph{Mean Decrease in Impurity.}

One popular feature of random forests is their built-in variable importance measures which quantify each input variable's contribution to  predictions. Such measures are particularly interesting to explain the predictions of black-box models, such as random forests, a prerequisite for their deployment in high-stakes application domains.
One variable importance measure is specific to random forests, the Mean Decrease in Impurity (MDI) introduced by \citet{breiman2003mdi}. The MDI in a tree is computed as the total reduction in node impurity due to the splits along a given variable. Its definition can be extended to our population framework \citep[see also][]{louppe2013understanding}.
\begin{definition}[Population MDI]\label{def:population_mdi}
  Let \(j \in \{1,\dots,d\}\).
  For a theoretical CART \(\mathcal{T}\), the population MDI of \(X^{(j)}\) computed with the tree $\mathcal{T}$ is defined as
  \begin{equation}\label{eq:population_mdi}
    \operatorname{MDI}_{\mathcal{T}}(X^{(j)}) = \sum_{\substack{(k,\ell) \in \mathcal{N} \\ j^{\star}_{(k, \ell)} = j}} \mathbb{P}(\mathbf{X} \in A_{(k,\ell)})\, L_{A_{(k,\ell)}}(j^{\star}_{(k,\ell)}, z^{\star}_{(k,\ell)}),
  \end{equation}
  where \(A_{(k, \ell)}\) and \((j^{\star}_{(k, \ell)}, z^{\star}_{(k, \ell)})\) are, respectively, the cell and the chosen split associated with node \((k, \ell)\).
  For a tree \(\mathcal{T}_K\) truncated at depth \(K\), the sum runs over the split nodes \(\mathcal{N}_{K-1}\) instead of \(\mathcal{N}\).
\end{definition}

A theoretical random forest averages \(M\) theoretical CART \(\mathcal{T}_{1},\dots,\mathcal{T}_{M}\), built with independent draws of the eligible sets, and its MDI of \(X^{(j)}\) is the average \(\frac{1}{M}\sum_{m=1}^{M}\operatorname{MDI}_{\mathcal{T}_{m}}(X^{(j)})\), which is bounded by \(\mathbb{V}(Y)\).
Hence, by the strong law of large numbers, this average converges almost surely to \(\mathbb{E}[\operatorname{MDI}_{\mathcal{T}}(X^{(j)})]\) as \(M \to \infty\), where the expectation is taken over the eligible sets.
The expected MDI of a single theoretical CART is therefore the MDI of an infinite forest, and it is the quantity we study in the rest of the paper.

\section{Noisy random forests}\label{sec:noisy_trees}

Properties of noise features in random forests have previously been investigated \citep{louppe2013understanding,ishwaran2015effect}.
Yet \citet{mentch2022getting} are among the first to augment the original feature space with additional noise features to potentially achieve better predictive accuracy.
This observation suggests that added noise features act as regularizers.
To understand this phenomenon, we track how noise features affect the splits and the tree structure.
In \Cref{subsec:noisy_framework}, we rigorously define noisy CART and noisy RF in our population framework and state the linear model used in the rest of the paper.
In \Cref{subsec:cart_split_noise}, we establish properties of the CART-split criterion in the presence of noise variables, which will be used in \Cref{sec:noisy_tree_complexity} to establish the main result of \Cref{sec:noisy_trees}: in \Cref{prop:noisy_tree_complexity}, we prove that adding noise features reduces the tree complexity in random forests, which is a first form of regularization.

\subsection{Linear Model and Noisy Random Forest Definition}\label{subsec:noisy_framework}

In this work, we focus on a linear regression model with independent uniform features, a famous instance of the well-studied family of additive models \citep{searle2016linear}.
\begin{model}[Linear model]\label{model:linear}
  Let \(d \in \mathbb{N}^{*}\).
  The regression model is given by
  \begin{equation}\label{eq:model_linear}
    Y= \sum_{j=1}^d \alpha_j X^{(j)} + \varepsilon,
  \end{equation}
  where \(\mathbf{X} = (X^{(1)}, \hdots, X^{(d)}) \sim \mathcal{U}([0,1]^d)\), \(\alpha_1, \hdots, \alpha_d \in \mathbb{R}^*\) and \(\varepsilon \sim \mathcal{N}(0, \sigma^2)\) is a noise variable independent of \(\mathbf{X}\).
\end{model}

\Cref{model:linear} can be seen as restrictive, since the features are independent and the regression function is linear.
Such models are nonetheless standard in the theoretical analysis of random forests \citep{biau2012analysis,ishwaran2015effect,scornet2023trees}.
In particular, they make the CART-split criterion explicit (see \Cref{thm:scornet_linear}).
We further make the following assumption on the coefficients of \Cref{model:linear}.
\begin{assumption} \label{ass:coefficients}
  The coefficients \(\alpha_{1},\dots, \alpha_{d} \in \mathbb{R}^{*}\) in \Cref{model:linear} are sorted in a strictly decreasing order, i.e. \mbox{\(|\alpha_1| > |\alpha_2| > \cdots > |\alpha_d|\)}.
  Furthermore, for all \(m \in \mathbb{N}\), for all \(i,j \in \{1,\ldots,d\}\) such that \(i \neq j\), we have \(|\alpha_{i}|/|\alpha_{j}| \neq 2^m\).
\end{assumption}
\Cref{ass:coefficients} is mild.
The ordering is a relabeling of the signal features, which ranks them by strength.
The condition on the ratios only rules out ties when maximizing the CART-split criterion.
It could be replaced by any deterministic tie-breaking rule, such as selecting the eligible variable with the smallest index (as is common in empirical implementations of random forests).

Now, we formally define the noisy population CART, where noise input variables are added to the original input variables, prior to the theoretical CART construction, inspired by the empirical procedure described in  \citet{mentch2022getting}.
\begin{definition}[Noisy CART]\label{def:noisy_tree}
  Consider a regression framework with input \(\mathbf{X} \in [0,1]^d\), output \(Y\),
  and \(p \in \mathbb{N}\) i.i.d.\ noise variables \(Z^{(d+1)},\dots,Z^{(d+p)}\) absolutely continuous with respect to the Lebesgue measure, supported on \([0,1]\), and independent of \((\mathbf{X},Y)\).
  A \emph{noisy CART}, denoted
  \(\mathcal{T}^p\), is a theoretical CART with input
  \(\mathbf{X}^p = (X^{(1)}, \hdots, X^{(d)},\) \( Z^{(d+1)}, \hdots, Z^{(d+p)})\) and output \(Y \in  \mathbb{R}\).
  In a noisy CART \(\mathcal{T}^p\), the set of eligible directions for splitting in each node \((k, \ell)\) is defined as \(\mathcal{M}_{\texttt{try}}(k, \ell) \sim \mathcal{M}_{\texttt{try}}\), where \(\mathcal{M}_{\texttt{try}}\) is the uniform distribution over
  \begin{equation}\label{eq:support_mtry}
    \mathcal{S}_{\texttt{mtry}} = \bigl\{ S \subseteq \{1,\dots,d+p\} : |S| = \texttt{mtry} \bigr\}.
  \end{equation}
  Here, \(\lvert S \rvert\) denotes the cardinality of \(S\).
  The \((\mathcal{M}_{\texttt{try}}(k,\ell))_{(k,\ell) \in \mathcal{N}}\) are mutually independent and independent of the data \((\mathbf{X}^{p}, Y)\).
\end{definition}
A noisy RF is the average of several noisy CART, each with its own eligible sets.
The feature subsampling of a noisy RF thus acts inside each noisy CART, through \(\texttt{mtry}\).

As in Breiman's random forests, the eligible set \(\mathcal{M}_{\texttt{try}}(k,\ell)\) is drawn uniformly among the subsets of size \(\texttt{mtry}\).
The parameter \(\texttt{mtry}\) in noisy CART/RF thus plays exactly the same role as in original Breiman's forests.
The only difference is that candidates are now drawn among the \(d+p\) original and noise features instead of the \(d\) original features.
Note that, by \Cref{model:linear}, all original variables $X^{(1)}, \hdots, X^{(d)}$ are relevant for predicting $Y$. Therefore, we call signal feature any feature  \((X^{(j)} )_{j \in \{1, \hdots, d\}}\), as opposed to any noise feature \((Z^{(j)})_{j \in \{d+1, \hdots, d+p\}}\).

A noisy CART therefore uses Breiman's original splitting rule without modification.
This choice departs from most theoretical analyses of random forests, which avoid the CART-split criterion because it is hard to analyze.
Indeed, the split selected in a cell depends on the response, and the cell itself depends on all previous splits.
Most analyses therefore rely on simplified splitting rules, such as the random or midpoint splits of purely random and centered forests \citep{biau2008consistency, biau2012analysis, arlot2014analysis, klusowski2021sharp}.
Only a few works analyze the original CART-split criterion \citep{scornet2015consistency, scornet2023trees, klusowski2024large}.
We choose to keep the original criterion, at the cost of a harder analysis.
In return, our results capture a mechanism that simpler rules can miss.
Under the CART-split criterion, the eligible features compete for each split, and the split goes to the feature whose cut best reduces the variance of the response.
Adding noise features changes the set of competitors at each node.

\subsection{Theoretical Results for the CART-split Criterion}\label{subsec:cart_split_noise}

In this section, we establish several theoretical results that
characterize the CART-split criterion and the MDI in the presence of noise variables under \Cref{model:linear}.
\citet{louppe2013understanding} showed that the MDI for noise variables is zero for categorical variables under the Shannon entropy importance measure.
In Section 5.1 of their work, they suggest that this result extends to other impurity measures, such as variance reduction, commonly used in regression settings.
We formalize this extension for our population framework in the following lemma.
\begin{lemma}[MDI of a noise variable]\label{lem:var_red_noise}
  Let \Cref{model:linear} hold.
  Let \(\mathcal{T}^p\) be a noisy CART as in \Cref{def:noisy_tree}.
  Let \(A \subseteq [0,1]^{d+p}\) be a generic cell of \(\mathcal{T}^p\).
  Let \(\mathcal{C}_{A}\) be the set of feasible splits in \(A\) as in \Cref{def:splits_set}.
  Then, for all splits \((j,z) \in \mathcal{C}_A\) such that \(j \in \{d+1,\dots,d+p\}\), \(L_{A}(j,z) = 0\).
  Consequently, for all \(j \in \{d+1,\dots,d+p\}\), \(\operatorname{MDI}_{\mathcal{T}^p}(Z^{(j)}) = 0\).
\end{lemma}
Under \Cref{model:linear}, the indices \(j \geq d+1\) are exactly those of the noise variables.
\Cref{lem:var_red_noise} thus states that no split along a noise variable reduces the variance.
This implies the following result on the CART-split criterion when both signal and noise features are eligible.

\begin{lemma}\label{lem:no_noise_split}
  Let \Cref{model:linear} hold.
  Let \(\mathcal{T}^p\) be a noisy CART as in \Cref{def:noisy_tree}.
  Let \((k,\ell)\) be a node of \(\mathcal{T}^p\).
  If \(\mathcal{M}_{\texttt{\textnormal{try}}}(k,\ell) \cap \{1,\dots,d\} \neq \emptyset\), then, for any \((j^\star_{(k,\ell)}, z^\star_{(k,\ell)})\) satisfying \eqref{eq:cart_split_criterion_mtry}, \(j^\star_{(k,\ell)} \in \{1,\dots,d\}\).
\end{lemma}
\Cref{lem:no_noise_split} states that, in a noisy CART \(\mathcal{T}^p\), a noise variable is never selected as the best split variable as soon as one signal variable is eligible.
\Cref{lem:no_noise_split} is central to our analysis, since it implies that signal variables face less competition for splits whenever they are drawn alongside noise variables.
When the number of noise variables is large enough, that is \(p \geq \texttt{mtry}\), two events are of particular interest.
The first one occurs when a single signal variable is drawn together with \(\texttt{mtry}-1\) noise variables.
In that case, \Cref{lem:no_noise_split} guarantees that this signal variable is split.
Therefore, every signal feature has a positive probability of being split at any node.
The second one occurs when the \(\texttt{mtry}\) drawn variables are all noise variables.
Both events depend only on the number of eligible signal features at each node, whose distribution is given in the next lemma.
\begin{lemma}[Law of the eligible set]\label{lem:gamma_0}
  Let \(\mathcal{T}^{p}\) be a noisy CART as in \Cref{def:noisy_tree}.
  Let \((k,\ell)\) be a node of \(\mathcal{T}^p\).
  Let \(\mathcal{M}^{X}_{\texttt{\textnormal{try}}}(k,\ell) = \mathcal{M}_{\texttt{\textnormal{try}}}(k,\ell) \cap \{1,\dots,d\}\) be the signal part of the eligible set at node \((k,\ell)\).
  Then, the following statements hold:
  \begin{enumerate}[label=(\roman*)]
    \item
      \(|\mathcal{M}^{X}_{\texttt{\textnormal{try}}}(k,\ell)| \sim \operatorname{Hypergeometric}(d+p, d, \texttt{\textup{mtry}})\). \label{item:hypergeometric}
    \item For all \(j \in \{1,\dots,d\}\), \(\mathbb{P}(j \in \mathcal{M}_{\texttt{\textnormal{try}}}(k,\ell)) = \gamma = \texttt{\textup{mtry}}/(d+p)\). \label{item:prob_eligible}
    \item For all \(S \subseteq \{1,\dots,d\}\),
      \[
        \mathbb{P}(\mathcal{M}^{X}_{\texttt{\textnormal{try}}}(k,\ell) = S) = \gamma_{S} = \frac{\binom{p}{\texttt{\textup{mtry}} - |S|}}{\binom{d+p}{\texttt{\textup{mtry}}}}.
      \] \label{item:law_signal_part}
    \item The probability of drawing only noise variables is
      \[\mathbb{P}(\mathcal{M}^{X}_{\texttt{\textnormal{try}}}(k,\ell) = \emptyset) = \gamma_{\emptyset} = \frac{\binom{p}{\texttt{\textup{mtry}}}}{\binom{d+p}{\texttt{\textup{mtry}}}}.\] \label{item:gamma_0}
  \end{enumerate}
\end{lemma}

\Cref{lem:gamma_0}~\ref{item:hypergeometric} states that the number of eligible signal features follows a hypergeometric distribution.
Indeed, drawing \(\mathcal{M}_{\texttt{try}}(k,\ell)\) uniformly amounts to drawing \(\texttt{mtry}\) features without replacement among \(d+p\) features, \(d\) of which are signal features.
\citet[Section~15.3.4]{hastie2009ElementsStatisticalLearning} already pointed out that the probability that a relevant feature is eligible at a split is given by a hypergeometric probability.
\Cref{lem:gamma_0} formalizes this observation in our framework.

\Cref{lem:gamma_0}~\ref{item:prob_eligible} and \ref{item:law_signal_part} go beyond the number of eligible signal features and describe which ones are eligible.
By symmetry, the probability \(\gamma\) that a given signal feature is eligible does not depend on the feature.
The weights \((\gamma_{S})_{S \subseteq \{1,\dots,d\}}\) give the full distribution of selecting a subset $S$ of signal variables as eligible variables.
These quantities will play a central role in our analysis (\Cref{sec:mdi_analysis}).

Finally, \Cref{lem:gamma_0}~\ref{item:gamma_0} gives the probability \(\gamma_{\emptyset}\) that all \(\texttt{mtry}\) eligible features are noise features.
By \Cref{lem:no_noise_split}, this is the only event under \Cref{model:linear} in which a noise variable can be selected for a split.
Hence, \(\gamma_{\emptyset}\) is exactly the probability that a node is split along a noise feature.

\paragraph{Split position.} Under \Cref{model:linear}, \citet{biau2012analysis}
proved that a split on a signal variable occurs at the middle of the current cell. The competition between signal features depends on the regression coefficients and the side lengths of corresponding signal features. It therefore remains to specify where splits along noise variables are performed.
\citet{ishwaran2015effect, cattaneo2025accuracy} demonstrate empirically that noise variables tend to be split near the cell boundaries.
To stay consistent with our theoretical framework, we assume that the splits along noise variables occur exactly at the edge of the noise variable's support.
For all noise variables, by symmetry, the probability that a split occurs near each edge of the cell is the same.
We will therefore assume splits occur on either edge with equal probability.
\begin{assumption}\label{ass:noise_split}
  Let \(\mathcal{T}^p\) be a noisy CART as in \Cref{def:noisy_tree}.
  Let \((k, \ell)\) be a node of \(\mathcal{T}^p\) and \(A = \prod^{d+p}_{j=1}[a^{j}, b^{j}] \subseteq [0,1]^{d+p}\) be its associated cell.
  Then, if \(A\) is split on a noise variable \(j \in \{d+1,\dots,d+p\}\), the cut occurs on an exact edge of its interval \([a^{j}, b^{j}]\), namely $z_{(k, \ell)} = a^{j} + \varepsilon_{(k, \ell)} (b^{j} - a^{j})$, where
  \(\varepsilon_{(k,\ell)}\) is a Bernoulli random variable of parameter $1/2$.
  The family \((\varepsilon_{(k,\ell)})_{(k,\ell) \in \mathcal{N}}\) is mutually independent, independent of the eligible sets \((\mathcal{M}_{\texttt{try}}(k,\ell))_{(k,\ell) \in \mathcal{N}}\) and independent of  \((\mathbf{X}^p, Y)\).
\end{assumption}
\Cref{rem:empirical_link} discusses how this assumption relates to empirical trees.

\subsection{Complexity}
\label{sec:noisy_tree_complexity}

Randomization in random forests is often described as implicit regularization \citep{mentch2020randomization, curth2024random}, that is, as a mechanism that reduces the complexity of the fitted predictor.
Such a description leaves one question open, namely what the complexity of a tree is.
For parametric models, complexity is measured by the number of parameters, and the natural analogues for a tree are its depth, its number of nodes, and its number of leaves.
These quantities remain well defined for a noisy CART, and still carry some information.
A noisy CART truncated at depth \(K\) has \(2^{K+1}-1\) nodes and \(2^{K}\) leaves, whatever the number \(p\) of noise features.
However, as we show below, some of its leaves, and even entire branches, are empty.
The usual measures thus no longer reflect the true complexity of the tree.
We therefore extend them to the noisy setting, by counting only the splits and the cells that carry information.

\begin{definition}\label{def:noisy_tree_complexity}
  Let \(\mathcal{T}^p\) be a noisy CART as in \Cref{def:noisy_tree}.
  Let \(k \in \mathbb{N}\) and \(\ell \in \{0,\ldots,2^k-1\}\).
  \begin{enumerate}
    \item Let \(j^{\star}_{(k,\ell)} \in \{1, \dots, d+p\}\) be the index of the feature split at node \((k,\ell)\).
      For all \(j \in \{1,\ldots,d\}\), let
      \[
        G^{j}_{(k,\ell)} = \sum_{m=0}^{k-1}\ind{j^{\star}_{\tau_{(k,\ell)}(m)} = j}
      \]
      be the number of splits on the \(j\)-th signal feature along the path from the root to node \((k,\ell)\), and let $G_{(k,\ell)} = (G^1_{(k,\ell)}, \ldots, G^d_{(k,\ell)}) \in \mathbb{N}^d.$
      \label{item:G}
    \item The split at node \((k,\ell)\) is said to be \emph{effective} if it occurs on a signal feature.
      Let
      \[
        D_{(k,\ell)} = \sum^{k-1}_{m = 0}\ind{\mathcal{M}_{\texttt{try}}\left(\tau_{(k,\ell)}(m)\right) \cap \{1,\dots,d\} \neq \emptyset}
      \]
      be the number of effective splits along the path from the root to node \((k,\ell)\), with \(D_{(0,0)} = 0\).
      \label{item:D}
    \item Let \(L_{k}\) be the number of leaves with positive Lebesgue measure in \(\mathcal{T}^p_{k}\), the noisy CART truncated at depth \(k\).
      We call \(L_{k}\) the \emph{effective number of leaves} of \(\mathcal{T}^p_{k}\).
      \label{item:L}
  \end{enumerate}
\end{definition}

\begin{figure}[htbp]
  \centering
  \begin{tikzpicture}[
    level distance=1.5cm,
    level 1/.style={sibling distance=5cm},
    level 2/.style={sibling distance=2.5cm},
    level 3/.style={sibling distance=1.2cm},
    every node/.style={draw=none, minimum size=1cm},
    blue_square/.style={shape=rectangle, fill=blue!25, rounded corners=1pt, minimum size=1cm},
    grey_square/.style={shape=rectangle, fill=gray!40, rounded corners=1pt, minimum size=1cm},
    left_half_blue_square/.style={
        shape=rectangle, minimum size=1cm,
        path picture={
            \draw[gray, rounded corners=1pt] (path picture bounding box.south west) rectangle (path picture bounding box.north east);
            \fill[blue!25, rounded corners=1pt] (path picture bounding box.south west) rectangle (path picture bounding box.north);
        }
    },
    right_half_blue_square/.style={
        shape=rectangle, minimum size=1cm,
        path picture={
            \draw[gray, rounded corners=1pt] (path picture bounding box.south west) rectangle (path picture bounding box.north east);
            \fill[blue!25, rounded corners=1pt] (path picture bounding box.south) rectangle (path picture bounding box.north east);
        }
    },
    top_left_blue_square/.style={
        shape=rectangle, minimum size=1cm,
        path picture={
            \draw[gray, rounded corners=1pt] (path picture bounding box.south west) rectangle (path picture bounding box.north east);
            \fill[blue!25, rounded corners=1pt] (path picture bounding box.west) rectangle (path picture bounding box.north);
        }
    },
    bottom_left_blue_square/.style={
        shape=rectangle, minimum size=1cm,
        path picture={
            \draw[gray, rounded corners=1pt] (path picture bounding box.south west) rectangle (path picture bounding box.north east);
            \fill[blue!25, rounded corners=1pt] (path picture bounding box.south west) rectangle (path picture bounding box.center);
        }
    },
]
    \node[blue_square, label={[inner sep=1pt, label distance=-8pt]above:{$Z$}}] {}
    child {
            node[grey_square] (grey-root) {}
            child {
                    node[grey_square] {}
                    child {node[grey_square] {}}
                    child {node[grey_square] {}}
                }
            child {
                    node[grey_square] {}
                    child {node[grey_square] {}}
                    child {node[grey_square] {}}
                }
        }
    child {
            node[blue_square, label={[inner sep=1pt, label distance=-8pt]above:{$X^{(1)}$}}] {}
            child {
                    node[left_half_blue_square, label={[inner sep=1pt, label distance=-8pt]above:{$X^{(2)}$}}] {}
                    child {node[bottom_left_blue_square] (bl-node) {}}
                    child {node[top_left_blue_square] {}}
                }
            child {
                    node[right_half_blue_square, label={[inner sep=1pt, label distance=-8pt]above:{$Z$}}] (blue-root) {}
                    child {node[right_half_blue_square] (blue-root2) {}}
                    child {node[grey_square] {}}
                }
        };

    \draw[->] (-3,-0.3) -- (grey-root);
    \node[font=\footnotesize, align=center, inner sep=0pt, above=0.2cm of grey-root, xshift=-0.5cm] (caption-box) {$\lambda_{\text{Leb}}(\vcenter{\hbox{\tikz{\fill[gray!40, rounded corners=0.5pt] (0,0) rectangle (0.24cm,0.24cm);}}}) = 0$};

    \node[anchor=east] at (-6, 0) {$L_0 = 1$};
    \node[anchor=east] at (-6, -1.5) {$L_1 = 1$};
    \node[anchor=east] at (-6, -3) {$L_2 = 2$};
    \node[anchor=east] at (-6, -4.5) {$L_3 = 3$};

    \node (D23) at (5.5, -3) {$D_{(2,3)} = 1$};
    \draw[->] ($(D23.west) + (0.5ex,0)$) -- (blue-root);
    \node[font=\footnotesize, below=0.2cm of blue-root2] (G36) {$G_{(3,6)} = (1, 0)$};
    \draw[->] ($ (G36.center) + (0,0.6ex) $) -- (blue-root2);
\end{tikzpicture}
  \caption{Structure of a noisy tree with \(d = 2\) and \(K = 3\). The feature space is represented as a square. The blue areas represent the actual cell. Nodes with zero Lebesgue measure are shaded in gray. The labels above each node indicate the variable selected for the split at that node. Z denotes any noise variable.}
  \label{fig:noisy_tree_structure}
\end{figure}
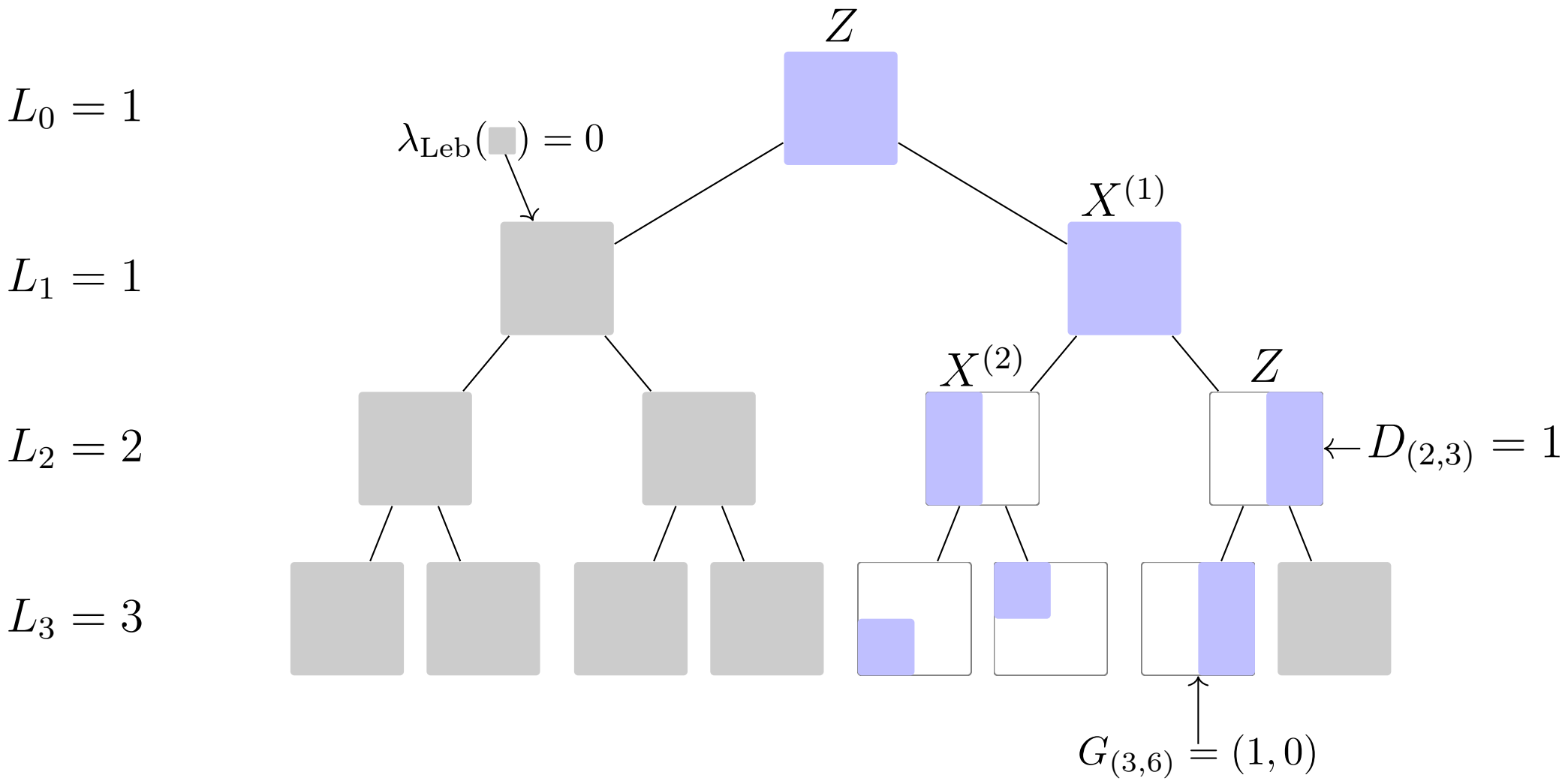

Under \Cref{ass:noise_split}, a split on a noise feature cuts a cell at one of its  edges.
The whole cell is then sent to one child, and the other child has zero Lebesgue measure. Note that this choice is random with equal probability under \Cref{ass:noise_split}.
Once a node has zero Lebesgue measure, so does its entire subtree, so the branch stays empty at every deeper level.
A noise split therefore increases the depth of the current branch by one, without modifying the partition restricted to nodes with positive Lebesgue measure.
This mechanism is displayed in \Cref{fig:noisy_tree_structure}.

Since either the left child or right child can be of zero Lebesgue measure, our analysis must keep track of both subtrees of a noise split.
We thus need to consider splits in empty branches as well.
However, the CART-split criterion is not defined in a cell of zero Lebesgue measure, since it conditions on an event of probability zero.
We therefore extend it by convention.
Let \(A\) be a cell and \(A^{X} = \prod_{j=1}^{d} [a^{j}, b^{j}]\) be its signal part.
If \(A\) has zero Lebesgue measure, we compute its CART-split criterion on \(A^{X} \times [0,1]^{p}\).
In other words, an empty cell keeps splitting as if its noise part were the whole cube \([0,1]^{p}\).
This choice changes nothing for cells of positive measure, where the criterion along a signal feature depends only on \(A^{X}\), by independence of the signal and noise features.
Similarly, when only noise features are eligible, every candidate split has zero variance reduction by \Cref{lem:var_red_noise}.
In that case, we select the smallest eligible index.
With these two conventions, the split indices of a noisy CART depend only on its eligible sets.

The three quantities of \Cref{def:noisy_tree_complexity} are built so that noise splits, which add depth without refining the partition, do not count as complexity.
\(G_{(k,\ell)}\) records how many times each signal feature is split along the branch, so a noise split leaves it unchanged.
\(D_{(k,\ell)}\) counts the splits along a branch that do refine the cell, and is therefore the effective depth of node \((k,\ell)\).
The quantity \(L_{K}\) is the effective number of leaves, that is, the number of cells actually built by \(\mathcal{T}^p_{K}\).
A noise split at a node of positive measure produces one child of positive measure instead of two, and the whole subtree below the other child stays empty.
These quantities are random, since they depend on the eligible sets drawn at each node.
By contrast, the truncated tree \(\mathcal{T}^p_{K}\) always has \(2^{K}\) leaves, whatever its splits.
We use the probability \(\gamma_{\emptyset}\) from \Cref{lem:gamma_0} to derive the following proposition.
\begin{proposition}\label{prop:noisy_tree_complexity}
  Let \Cref{model:linear} and \Cref{ass:noise_split} hold.
  Let \(\mathcal{T}^p\) be a noisy CART as in \Cref{def:noisy_tree}.
  Then, the following statements hold:
  \begin{enumerate}[label=(\roman*)]
    \item \((L_{K})_{K \geq 0}\) is a branching process with \(L_{0} = 1\) and offspring distribution \(\mathbb{P}(L = 1) = \gamma_{\emptyset}\) and \(\mathbb{P}(L = 2) = 1 - \gamma_{\emptyset}\).
      Consequently, for all \(K \geq 1\),
      \[
      \mathbb{E}[L_{K}] = (2-\gamma_{\emptyset})^K \quad \text{and} \quad \mathbb{V}[L_{K}] = \gamma_{\emptyset}(2-\gamma_{\emptyset})^{K-1} ((2-\gamma_{\emptyset})^K - 1).\]\label{item:L_k}
    \item For all \(k \geq 1\) and all \(\ell \in \{0,\dots,2^{k}-1\}\), \(D_{(k,\ell)} \sim \operatorname{Bin}(k, 1-\gamma_{\emptyset})\).
      Consequently, \(\mathbb{E}[D_{(k,\ell)}] = k(1-\gamma_{\emptyset})\) and \(\mathbb{V}[D_{(k, \ell)}] = k\gamma_{\emptyset }(1 - \gamma_{\emptyset })\).
      \label{item:D_k}
  \end{enumerate}
\end{proposition}

\Cref{prop:noisy_tree_complexity}~\ref{item:L_k} yields, for all \(K \geq 1\) and all \(p \geq \texttt{mtry}\),
\[
  \mathbb{E}[L_{K}] = (2 - \gamma_{\emptyset})^{K} = 2^{K}\Bigl(1 - \frac{\gamma_{\emptyset}}{2}\Bigr)^{K} < 2^{K},
\]
where \(2^{K}\) is the number of leaves of a signal-only CART (a CART built on input signal variables only) truncated at depth \(K\), all of positive Lebesgue measure.
Adding noise features therefore reduces the number of leaves that carry signal, and the reduction is geometric in the depth.
In this precise sense, adding noise features regularizes random forests at any fixed depth.

\begin{remark}[Individual tree versus random forests]
  Note that the regularization strength, measured here via the effective number of leaves, depends on $d,p,\texttt{mtry}$. Thus the regularization phenomenon occurs when noise variables are added to the input, in the presence of the feature subsampling mechanism of random forests. In our framework, adding noise features to a single CART usually built with no feature subsampling ($\texttt{mtry}=d+p$) does not modify the tree complexity, as splits are never performed along noise variables. Thus the regularization phenomenon described in \Cref{prop:noisy_tree_complexity} is specific to random forests and not satisfied for individual CART.
\end{remark}

\begin{remark}[Beyond linear models]
  \Cref{prop:noisy_tree_complexity} relies on the linear model assumption, which is used to guarantee that splitting on a signal feature induces a reduction of the impurity criterion. It turns out that our analysis can be directly extended to all models such that this property holds. Based on the analysis of \citet{elie-dit-cosaque_random_2022}, such models notably include additive models of univariate monotone functions. Thus, our analysis applies beyond linear models.
\end{remark}

\begin{remark}[Link with the empirical procedure]\label{rem:empirical_link}
  \Cref{ass:noise_split} places a noise split exactly on a cell edge, which is the population limit of the behavior reported by \citet{ishwaran2015effect}.
  In an empirical tree, such a split sends almost every observation to one child. The number of observations in the other child falls below \texttt{nodesize} (the minimum number of observations required to split a node) within a few further splits.
  The number of nodes still growing at depth \(K\) in an empirical noisy CART has therefore a behavior similar to \(L_{K}\), so the reduction described above in \Cref{prop:noisy_tree_complexity} is not an artifact of our theoretical framework (\Cref{ass:noise_split}).
  Furthermore, the probability \(\gamma_{\emptyset}\) of \Cref{lem:gamma_0}~\ref{item:gamma_0} depends only on feature subsampling, and therefore holds for an empirical tree as well.
  As soon as \(p \geq \texttt{mtry}\), each node has probability \(\gamma_{\emptyset} > 0\) of having only noise features eligible, and is then split along a noise feature.
  Under \Cref{ass:noise_split}, such a split contributes zero to the population MDI.
  In an empirical tree, a cut near the edge still reduces the variance slightly.
  These forced noise splits are thus one source of the positive empirical MDI of noise features documented by \citet{li2019debiased} and \citet{zhou2021unbiased}.
\end{remark}

\section{MDI of Noisy Random Forests}\label{sec:mdi_analysis}

Regularization and variable importance are closely related.
In a linear model with coefficients \(\alpha_{j}\) and independent features, the variance explained by \(X^{(j)}\) is \(\alpha_{j}^{2}\,\mathbb{V}(X^{(j)})\).
Ridge regularization shrinks the coefficients \(\alpha_{j}\) towards zero, and therefore shrinks these importances too.
\Cref{sec:noisy_trees} showed that noise features regularize random forests by reducing the effective number of leaves of their trees.
We now assess this regularization through the expected MDI of a noisy CART, which is the MDI of a noisy forest with infinitely many trees.
In \Cref{sec:data_independent_case}, we treat the extreme randomization case \(\texttt{mtry} = 1\), for which the expected MDI of a signal feature computed with a noisy CART admits a closed-form expression.
\Cref{subsec:markov_chain,subsec:bounds} generalize this analysis to any value of \(\texttt{mtry}\), for which a closed-form expression is out of reach.
\Cref{subsec:markov_chain} describes the split counts along a branch as a Markov chain.
\Cref{subsec:bounds} uses this description to bound the expected MDI of a noisy CART from above and below.
\Cref{subsec:noisy_tree_vs_signal_only_tree} builds on these results to compare, at a fixed depth, a noisy CART with a signal-only CART.

The population MDI of \Cref{def:population_mdi} is easy to compute in practice once the tree is grown, but hard to study in theory, since both the cells and the variance reductions it involves are themselves outputs of the CART procedure.
To derive theoretical properties, we therefore need a more tractable formula for the MDI.
The following lemma, central to our analysis, gives a closed-form expression for the expected MDI of a signal feature conditionally on the selected splits.

\begin{lemma}\label{lem:mdi_decomposition}
  Let \Cref{model:linear}, \Cref{ass:coefficients} and \Cref{ass:noise_split} hold.  Let \(K \geq 1\).
  For any \(p \in \mathbb{N}\), let \(\mathcal{T}^p\) be a noisy CART as in \Cref{def:noisy_tree} and \(\mathcal{T}^p_{K}\) be its truncation at depth \(K\).
  Let
  \(
    \mathcal{J}^{\star}_{K} = \bigl(j^{\star}_{(k,\ell)}\bigr)_{(k,\ell) \in \mathcal{N}_{K-1}}
  \)
  be the random vector of split indices of \(\mathcal{T}^p_{K}\), where $j^{\star}_{(k,\ell)}$ is defined in \Cref{def:noisy_tree_complexity}.
  Then, for all \(j \in \{1,\dots,d\}\), almost surely,
  \[
    \mathbb{E}\bigl[\operatorname{MDI}_{\mathcal{T}^p_{K}} (X^{(j)}) \bigm| \mathcal{J}^{\star}_{K}\bigr] = \frac{\alpha_{j}^2}{12} \left( 1 - V^{j}_{K}\right),
  \]
  where \(V^{j}_{K} = 2^{-K}\sum_{\ell = 0}^{2^K-1} 4^{-G^j_{(K,\ell)}}\), with $G^j_{(K,\ell)}$ as in \Cref{def:noisy_tree_complexity}.
  Consequently,
  \begin{equation}\label{eq:mdi_EV}
    \mathbb{E}[\operatorname{MDI}_{\mathcal{T}^p_{K}}(X^{(j)})] = \frac{\alpha_{j}^2}{12} \left( 1 - \mathbb{E}[V^{j}_{K}] \right).
  \end{equation}
\end{lemma}

\Cref{lem:mdi_decomposition} expresses the expected MDI of a signal feature computed with a noisy CART as a function of the number of splits performed on that feature.
The factor \(\alpha_{j}^{2}/12\) is the variance of \(\alpha_{j}X^{(j)}\) on the root cell.
Contrary to \Cref{def:population_mdi}, neither the inner cells of the tree nor the variance reductions collected along the way appear.
Under \Cref{model:linear}, studying the expected MDI of \(X^{(j)}\) therefore amounts to studying the law of \(G^{j}_{(k,\ell)}\), the number of splits it receives along a branch.
This expression is considerably more tractable, and every result in the rest of this section is obtained from it.

\subsection{A Simple Case}\label{sec:data_independent_case}
In the extreme case where \(\texttt{mtry} = 1\), there is no competition between features: the only eligible variable is the one getting split.
The choice of the split variable then no longer depends on the CART-split criterion, allowing us to derive explicitly the law of \(G^{j}_{(k, \ell)}\) for any \(j \in \{1,\dots,d\}\).
We use \Cref{lem:mdi_decomposition} to obtain a closed-form expression of the expected MDI.

\begin{theorem}\label{thm:data_independent_case}
  Let \Cref{model:linear}, \Cref{ass:coefficients} and \Cref{ass:noise_split} hold.
  Let \(d \geq 1\) and \(p \geq 0\).
  Let \(\mathcal{T}^p\) be a noisy CART with \(\texttt{\textup{mtry}} = 1\).
  Then, for all \(K \geq 0\) and \(j \in \{1, \dots, d\}\),

  \begin{equation*}
    \mathbb{E}[\operatorname{MDI}_{\mathcal{T}^p_{K}}(X^{(j)})] = \frac{\alpha_{j}^2}{12} \left( 1 - \left(1 - \frac{3}{4(d+p)}\right)^K  \right).
  \end{equation*}
\end{theorem}
\Cref{thm:data_independent_case} holds for all \(p \geq 0\) and therefore holds for standard random forests without additional noise features.
To the best of our knowledge, this is the first closed-form expression of the MDI of an infinite random forest with continuous features, at any finite depth.
\Cref{model:linear} is what makes such a closed-form expression reachable, since the optimal cut of a signal feature always falls at the center of its interval, the variance reduction is explicit and the features are uncorrelated.

\Cref{thm:data_independent_case} quantifies the regularizing effect of noise features discussed in \Cref{sec:noisy_tree_complexity}.
Let \(\rho_{p} = 1 - 3/(4(d+p))\).
Thus, the expected MDI of any signal feature in \(\mathcal{T}^p_{K}\) reads \((\alpha_{j}^{2}/12)(1 - \rho_{p}^{K})\).
The function \(p \mapsto \rho_{p}\) is increasing, so that, at a fixed depth \(K\), the expected MDI decreases with the number of noise features.
Since \(\rho_{p}\) does not depend on \(j\), adding noise features slows down the accumulation of explained variance at every depth and for every signal feature at once.

The decrease in expected MDI caused by noise features can be expressed as a loss of depth.
Let \(K, K' \geq 1\).
A noisy CART \(\mathcal{T}^p_{K}\) and a signal-only CART \(\mathcal{T}^0_{K'}\) carry the same expected MDI if and only if \(\rho_{p}^{K} = \rho_{0}^{K'}\).
Using \(\log(1 - x) = -x + o(x)\) as \(x \to 0\), this holds if, for a large number of features,
\begin{equation}\label{eq:effective_depth}
  K' \approx K \frac{d}{d+p}.
\end{equation}
The right-hand side of \eqref{eq:effective_depth} is the expected effective depth of \(\mathcal{T}^p_{K}\).
Indeed, let \(D_{(K,\ell)}\) be the number of effective splits along the path from the root to node \((K,\ell)\), as in \Cref{def:noisy_tree_complexity}.
\Cref{prop:noisy_tree_complexity}~\ref{item:D_k} gives \(\mathbb{E}[D_{(K,\ell)}] = K(1 - \gamma_{\emptyset})\), where \(\gamma_{\emptyset}\) is the probability of drawing only noise variables at a node. According to \Cref{lem:gamma_0}, since \(\texttt{mtry} = 1\), we have \(\mathbb{E}[D_{(K,\ell)}] = Kd/(d+p)\).
A noisy CART of depth \(K\) therefore carries approximately the same expected MDI as a signal-only CART of depth \(Kd/(d+p)\), the expected effective depth of the noisy CART.

Let us now analyze the ratio of normalized MDI for a given signal variable index \(j \in \{1,\dots,d\}\), defined as
\begin{equation}\label{eq:normalized_mdi}
  \frac{\mathbb{E}[\operatorname{MDI}_{\mathcal{T}^p_{K}}(X^{(j)})]}{\sum_{i=1}^{d}\mathbb{E}[\operatorname{MDI}_{\mathcal{T}^p_{K}}(X^{(i)})]}.
\end{equation}
We know from \citet{scornet2023trees} that, under \Cref{model:linear}, the MDI of any signal feature \(X^{(j)}\) converges to \(\alpha_{j}^{2}\mathbb{V}(X^{(j)}) = \alpha_{j}^{2} / 12\). Therefore, the limit when \(K \to \infty\) in \eqref{eq:normalized_mdi} is
\begin{equation}\label{eq:normalized_mdi_limit}
  \frac{\alpha_{j}^{2}}{\sum_{i=1}^{d}\alpha_{i}^{2}}.
\end{equation}
Applying \Cref{thm:data_independent_case} to \eqref{eq:normalized_mdi}, the factor \(1-\rho_{p}^{K}\) cancels out.
Hence, for all \(K \geq 1\), \(d \geq 1\) and \(p \geq 0\), the normalized MDI equals its limit \eqref{eq:normalized_mdi_limit}.
In other words, a tree of depth one already ranks the signal features as an infinitely deep tree does, and noise features do not change this ranking.
This shows that, in terms of MDI computed via random forests, there is no benefit in adding noise features when there is no feature competition (\(\texttt{mtry} = 1\)).
Noise features can therefore affect the relative importances only when \(\texttt{mtry} > 1\), that is, when the input features compete for each split.

\subsection{Split Counts as a Markov Chain}\label{subsec:markov_chain}
This section contains the necessary tools to derive results on MDI for $\texttt{mtry} >1$, established in \Cref{subsec:bounds} and \Cref{subsec:noisy_tree_vs_signal_only_tree}.
We decide to highlight these intermediate results as they help us understand key concepts in the original RF algorithm. More precisely, we continue our effort in understanding the law of \(G_{(k, \ell)}\), the number of splits performed on each feature along the path from the root to any node \((k, \ell)\).
First, in order to understand better how a feature gets chosen as the optimal split, we make the mechanism behind the CART-split criterion of \eqref{eq:cart_split_criterion_mtry} explicit in the following lemma.

\begin{lemma} \label{lem:CART_indicators}
  Let \Cref{model:linear} and \Cref{ass:coefficients} hold.
  Let \(\mathcal{T}^p\) be a noisy CART and  \((k, \ell)\) be a node in \(\mathcal{T}^p\).
  Let \(G_{(k, \ell)}\) be the vector of split counts as in \Cref{def:noisy_tree_complexity}.
  For all \(i,j \in \{1,\ldots,d\}\) and all \(u = (u_1, \ldots, u_d) \in \mathbb{N}^d\),
  let
  \begin{equation}\label{eq:thresholds}
    F^{ij}(u) = \ind{u_i - u_j \leq \phi_{ij}}
    \quad \text{with} \quad
    \phi_{ij} = \log_2\left(\frac{\lvert \alpha_i \rvert}{\lvert \alpha_j \rvert}\right).
  \end{equation}
  Then, the following statements hold:
  \begin{enumerate}[label=(\roman*)]
    \item If \(\mathcal{M}^{X}_{\texttt{\textup{try}}}(k,\ell) \neq \emptyset\), the splitting direction \(j^{\star}_{(k, \ell)}\)
      is unique and belongs to \(\mathcal{M}^{X}_{\texttt{\textup{try}}}(k,\ell)\).
      \label{item:jstar_unique}
    \item For all \(j \in  \{1,\dots,d\}\),
      \begin{equation}\label{eq:j_is_jstar}
        \ind{j = j^{\star}_{(k, \ell)}} = \ind{j \in \mathcal{M}^{X}_{\texttt{\textup{try}}}(k, \ell)} \prod_{i \in \mathcal{M}^{X}_{\texttt{\textup{try}}}(k, \ell)} F^{ji}(G_{(k,\ell)}).
      \end{equation}
      \label{item:j_is_jstar}
  \end{enumerate}
\end{lemma}

By \Cref{lem:mdi_decomposition}, studying the expected MDI of a signal feature amounts to studying the split counts \(G_{(k,\ell)}\).
Equation~\eqref{eq:j_is_jstar} splits that study in two.
The first factor, \(\ind{j \in \mathcal{M}^{X}_{\texttt{try}}(k,\ell)}\), is the feature subsampling step and decides whether coordinate \(j\) is eligible at all.
The second factor, \(\prod_{i \in \mathcal{M}^{X}_{\texttt{try}}(k,\ell)} F^{ji}(G_{(k,\ell)})\), is the competition between the eligible signal coordinates.
Noise coordinates take no part in this competition, since \Cref{lem:no_noise_split} shows that they are never split when a signal coordinate is eligible.
Hence, only the eligible signal variables \(\mathcal{M}^{X}_{\texttt{try}}(k,\ell)\) of the eligible set \(\mathcal{M}_{\texttt{try}}(k,\ell)\) matter.

\Cref{lem:CART_indicators} determines the split variable at a node from two ingredients, the eligible signal variables at that node and the current split counts \(G_{(k,\ell)}\).
In a noisy CART, the eligible sets are drawn independently at each node.
Hence, along a branch, the split counts at the next node depend on the past only through the split counts at the current node.
This is the Markov property.
\Cref{thm:markov_chain} formalizes it: the split counts along any branch of a noisy tree form a Markov chain on \(\mathbb{N}^{d}\). To state it, let us define, for any node \((k,\ell) \in \mathcal{N}\),
\(\mathcal{P}_{(k, \ell)}\) as the set of nodes in the \emph{path} from the root to \((k, \ell)\), that is
\[
  \mathcal{P}_{(k, \ell)} = \bigl\{ \tau_{(k,\ell)}(m) : 0 \leq m \leq k \bigr\},
\]
where \(\tau_{(k,\ell)}(m)\) is the ancestor of $(k, \ell)$ at depth $m$.

\begin{theorem}\label{thm:markov_chain}
  Let \Cref{model:linear}, \Cref{ass:coefficients} and \Cref{ass:noise_split} hold.
  Let \(d \in \mathbb{N}^{*}, p \in \mathbb{N}\) and \(\texttt{\textup{mtry}} \in \{1,\dots,d\}\).
  Let \(\mathcal{T}^p\) be a noisy CART. Then, for any node \((k, \ell) \in \mathcal{N}\), the process \((G_{\tau_{(k,\ell)}(m)})_{0 \leq m \leq k}\) along the path \(\mathcal{P}_{(k, \ell)}\) is a Markov chain on \(\mathbb{N}^{d}\) with initial distribution \(\delta_{0_{\mathbb{N}^{d}}}\) and transition kernel \(P\) defined as, for any \(j \in \{1,\dots,d\}\) and \(u \in \mathbb{N}^{d}\),
  \[
    P(u,u + e_{j}) = \sum_{S \subseteq \{1,\dots,d\}} \gamma_{S}W_{u,S}(j) \quad \text{and} \quad P(u,u) =  \gamma _{\emptyset},
  \]
  with \(e_{j}\) the \(j\)-th canonical basis vector in \(\mathbb{N}^{d}\), \(W_{u,S}(j) = \ind{j \in S}\prod_{i \in S} F^{ji}(u)\) and \((\gamma_{S})_{S \subseteq \{1,\dots,d\}}\) defined in \Cref{lem:gamma_0}.
\end{theorem}

In \Cref{thm:markov_chain}, \(\gamma_{S}\) is the probability that the signal part of the eligible set equals \(S\), and \(W_{u,S}(j)=1\) indicates that coordinate \(j\) wins the competition against all variables in \(S\).
\Cref{subsec:bounds} combines this kernel with \Cref{lem:mdi_decomposition} to bound the expected MDI for any value of \(\texttt{mtry}\).

\subsection{Bounds for Noisy Random Forests}\label{subsec:bounds}

We now return to the MDI.
By \Cref{lem:mdi_decomposition}, bounding the expected MDI of a signal feature amounts to bounding how often this feature is split along a branch.
The probability of splitting along a given signal feature is lower bounded by
that of selecting this feature and only noise variables, and upper bounded by the probability that the given feature is eligible. We impose that $p \geq \texttt{mtry} -1$ so that the first event has a positive probability $\gamma_1$ defined below.

\begin{theorem}\label{thm:bounds}
  Let \Cref{model:linear}, \Cref{ass:coefficients} and \Cref{ass:noise_split} hold.
  Let \(d \geq 1\), \(\texttt{\textup{mtry}} \in \{1,\dots,d\}\) and \(p \geq \texttt{\textup{mtry}} - 1\).
  Let \(\mathcal{T}^p\) be a noisy CART.
  Then, for all \(K\geq 0\) and \(j \in \{1,\dots,d\}\),
  \begin{align}
    \frac{\alpha_j^2}{12}\left(1 - \left(1 - \frac{3}{4}\gamma_{1} \right)^K\right) \leq \mathbb{E}[\operatorname{MDI}_{\mathcal{T}^p_{K}}(X^{(j)})] \leq \frac{\alpha_j^2}{12}\left(1 - \left(1 - \frac{3}{4}\gamma \right)^K\right),\label{eq:thm_bounds}
  \end{align}
  where \[ \gamma_1 = \frac{\binom{p}{\texttt{\textup{mtry}} - 1}}{\binom{d + p}{\texttt{\textup{mtry}}}} \quad \text{and} \quad \gamma = \frac{\texttt{\textup{mtry}}}{d+p}.\]
\end{theorem}

\Cref{thm:bounds} establishes a control of the expected MDI computed via noisy CART for every signal feature indexed by $j \in \{1, \hdots, d\}$. This control depends on all tree hyperparameters (namely the tree depth \(K\), and the number \(\texttt{mtry}\) of eligible variables) and on the framework, via the number $d$ (resp. $p$) of signal (resp. noise) variables  and the feature coefficients \(\alpha_{j}\).

Since both bounds in \Cref{thm:bounds} converge to \(\alpha_{j}^{2} / {12}\) as \(K \to \infty\),
the expected MDI of any feature \(j \in \{1,\dots,d\}\) converges to \(\mathbb{V}(\alpha_{j}X^{(j)}) = \alpha_j^2/12\) as \(K \to \infty\). This is consistent with Theorem 4 in \citet{scornet2023trees}.
Besides, the upper bound in \Cref{thm:bounds} shows that the expected MDI of any feature \(j\) never exceeds \(\alpha_{j}^{2} / {12} = \mathbb{V}(\alpha_{j}X^{(j)})\).

Let us now analyze the tightness of the bounds at finite depth.
To this end, we introduce the following configuration of \Cref{model:linear}.

\begin{model}\label{model:separated}
  Let \(K \geq 1\) and \(d \geq 2\).
  Let \Cref{model:linear} hold with coefficients \((\alpha_1,\dots,\alpha_d) \in \mathbb{R}^d\) satisfying \Cref{ass:coefficients}, \(\lvert \alpha_{1} \rvert > 2^{K-1} \lvert \alpha_{2} \rvert\) and \(\lvert \alpha_{d-1} \rvert > 2^{K-1} \lvert \alpha_{d} \rvert\).
\end{model}

We show that, under \Cref{model:separated}, the expected MDI of \(X^{(1)}\) equals the upper bound of \Cref{thm:bounds} and that of \(X^{(d)}\) equals the lower bound, at every depth at most \(K\).
In \(\mathcal{T}^p_{K}\), every split occurs at a node of depth at most \(K-1\), where every split count is at most \(K-1\).
Hence, by \Cref{lem:CART_indicators} and a direct computation on the thresholds \(\phi_{ij}\), \(X^{(1)}\) wins the competition against every eligible signal feature, and it is split at every node where it is eligible, which happens with probability \(\gamma\).
Similarly, \(X^{(d)}\) loses against every eligible signal feature, and it is split only when \(X^{(d)}\) and only noise features are eligible, which happens with probability \(\gamma_{1}\).
Since the eligible sets are drawn independently across nodes, we have \(G^{1}_{(K,\ell)} \sim \operatorname{Bin}(K, \gamma)\) and \(G^{d}_{(K,\ell)} \sim \operatorname{Bin}(K, \gamma_{1})\).
\Cref{lem:mdi_decomposition} then shows that the expected MDI of \(X^{(1)}\) computed via a tree of depth at most \(K\) equals the upper bound of \Cref{thm:bounds}.
Similarly, the expected MDI of \(X^{(d)}\) equals the lower bound of \Cref{thm:bounds}.
Therefore, without further assumptions on the coefficients, the bounds in \Cref{thm:bounds} cannot be improved.

\Cref{model:separated} also makes explicit the regularization at work in the presence of noise features.
The argument above regarding \(X^{(1)}\) does not involve the noise features.
Hence, in a signal-only CART \(\mathcal{T}^0\) as in a noisy CART \(\mathcal{T}^p\), \(X^{(1)}\) is split at a node if and only if it is eligible.
This happens with probability \(\texttt{mtry}/d\) in \(\mathcal{T}^0\) and with probability \(\texttt{mtry}/(d+p)\) in \(\mathcal{T}^p\).
The split count of \(X^{(1)}\) along a branch thus follows \(\operatorname{Bin}(K, \texttt{mtry}/d)\) in \(\mathcal{T}^0\) and \(\operatorname{Bin}(K, \texttt{mtry}/(d+p))\) in \(\mathcal{T}^p\).
Hence,
\Cref{lem:mdi_decomposition} yields
\[
  \frac{\mathbb{E}[\operatorname{MDI}_{\mathcal{T}^p_{K}}(X^{(1)})]}{\mathbb{E}[\operatorname{MDI}_{\mathcal{T}^0_{K}}(X^{(1)})]}
  = \frac{1 - \left(1 - \frac{3\,\texttt{mtry}}{4(d+p)}\right)^{K}}{1 - \left(1 - \frac{3\,\texttt{mtry}}{4d}\right)^{K}} < 1.
\]
In this setting, noise features do not change the outcome of the competition for \(X^{(1)}\), but rather only make \(X^{(1)}\) eligible less often, which lowers its expected MDI.
Notice that, at depth \(K = 1\), the ratio equals \(d/(d+p)\) exactly.
As \(K\) grows, this ratio tends to \(1\), so the regularization is strongest in shallow trees.

Let us now analyze the asymptotic behavior of the expected MDI using \Cref{thm:bounds}.
The two bounds of \Cref{thm:bounds} differ only through the quantities \(\gamma_{1}\) and \(\gamma\), which satisfy
\begin{align}
  \label{eq:q_factor}
  \gamma_{1} = q\,\gamma \quad \textrm{with} \quad q = \frac{\binom{p}{\texttt{mtry}-1}}{\binom{d+p-1}{\texttt{mtry}-1}}.
\end{align}
If the $j$th feature is eligible, the \(\texttt{mtry}-1\) other eligible features form a uniform subset of the \(d+p-1\) remaining features.
The factor \(q\) is the probability that this subset contains no signal feature.
Hence, the two bounds of \Cref{thm:bounds} coincide if and only if \(q = 1\) (that is, when \(\texttt{mtry} = 1\) or \(d = 1\)).
In this setting, we retrieve the closed-form expression of \Cref{thm:data_independent_case}.
In general, the gap between the two bounds is governed by \(q\), which the following lemma controls.
\begin{lemma}\label{lem:q_bounds}
  Let \(d \geq 1\) and \(\texttt{\textup{mtry}} \in \{1,\dots,d\}\).
  Let \(p \geq \texttt{\textup{mtry}}-1\).
  Let \(q\) be as in \eqref{eq:q_factor}.
  Then, with the convention that both exponents are zero when \(\texttt{\textup{mtry}} = 1\),
  \[
    \exp\left(-\frac{(\texttt{\textup{mtry}}-1)(d-1)}{p-\texttt{\textup{mtry}}+2}\right) \leq q \leq \exp\left(-\frac{(\texttt{\textup{mtry}}-1)(d-1)}{d+p-1}\right).
  \]
\end{lemma}
According to \Cref{lem:q_bounds}, we can identify regimes in which $q$ tends to one.
Let the number \(p\) of noise features tend to infinity, where the number \(d\) of signal features and the parameter \(\texttt{mtry}\) may depend on \(p\).
Let, for all \(j \in \{1,\dots,d\}\) and all \(K \geq 0\),
\begin{equation}\label{eq:upper_bound}
  \Phi_{j}(K) = \frac{\alpha_{j}^{2}}{12}\left(1 - \left(1 - \frac{3}{4}\gamma\right)^{K}\right).
\end{equation}
\begin{corollary}\label{cor:consequences_thm_bound1}
  Let \Cref{model:linear}, \Cref{ass:coefficients} and \Cref{ass:noise_split} hold.
  Let \(d\) and \(\texttt{\textup{mtry}}\) be any functions of \(p\) such that \(\texttt{\textup{mtry}} \in \{1,\dots,d\}\) and \(\texttt{\textup{mtry}} \cdot d = o(p-\texttt{\textup{mtry}})\).
  Let \(\mathcal{T}^p\) be a noisy CART.
  Then, the following statements hold:
  \begin{enumerate}[label=(\roman*)]
    \item\label{item:cor1_profile}
      \begin{equation}\label{eq:vanishing_competition}
        \sup_{K \geq 1}\, \max_{j \in \{1,\dots,d\}} \left\lvert \frac{\mathbb{E}[\operatorname{MDI}_{\mathcal{T}^p_{K}}(X^{(j)})]}{\Phi_{j}(K)} - 1 \right\rvert \leq 1- q \xrightarrow[p \to \infty]{} 0.
      \end{equation}
    \item\label{item:cor1_linear} For all \(K \geq 1\) and all \(j \in \{1,\dots,d\}\),
      \[
        \left\lvert \frac{\mathbb{E}[\operatorname{MDI}_{\mathcal{T}^p_{K}}(X^{(j)})]}{\alpha_{j}^{2}K\gamma/16} - 1 \right\rvert \leq (1 - q) + \frac{3}{8}K\gamma.
      \]
  \end{enumerate}
\end{corollary}

\Cref{cor:consequences_thm_bound1} establishes two different types of guarantees on the expected MDI under the assumption $\texttt{mtry} \cdot d = o(p-\texttt{mtry})$. This assumption is satisfied for instance when the number of noise variables tends to infinity, while the original number of features $d$ is fixed. It is also satisfied when $d$ tends to infinity with $d^2=o(p)$, which requires a large number of noise variables.

The first statement of \Cref{cor:consequences_thm_bound1} is a uniform control of the expected MDI, independently of the depth $K$ and of the given feature $j$. For all $K'$ and all depth $K\leq K'$, assuming additionally that $\texttt{mtry}=o(p)$, the expected MDI of \(X^{(j)}\) is equivalent to the linear function \(\alpha_{j}^{2}K\gamma/16\) on $K\in \{1, \hdots, K'\}$.
Notice that both factors of \(\alpha_{j}^{2}K\gamma/16\) have a direct interpretation.
The factor \(K\gamma\) is the expected number of nodes along a branch of depth \(K\) at which \(X^{(j)}\) is eligible.
The factor \(\alpha_{j}^{2}/16\) is the variance reduction of a split on \(X^{(j)}\) at the root under \Cref{model:linear} \citep{biau2012analysis}.
Hence, in a shallow noisy CART, the expected MDI of \(X^{(j)}\) is the gain of a root split on \(X^{(j)}\) times the expected number of nodes at which \(X^{(j)}\) is eligible.
Note that, when $p \to \infty$, all expected MDI are linear functions of the depth with different slopes. Thus, even when many noise variables are added to the input vectors, the expected MDI of signal features are not identical and are still ordered with respect to the magnitude of the linear coefficients.

\subsection{Noisy CART vs Signal-only CART} \label{subsec:noisy_tree_vs_signal_only_tree}

We now compare the MDI of a noisy CART \(\mathcal{T}^p\) with that of a signal-only CART \(\mathcal{T}^0\) with the same parameter \(\texttt{mtry}\).
\Cref{subsec:bounds} shows that noise features can lower the expected MDI of the dominant feature \(X^{(1)}\) at any fixed depth, since they only make \(X^{(1)}\) eligible less often.
One may expect the same for every signal feature, since noise features lower the eligibility probability \(\gamma = \texttt{mtry}/(d+p)\) of all of them.
This intuition fails for the weakest signal feature \(X^{(d)}\), that is, the feature with the smallest coefficient \(\alpha_{d}\).
The following theorem controls the MDI of \(X^{(d)}\) in a signal-only CART at shallow depths.

\begin{theorem}\label{thm:mdi_signal_only_tree_mtry}
  Let \Cref{model:linear} and \Cref{ass:coefficients} hold.
  Let \(d \geq 2\).
  Let \(\mathcal{T}^0\) be a signal-only CART with parameter \(\texttt{\textup{mtry}} \in \{2,\dots,d\}\).
  Let \(K^{\star}_{\texttt{\textup{mtry}}} = \sum_{i=d-\texttt{\textup{mtry}}+1}^{d-1} \bigl\lceil \log_{2} (\lvert \alpha_{i} \rvert / \lvert \alpha_{d} \rvert) \bigr\rceil\).
  Then, for all \(K \in \{0,\dots,K^{\star}_{\texttt{\textup{mtry}}}\}\), almost surely,
  \[
    \operatorname{MDI}_{\mathcal{T}^0_{K}}(X^{(d)}) = 0.
  \]
\end{theorem}

\Cref{thm:mdi_signal_only_tree_mtry} states that the weakest feature \(X^{(d)}\) is never split up to depth \(K^{\star}_{\texttt{mtry}}\), which depends on the magnitude of linear model coefficients and increases with $\texttt{mtry}$. Thus \Cref{thm:mdi_signal_only_tree_mtry}
proves the masking effect in CART, the phenomenon by which stronger features prevent a weaker one from being selected \citep{louppe2013understanding, louppe2014understanding}. This phenomenon directly results from the competition between features. Indeed, \Cref{thm:mdi_signal_only_tree_mtry} only holds for \(\texttt{mtry} \geq 2\).
If this were not the case, there would be no competition between features (\(\texttt{mtry} = 1\)), and noise features would reduce the expected MDI of all signal features at every depth \(K \geq 1\), as shown in \Cref{sec:data_independent_case}.

As discussed in \Cref{subsec:bounds}, in a noisy CART \(\mathcal{T}^p_{K}\) with \(p \geq \texttt{mtry} - 1\), the event that \(X^{(d)}\) is eligible together with noise features only has positive probability \(\gamma_{1}\) at each node.
On this event, \(X^{(d)}\) is split.
Therefore, by \Cref{thm:bounds}, the MDI of \(X^{(d)}\) in \(\mathcal{T}^p_K\) has a positive lower bound for all depths \(K \geq 1\).
Thus, for any \(d\geq 2\), \(\texttt{mtry} \in \{2,\dots,d\}\), \(K \in \{1,\dots,K^{\star}_{\texttt{mtry}}\}\) and \(p \geq \texttt{mtry}-1\),
\[
  \mathbb{E}[\operatorname{MDI}_{\mathcal{T}^0_{K}}(X^{(d)})] = 0 < \mathbb{E}[\operatorname{MDI}_{\mathcal{T}^p_{K}}(X^{(d)})].
\]
Hence, adding noise features can raise the MDI of a weak signal feature at shallow depth.
Noise features thus dampen masking effects by altering the feature subsampling distribution. Thus, noisy random forests can more easily detect all variables that are associated with the output.

\section{Numerical Experiments}\label{sec:simulations}
This section is organized in two parts.
\Cref{subsec:sim_toy} validates the theoretical results of \Cref{sec:noisy_trees,sec:mdi_analysis} on a specific instance of \Cref{model:linear}, in which every empirical quantity can be compared with its theoretical counterpart.
\Cref{subsec:sim_beyond} departs from this controlled setting and asks whether the effect of noise features persists on more complex synthetic models and on real-world datasets.
All simulations are implemented in Julia \citep{julia2017}, and the source code needed to reproduce them is publicly available at \url{https://github.com/fsoonaye/noisy-rf}. More experiments can be found in \Cref{app:simulations}.

\subsection{Validating our Theory on a Toy Model}\label{subsec:sim_toy}
Throughout this subsection, we consider \Cref{model:linear} with \(d=3\) signal features and \(\alpha = (-81, 31, 14)\), that is
\begin{align}\label{eq:linear_model_exp}
  Y = -81X^{(1)} + 31X^{(2)} + 14X^{(3)} + \varepsilon,
\end{align}
with \(\mathbf{X} \sim \mathcal{U}\left([0,1]^d\right)\) and \(\varepsilon \sim \mathcal{N}(0,\sigma^{2})\).
The noise variance \(\sigma^2\) is set so that the noise accounts for \(5\%\) of the total variance of \(Y\).
The vector \(\alpha\) satisfies \Cref{ass:coefficients}, and has been arbitrarily chosen. We have tested several other choices for $\alpha$, which all lead to the same qualitative behavior.
We add \(p\) i.i.d.\ noise features to the input, sampled from \(\mathcal{N}(0,1)\) independently of \((\mathbf{X}, Y)\).
Letting \((\mathbf{X}^p, Y)\) be the extended input/output vector, we generate \(n = 400\,000\) i.i.d.\ observations distributed as \((\mathbf{X}^p, Y)\).
Each tree is trained on the augmented data \((\mathbf{X}^p, Y)\), which contains the \(d\) signal features and the \(p\) noise features, with the hyperparameters \texttt{maxdepth} = 15, \texttt{mtry} = 2 and \texttt{nodesize} = 5. The large sample size \(n = 400\,000\) ensures that even the deepest nodes at depth $\texttt{maxdepth}=15$ contain enough observations for the splits to be statistically significant.
To analyze the MDI as a function of tree depth, we compute it on trees truncated at depths ranging from 1 to \texttt{maxdepth}.
Each reported value is averaged over \(M = 1000\) trees, with 95\% Gaussian confidence intervals.

\subsubsection{Noisy CART vs Signal-only CART}

\begin{figure}[H]
  \centering
  \includegraphics[width=\textwidth]{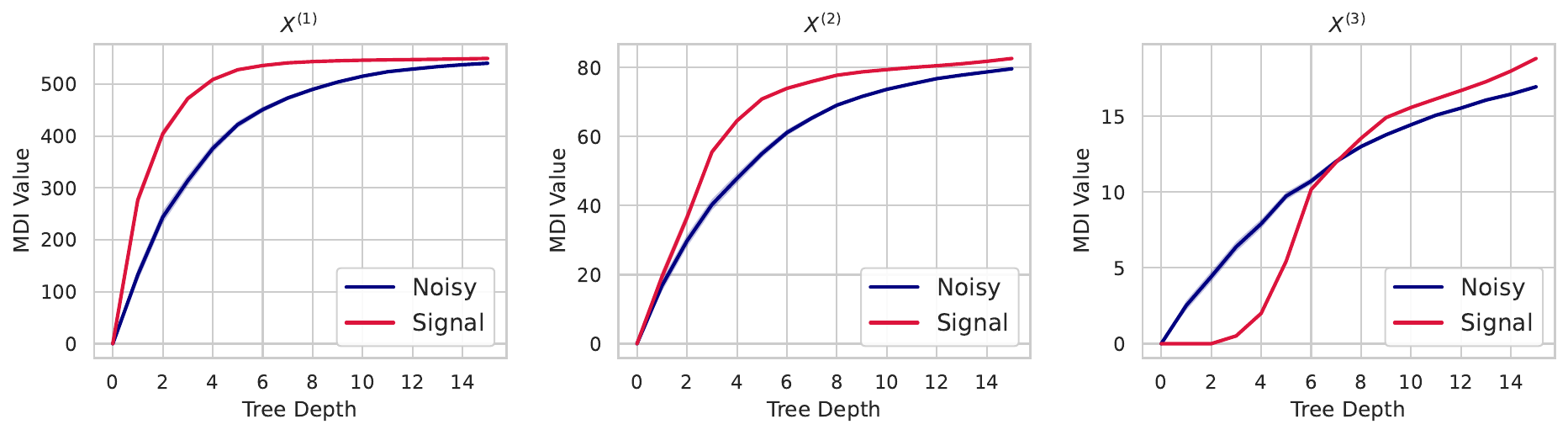}
  \caption{A comparison of empirical MDI between a noisy CART \(\mathcal{T}^p\) (blue line) with \(p=3\) and a signal-only CART \(\mathcal{T}^0\) (red line). Each subplot corresponds to a signal feature.}
  \label{fig:mdi_x_diff_comparison}
\end{figure}

\Cref{fig:mdi_x_diff_comparison} compares, for each signal feature, the MDI of a noisy CART \(\mathcal{T}^p\) with \(p = 3\) and of a signal-only CART \(\mathcal{T}^0\).
In the signal-only CART, the MDI of the weakest feature \(X^{(3)}\) remains exactly zero up to depth \(K = 2\), and becomes positive at \(K = 3\).
\Cref{thm:mdi_signal_only_tree_mtry} predicts this threshold exactly, since
\[
  K^{\star}_{2} = \Bigl\lceil \log_{2}\frac{\lvert\alpha_{2}\rvert}{\lvert\alpha_{3}\rvert} \Bigr\rceil = \Bigl\lceil \log_{2}\frac{31}{14} \Bigr\rceil = 2.
\]
Indeed, with \(\texttt{mtry} = 2\), if \(X^{(3)}\) is eligible, it always competes with \(X^{(1)}\) or \(X^{(2)}\), and by \Cref{lem:CART_indicators} it can only win once \(X^{(2)}\) has been split twice along the branch, that is, at depth \(2\) at the earliest.

In the noisy CART, by contrast, \(X^{(3)}\) can be drawn alongside a noise feature and can thus be split starting from the root, so its MDI is positive from depth \(1\) onward.
Adding noise features therefore inflates the MDI of \(X^{(3)}\) at shallow depths, until the MDI of the signal-only CART overtakes that of the noisy CART around depth \(7\).
At large depths, unlike the MDI of the other features, the MDI of \(X^{(3)}\) does not flatten in either tree.
Since \(X^{(3)}\) loses most competitions against the stronger features, it is split less often along each branch, and these few splits are not enough for its MDI to reach its stationary regime.

\subsubsection{Theoretical Bounds on the MDI}

\begin{figure}[H]
  \centering
  \includegraphics[width=\linewidth]{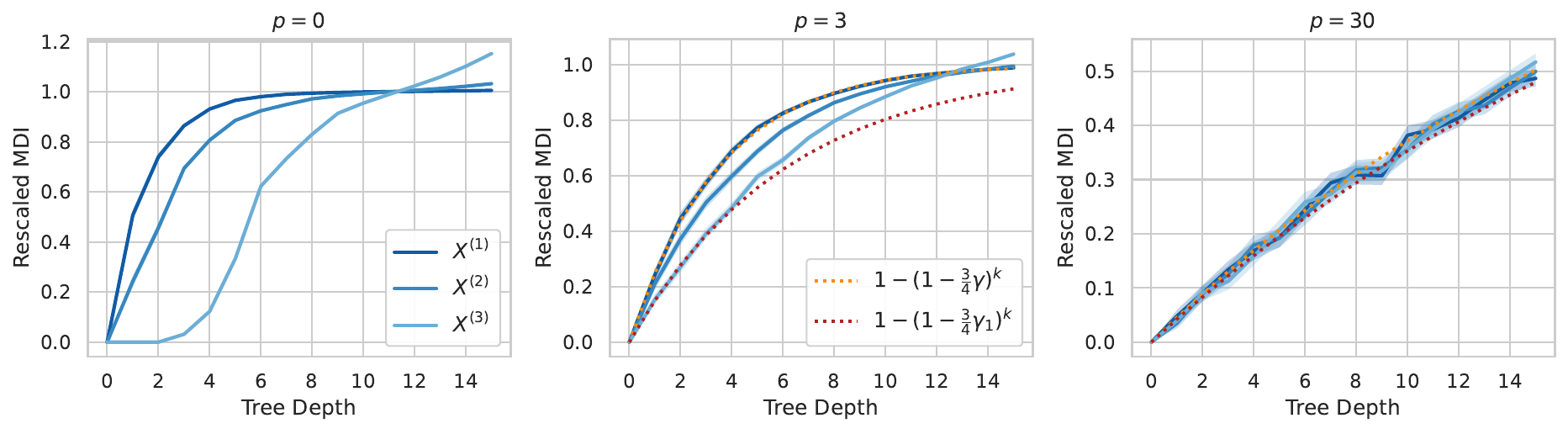}
  \caption{A comparison of the MDI of signal features in a noisy CART \(\mathcal{T}^p\) with varying levels of noise \(p\). From left to right, \(p=0\), \(p=3\), and \(p=30\). The MDI of each feature \(X^{(j)}\) is divided by its limit \(\alpha_j^2/12\). Dotted lines represent the lower and upper bounds of \Cref{thm:bounds}.}
  \label{fig:mdi_comparison}
\end{figure}

\Cref{fig:mdi_comparison} displays, for \(p \in \{0, 3, 30\}\), the MDI of each signal feature \(X^{(j)}\) computed with a tree of depth $K$ divided by its limit \(\alpha_j^2/12\), that is, the fraction of its limiting value reached at depth \(K\).
All curves therefore converge to \(1\).
The bounds of \Cref{thm:bounds} (dotted lines in \Cref{fig:mdi_comparison}) then read \(1-(1-\frac{3}{4}\gamma_1)^K\) and \(1-(1-\frac{3}{4}\gamma)^K\), which no longer depend on the feature \(j\).
All MDI curves of \Cref{fig:mdi_comparison} lie between the two bounds of \Cref{thm:bounds}.
The only exceptions occur at large depths or for many noise features, where more observations or more trees would be needed to estimate the expected MDI accurately.
As \(p\) increases, the two bounds move closer, and all rescaled MDI curves approach the same linear function, as predicted in \Cref{subsec:bounds}.
Indeed, when the noise features are numerous, the competition between the signal features decreases, and the split at each node is driven by the probability that a given variable is eligible.
In this regime, the (unnormalized) MDI of every signal feature increases linearly with the depth, with a slope that depends on the magnitude of the corresponding coefficient in the linear model. Thus, even in the presence of noise variables, MDI still ranks input variables correctly, based on their corresponding linear coefficient.

\subsubsection{Agreement with the Markov Chain}

\Cref{thm:markov_chain} describes the split counts \(G_{(k,\ell)}\) along a branch of a noisy tree as a Markov chain.
Through \Cref{lem:mdi_decomposition}, this chain yields the expected MDI of every signal feature at every depth, and not only bounds on it.
We estimate this expectation \(\mathbb{E}[\operatorname{MDI}_{\mathcal{T}^p_{K}}(X^{(j)})]\) by Monte Carlo, averaging over \(10\,000\) independent runs of the chain.
We compare it with the empirical MDI of a noisy random forest:
\begin{align*}
\frac{1}{M} \sum_{m=1}^M \widehat{\operatorname{MDI}}_{\mathcal{T}_{K,m}^p}(X^{(j)}),
\end{align*}
where \(\mathcal{T}_{K,1}^p, \dots, \mathcal{T}_{K,M}^p\) are \(M = 100\) independent realizations of a generic noisy CART \(\mathcal{T}^p_K\).
Taking the expectation as the reference, we measure the gap between them by the mean relative deviation across depths
\[
  \Delta_j = \frac{1}{\lvert\mathcal{K}_j\rvert}\sum_{K\in\mathcal{K}_j} \frac{\bigl|\frac{1}{M} \sum_{m=1}^M \widehat{\operatorname{MDI}}_{\mathcal{T}_{K,m}^p}(X^{(j)}) - \mathbb{E}[\operatorname{MDI}_{\mathcal{T}^p_{K}}(X^{(j)})]\bigr|}{\mathbb{E}[\operatorname{MDI}_{\mathcal{T}^p_{K}}(X^{(j)})]},
\]
where \(\mathcal{K}_j\) is the set of depths \(K \in \{1,\dots,\texttt{maxdepth}\}\) with \(\mathbb{E}[\operatorname{MDI}_{\mathcal{T}^p_{K}}(X^{(j)})] > 0\) and \(\texttt{maxdepth} = 15\).
\Cref{tab:markov_deviation} reports \(\Delta_j\), in percent, for \(n \in \{1\,000,\ 10\,000,\ 100\,000,\ 400\,000\}\) and \(p \in \{0, 3, 9\}\).
Each group of columns corresponds to a number $p$ of noise variables, and each column to a signal feature.
Each entry is reported with a 95\% bootstrap interval, computed from 200 replicates that resample the \(M = 100\) trees and the \(10\,000\) chain runs.
A single dataset is drawn for each \(n\), so the intervals do not account for the randomness of the data.

Three behaviors stand out.
First, the deviation $\Delta_j$ globally decreases as \(n\) grows.
This is expected, since \Cref{thm:markov_chain} describes the theoretical CART.
A larger sample brings the empirical splits closer to the theoretical ones and provides a more accurate estimation of the variance in the leaves.

Second, the deviations of \(X^{(1)}\) and \(X^{(2)}\) generally grow with \(p\) for most values of \(n\).
Adding noise features changes the distribution of the eligible variables at each node, as discussed in \Cref{sec:mdi_analysis}.
This adds randomness to the cuts.
For noisy and signal-only CART alike, averaging over more trees (larger $M$) would reduce the gap with the chain.

In contrast, the deviation of \(X^{(3)}\) does not grow with \(p\).
Noise features still add randomness to the cuts, but they also dampen the masking effect discussed in \Cref{subsec:noisy_tree_vs_signal_only_tree}.
Without noise features, the stronger features \(X^{(1)}\) and \(X^{(2)}\) mask \(X^{(3)}\), which is rarely split.
Noise features reduce this competition, so that \(X^{(3)}\) is split more often and its MDI is better estimated, for instance when $n=10\,000$. For other values of $n$, this effect seems to be compensated by the increased deviation described before for $X^{(1)}$ and $X^{(2)}$, so that, overall, the deviation of \(X^{(3)}\) remains of the same order for all values of \(p\).

Third, the weaker the feature, the larger the deviation, and \(X^{(3)}\) always deviates the most.
In line with \Cref{thm:mdi_signal_only_tree_mtry}, a weaker feature is split only at larger depths.
At these depths, the cells contain few observations, and the corresponding cuts have a high variance.
This effect is strongest for small \(n\).
It fades as \(n\) grows, and the deviation of \(X^{(3)}\) decreases with \(n\) like that of the other features.
Hence, this experiment supports the Markov chain of \Cref{thm:markov_chain} as an accurate model of the split counts along a branch of a decision tree trained on \Cref{model:linear}.

\begin{table}[H]
  \centering
  \resizebox{\textwidth}{!}{%
    \begin{tabular}{l ccc ccc ccc}
      \toprule
      & \multicolumn{3}{c}{\(p = 0\)} & \multicolumn{3}{c}{\(p = 3\)} & \multicolumn{3}{c}{\(p = 9\)} \\
      \cmidrule(lr){2-4} \cmidrule(lr){5-7} \cmidrule(lr){8-10}
      & \(X^{(1)}\) & \(X^{(2)}\) & \(X^{(3)}\) & \(X^{(1)}\) & \(X^{(2)}\) & \(X^{(3)}\) & \(X^{(1)}\) & \(X^{(2)}\) & \(X^{(3)}\) \\
      \midrule
      \(n = 1\,000\) & \(1.7 \pm 0.7\) & \(17.5 \pm 2.6\) & \(68.2 \pm 11.5\) & \(6.7 \pm 1.9\) & \(19.7 \pm 3.6\) & \(65.8 \pm 4.1\) & \(12.0 \pm 3.4\) & \(21.1 \pm 4.7\) & \(80.6 \pm 7.2\) \\
      \(n = 10\,000\) & \(1.2 \pm 0.7\) & \(6.0 \pm 1.4\) & \(64.1 \pm 11.1\) & \(4.2 \pm 2.0\) & \(7.3 \pm 2.4\) & \(39.0 \pm 3.9\) & \(3.4 \pm 2.9\) & \(8.3 \pm 3.5\) & \(43.3 \pm 6.5\) \\
      \(n = 100\,000\) & \(0.8 \pm 0.7\) & \(4.2 \pm 1.7\) & \(13.4 \pm 3.3\) & \(2.0 \pm 1.9\) & \(5.0 \pm 2.3\) & \(13.6 \pm 3.5\) & \(3.7 \pm 3.0\) & \(3.6 \pm 3.0\) & \(12.6 \pm 4.5\) \\
      \(n = 400\,000\) & \(0.6 \pm 0.8\) & \(1.3 \pm 1.4\) & \(5.8 \pm 3.3\) & \(2.3 \pm 1.7\) & \(1.9 \pm 1.9\) & \(4.6 \pm 2.3\) & \(6.2 \pm 4.0\) & \(4.8 \pm 3.5\) & \(8.9 \pm 3.9\) \\
      \bottomrule
    \end{tabular}%
  }
  \caption{Mean relative deviation \(\Delta_j\) (in \%) between the mean empirical MDI for a noisy CART \(\mathcal{T}^p_K\) and the expected MDI computed with the Markov chain defined as in \Cref{thm:markov_chain}.}
  \label{tab:markov_deviation}
\end{table}

\subsection{Are noise features useful in practice?}\label{subsec:sim_beyond}

The mechanism behind \Cref{prop:noisy_tree_complexity}, namely noise splits that deepen the tree without refining the partition, does not rely on the linear structure of \Cref{model:linear}.
It shrinks the number of effective leaves geometrically with depth, which acts as a regularization mechanism on the tree structure.
We therefore expect the inclusion of noise features to improve predictive performance in low SNR regimes, where regularization is most beneficial. This phenomenon has already been observed by
\citet{mentch2022getting} for a linear regression model and real-world data sets, in particular when noise features are correlated with some original input features. We complement the experiments in \citet{mentch2022getting} by focusing solely on noise variables generated independently of the original features.

In all the experiments below, we study the predictive performance of random forests composed of noisy CART, trained on $d+p$ input features, with the $d$ original features and $p$ additional noise variables.
To determine if additional noise features have a similar effect to split randomization on predictive performance of random forests, we fix $\texttt{mtry}=d$ regardless of the number of noise features.
Thus, at every node of every tree, \(d\) features are drawn among the \(d + p\) available features. More precisely, for all datasets, we append \(p\) i.i.d.\ noise features sampled from \(\mathcal{N}(0,1)\) independently of \((\mathbf{X}, Y)\), with \(p\) ranging from \(0\) to \(200\).
When \(p = 0\), every feature is a candidate at every node, and the procedure reduces to bagging.
When \(p > 0\), only \(d\) of the \(d + p\) features are candidates at each node, and we refer to the procedure as a forest with noise features.
Each forest is composed of \(M = 100\) trees, grown on independent bootstrap samples, that is, on \(n\) observations drawn with replacement among the \(n\) training observations.
Trees are fully grown, with no maximal depth and \(\texttt{nodesize} = 2\), so that a node is split as long as it contains at least two observations.
These values are the default ones of the random forest implementation of \texttt{DecisionTree.jl}\footnote{\url{https://github.com/JuliaAI/DecisionTree.jl}} for regression.
We evaluate the performance of this noisy RF on a variety of (non-linear) regression models and real-world datasets. Predictive performance is measured via the relative MSE on a test set.

\subsubsection{Synthetic Data}

We consider two nonlinear models with interactions, taken from \citet{biau2016cobra}.

\begin{model}\label{model:sim_interactions}
  Let \(d = 8\).
  The regression model is given by
  \[
    Y = X^{(1)}X^{(2)} + (X^{(3)})^2 - X^{(4)}X^{(6)} + X^{(7)}X^{(8)} - (X^{(5)})^2 + \varepsilon,
  \]
  where \(\mathbf{X} \sim \mathcal{U}([-1,1]^d)\) and \(\varepsilon \sim \mathcal{N}(0, \sigma^2)\) is a noise variable independent of \(\mathbf{X}\).
\end{model}

\begin{model}\label{model:sim_mixed}
  Let \(d = 6\).
  The regression model is given by
  \[
    Y = (X^{(1)})^2 + (X^{(2)})^2 X^{(3)} e^{-\lvert X^{(4)} \rvert} + X^{(5)} - X^{(6)} + \varepsilon,
  \]
  where \(\mathbf{X} \sim \mathcal{U}([-1,1]^d)\) and \(\varepsilon \sim \mathcal{N}(0, \sigma^2)\) is a noise variable independent of \(\mathbf{X}\).
\end{model}

The variance of the noise \(\sigma^2\) is chosen to match a prescribed target \(\text{SNR} = \mathbb{V}(f(\mathbf{X}))/\sigma^2\), where \(f\) is the regression function. Predictive performance is measured by the relative test error, defined as the mean squared error computed on an independent, randomly generated test set of \(1\,000\) observations, scaled by \(\sigma^2\).
A decrease of the relative error as \(p\) grows means that adding noise features improves prediction.

\begin{figure}[H]
  \centering
  \includegraphics[width=\textwidth]{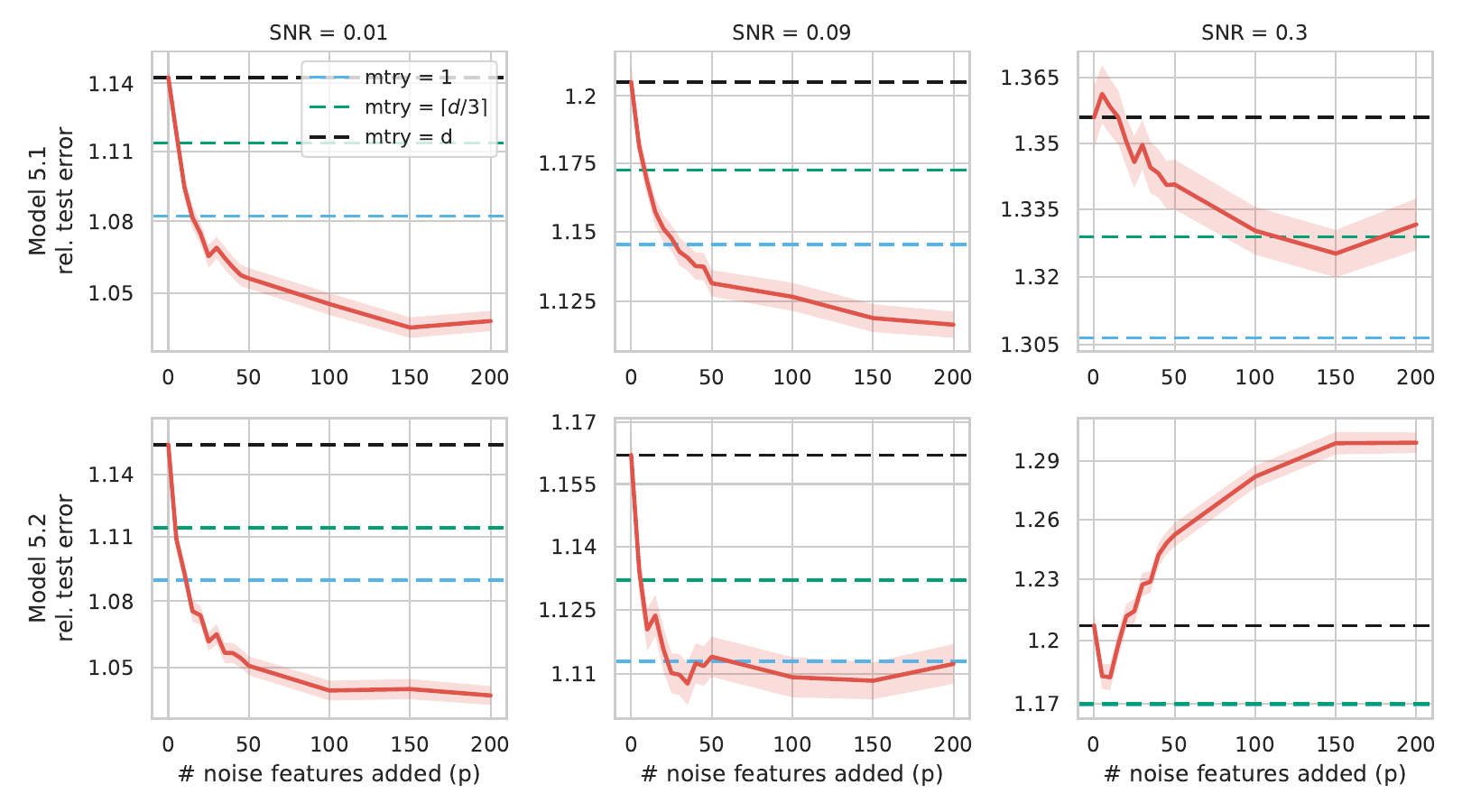}
  \caption{Relative test error of random forests with \(\texttt{mtry} = d\) for \Cref{model:sim_interactions,model:sim_mixed} with varying numbers of added noise features \(p\). Each row corresponds to a model. Each column corresponds to an SNR level. Red lines represent random forests with \(\texttt{mtry} = d\) and \(p\) added noise features. Dashed lines represent random forests without added noise features, for different values of \(\texttt{mtry}\).}
  \label{fig:beyond_synthetic}
\end{figure}

\Cref{fig:beyond_synthetic} displays the relative error of forests with noise features on \Cref{model:sim_interactions,model:sim_mixed} as a function of \(p\), for \(\text{SNR} \in \{0.01, 0.09, 0.3\}\).
The other synthetic models of our study are described and reported in \Cref{app:synthetic_models}.

Dashed lines show random forests without noise features, for \(\texttt{mtry} \in \{1, \lceil d/3 \rceil, d\}\).
At the two lowest SNR levels, the relative error decreases with \(p\) on both models.
The decrease is gradual and slows down as \(p\) grows.
After a few dozen noise features, forests with noise features outperform all the random forest references.
The one exception is \Cref{model:sim_mixed} at \(\text{SNR} = 0.09\), where the error levels off at that of a random forest with \(\texttt{mtry} = 1\).

At \(\text{SNR} = 0.3\), the gain vanishes.
On \Cref{model:sim_interactions}, the error still decreases, but slowly, and  stays above that of a random forest with \(\texttt{mtry} = 1\).
On \Cref{model:sim_mixed}, the error decreases slightly with the first few noise features and then increases steadily.
At large \(p\), it is well above that of bagging without noise features.

Unlike \(\texttt{mtry}\), which must lie in \(\{1,\dots,d\}\), the number of added noise features is unbounded.
Noise features can thus regularize more strongly than \(\texttt{mtry} = 1\).
Such strong regularization is beneficial at low SNR, where forests with noise features outperform random forests with the default \(\texttt{mtry}\) (\Cref{fig:beyond_synthetic}).

\subsubsection{Real-world datasets}

We consider three low-dimensional regression datasets from the UCI repository\footnote{\url{https://archive.ics.uci.edu/}}, summarized in \Cref{tab:datasets}.
Since the SNR of a real dataset is unknown, we control it by corrupting the response, replacing \(Y\) by \(\tilde{Y} = Y + \eta\), where \(\eta \sim \mathcal{N}(0, \sigma^2)\) is independent of the data. We choose \(\sigma^2 = \smash{\widehat{\mathbb{V}}}[Y] / \lambda\), for $\lambda \in \{0.01, 0.09, 0.3\}$ so that the resulting SNR of the corresponding model is upper bounded by $\lambda$.
The same protocol is used by \citet{mentch2020randomization,mentch2022getting} on real data.
The corruption is applied before splitting the data at random into 80\% training and 20\% test observations.
We report the test MSE divided by \(\sigma^2\).

\begin{table}[H]
  \centering
  \begin{tabular}{lcc}
    \toprule
    Dataset & \(d\) & \(n\) \\
    \midrule
    Abalone Age [\texttt{abalone}]   & 8  & 4177 \\
    Boston Housing [\texttt{boston}] & 13 & 506  \\
    Solar Flare [\texttt{solar}]     & 10 & 1066 \\
    \bottomrule
  \end{tabular}
  \caption{Summary of the real datasets (\(d\): number of features; \(n\): number of samples).}
  \label{tab:datasets}
\end{table}

\begin{figure}[H]
  \centering
  \includegraphics[width=\textwidth]{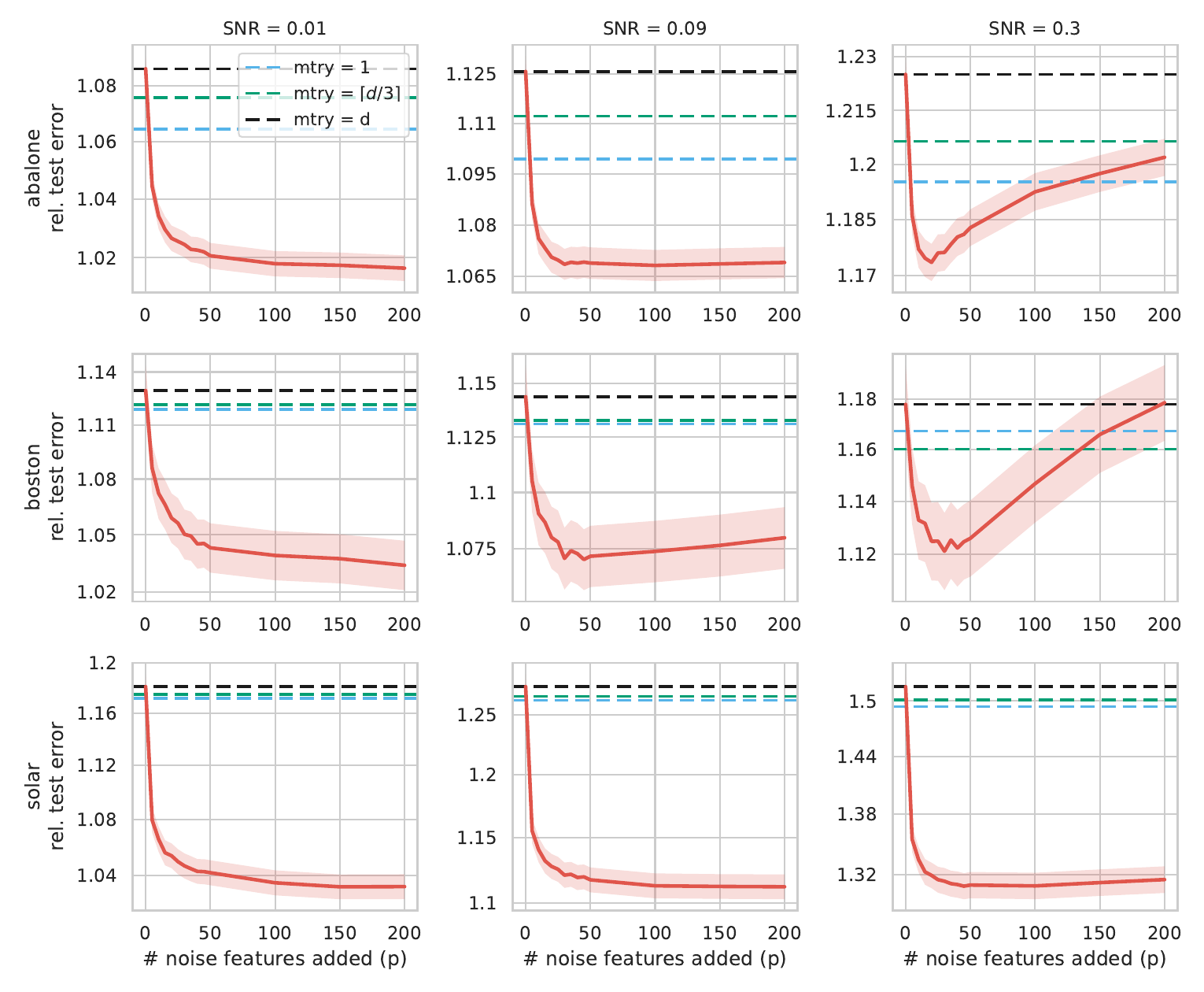}
  \caption{A comparison of the relative test error ($MSE/\sigma^2$) of random forests with $\texttt{mtry} = d$ with varying numbers of added noise features \(p\) on real-world datasets. Each row corresponds to a dataset of \Cref{tab:datasets}. Each column corresponds to an SNR level. Red lines represent random forests with \(\texttt{mtry} = d\) and \(p\) added noise features. Dashed lines represent random forests without added noise features, for different values of \(\texttt{mtry}\).}
  \label{fig:beyond_real}
\end{figure}

\Cref{fig:beyond_real} displays the relative test error as a function of \(p\), with the same random forest references as in \Cref{fig:beyond_synthetic} ($\texttt{mtry} \in \{1, \lceil d/3\rceil, d\}$).
The real datasets show sharper and more robust gains than the synthetic models.
On every dataset, the error drops steeply with the first few noise features and then flattens.
Over this range, forests with noise features outperform all the random forest references.
Besides, contrary to the synthetic models, such performance holds at every SNR level, including \(\text{SNR} = 0.3\).

As on \Cref{model:sim_mixed}, the gain does not persist at large \(p\) when the SNR is high.
On \texttt{abalone} and \texttt{boston} at \(\text{SNR} = 0.3\), the error reaches a minimum after a few dozen noise features and then increases.
At \(p = 200\), it exceeds that of a random forest with \(\texttt{mtry} = 1\) on \texttt{abalone}, and it is as high as the error of plain bagging ($\texttt{mtry}=d$) on \texttt{boston}.
Unlike on \texttt{abalone} and \texttt{boston}, the error on \texttt{solar} does not increase again at any SNR level we tested, which we attribute to its response being already much noisier, so that corrupting it yields an actual SNR well below the target one.

\subsection{Summary of the Experiments}
On the toy model of \Cref{subsec:sim_toy}, the experiments confirm our results on the population MDI of noisy CART.
Indeed, the deviation between the empirical MDI and the expected MDI given by the Markov chain of \Cref{thm:markov_chain} decreases as the sample size \(n\) grows.
This is expected, since a larger sample brings the empirical splits closer to the theoretical ones and leaves more observations in the deepest nodes.
Furthermore, the bounds of \Cref{thm:bounds} hold at every depth, and they move closer together as \(p\) grows, so that the MDI of all signal features grow linearly, with slopes that depend on the linear model coefficients.
Finally, the depth at which the weakest feature is first split in a signal-only CART matches exactly the threshold of \Cref{thm:mdi_signal_only_tree_mtry}, whereas noise features allow this feature to be split from the root.
Hence, noise features raise the MDI of weak features in shallow trees, which dampens the masking effect. Interestingly, even in the presence of noise features, the MDI expectation still allows us to rank features according to the magnitude of the linear model coefficients.

Although our theory is derived for the linear model, the gain in predictive accuracy carries over to nonlinear models with interactions and to real datasets.
In every setting, noise features improve predictive accuracy at low SNR, where forests with noise features and fixed $\texttt{mtry}$ match or outperform every original random forest we tested for different values of $\texttt{mtry}$. This gain fades or may even reverse as the SNR grows.
This is precisely the behavior expected from a regularization mechanism, whose benefit is greatest when the data are noisiest.
These results therefore strongly suggest that the regularization we prove for linear models, namely fewer effective leaves (\Cref{prop:noisy_tree_complexity}), is also at work beyond them.
Our experiments thus reinforce the link between the SNR and the usefulness of adding noise features, in line with \citet{mentch2022getting}.

\section{Conclusion}\label{sec:conclusion}

\paragraph{Summary.} In this paper, we formalized the concept of a noisy CART: a traditional CART where independent noise features are added to the input space.
Throughout this paper, we studied the impact of these artificially added noise features on tree complexity and feature importance.
Using known properties of noise features \citep{louppe2013understanding, ishwaran2015effect}, we developed a theory about noisy CART for a linear regression model with independent uniform features.
In such settings, we proved that split counts form Markov chains, and used this connection to deepen our understanding of noisy CART.
First, we prove that adding noise features reduces tree complexity, measured via the effective number of leaves at fixed depth.
Therefore, adding noise features acts as a regularization mechanism on truncated CART.
Second, we establish new results on the MDI expectation, notably tight lower and upper bounds, which yield the exact MDI expectation behavior when the number of noise features tends to infinity.
However, even when the signal features are drowned in many noise features, the expected MDI still ranks them according to the magnitude of their coefficients.
Counterintuitively, we prove that adding artificial noise features may actually help detect weak signal features by dampening the so-called masking effect at small tree depth.

Our experiments confirm these results in practice.
The empirical MDI agrees with the expected MDI given by our Markov chain and lies within our bounds.
We also tested noisy CART beyond the linear model, on nonlinear models with interactions and on real datasets.
At low SNR, random forests with \(\texttt{mtry} = d\) and added noise features match or outperform random forests for every value of \(\texttt{mtry}\) we tested, and this gain fades as the SNR grows.
This is the behavior expected from a regularization mechanism, which strongly suggests that the regularization we prove for linear models also holds for more complex models.

Overall, this analysis brings new theoretical insights on the MDI in the presence of noise features, and on their role as a regularization mechanism for random forests.

\paragraph{Limitations and Future Work.} Our analysis strongly relies on the linear model assumption with independent uniform features. Extending our analysis to other types of regression model is definitely an interesting perspective. However, to the best of our knowledge, all exact analyses of the CART-split criterion use the linear assumption, because of the mathematical difficulty of carrying out exact calculations for other regression models. We want to highlight two future work directions here. First, we proved that adding noise features acts as a regularization mechanism on the tree (via its complexity and its MDI), which can be unlimited (by drawing more noise features) contrary to the regularization induced by $\texttt{mtry} \in \{1, \hdots, d\}$. Adding noise variables changes the distribution of eligible signal features. This distribution, characterized by \Cref{lem:gamma_0}, gives different probabilities to signal feature sets of different sizes. We can then use this new distribution directly instead of generating noise variables and study the regularization and predictive performance of random forests built with this new distribution. Second, since we have analyzed the impact of input noise features on the MDI, a natural research question is to analyze their impact on the other importance measure used in random forests, the Mean Decrease in Accuracy (MDA) \citep[][]{breiman2001random}. Such an analysis could help understand how noise features impact other models, as MDA can be used in any supervised learning algorithm.

\appendix
\crefalias{section}{appendix}
\crefalias{subsection}{appendix}
\clearpage
\section{Proofs}\label{sec:appendix_proofs}

\subsection{Notation}\label{app:notation}

For any vector $\mathbf{v} = (v_1,\dots,v_m)$ and index $j \in \{1,\dots,m\}$, we write $\mathbf{v}^{(-j)}$ for the vector $(v_1,\dots,v_{j-1},v_{j+1},\dots,v_m)$ obtained by removing the $j$-th coordinate. Similarly, if $A = \prod_{i=1}^m A_{i}$, we write $A^{(-j)} = \prod_{i \neq j}A_{i}$. For any integer $n \geq 1$, a \emph{box of dimension $n$} is a set of the form $\prod_{i=1}^{n} [a^{i}, b^{i}] \subseteq [0,1]^{n}$, where $a^{i} \leq b^{i}$ for all $i \in \{1,\dots,n\}$. We write $[0,1]^{\geq d}$ for the collection of all boxes of dimension at least $d$.
For any integer $n \geq 1$, the space $[0,1]^{n}$ is equipped with the Lebesgue measure $\lambda_{\text{Leb}}$.
Cells are written as closed boxes, although \eqref{eq:var_red} sends the points with \(x^{(j)} < z\) to the left child and the points with \(x^{(j)} \geq z\) to the right child.
The two descriptions differ only on hyperplanes, which have zero Lebesgue measure.
Since \(\mathbf{X}^{p}\) admits a density with respect to the Lebesgue measure, this difference changes no probability, variance or Lebesgue measure in what follows.

For any node \((k,\ell) \in \mathcal{N}_K\), we define the ancestor function
\begin{align*}
  \tau_{(k,\ell)} \colon \{0,\dots,k\} &\to \mathcal{N}_K \\
  m &\mapsto \left(m,\ \left\lfloor \frac{\ell}{2^{k-m}} \right\rfloor\right).
\end{align*}
The ancestor of \((k,\ell)\) at depth \(m\) is the node \(\tau_{(k,\ell)}(m)\), and \(\tau_{(k,\ell)}(m) \in \mathcal{N}_m\).
In particular, \(\tau_{(k,\ell)}(k) = (k,\ell)\) and \(\tau_{(k,\ell)}(0) = (0,0)\).
The full path from the root to node \((k,\ell)\) is
\[
  \tau_{(k,\ell)}(0) \rightarrow \tau_{(k,\ell)}(1) \rightarrow \cdots \rightarrow \tau_{(k,\ell)}(m) \rightarrow \cdots \rightarrow \tau_{(k,\ell)}(k) = (k,\ell).
\]
Along this path, each ancestor \(\tau_{(k,\ell)}(m+1)\) is one of the two children of \(\tau_{(k,\ell)}(m)\), a node \((m,\ell')\) having left child \((m+1,2\ell')\) and right child \((m+1,2\ell'+1)\).
We encode the branch taken at depth \(m\) by the \emph{direction function}
\begin{equation}\label{eq:direction_function}
  d_{(k,\ell)}(m) = \left\lfloor \frac{\ell}{2^{k-m-1}} \right\rfloor \bmod 2 \in \{0,1\},
  \qquad m \in \{0,\dots,k-1\},
\end{equation}
with \(d_{(k,\ell)}(m) = 0\) if \(\tau_{(k,\ell)}(m+1)\) is the left child of \(\tau_{(k,\ell)}(m)\) and \(d_{(k,\ell)}(m) = 1\) if it is the right child.

\subsection{Proofs of \texorpdfstring{\Cref{sec:noisy_trees}}{Section 3}}\label{app:proofs_noisy_trees}

\begin{proof}[Proof of \Cref{lem:var_red_noise}]
  Let \(A=\prod_{i=1}^{d+p}[a^{i},b^{i}] \subseteq [0,1]^{d+p}\) be a generic cell in \(\mathcal{T}^p\).
  If \(A\) has zero Lebesgue measure, its CART-split criterion is computed on \(A^{X} \times [0,1]^{p}\), by the convention of \Cref{sec:noisy_tree_complexity}.
  We may thus assume that \(\lambda_{\text{Leb}}(A) > 0\), so that \(a^{i} < b^{i}\) for all \(i \in \{1,\dots,d+p\}\) and \(\mathbb{P}(\mathbf{X}^p \in A) > 0\).
  Let \((j,z)\in\mathcal{C}_A\) with \(j\in \{d+1,\dots,d+p\}\).
  Let \(A_L=\{x\in A:x^{(j)}<z\}\) and \(A_R=\{x\in A:x^{(j)}\geq z\}\), so that
  \begin{equation}\label{eq:var_red_noise_proof}
    L_A(j,z) = \mathbb{V}(Y\mid\mathbf{X}^p\in A)
    - p_L\mathbb{V}(Y\mid\mathbf{X}^p\in A_L)
    - p_R\mathbb{V}(Y\mid\mathbf{X}^p\in A_R),
  \end{equation}
  where \(p_{L} = \mathbb{P}(\mathbf{X}^p \in A_L \mid \mathbf{X}^p \in A)\) and \(p_{R} = \mathbb{P}(\mathbf{X}^p \in A_R \mid \mathbf{X}^p \in A)\), with the convention that a term of zero weight \(p_L\) or \(p_R\) is zero.
  Observe that, for \(j \in \{d+1,\dots,d+p\}\), the \(j\)-th coordinate of \(\mathbf{X}^{p}\) is a noise variable \(Z^{(j)}\).
  By \Cref{lem:coord_independence}~\ref{item:indep_noise}, \(Z^{(j)}\) is independent of \(((\mathbf{X}^p)^{(-j)}, Y)\).

  \emph{Edge cuts.}
  Assume that \(z = a^{j}\).
  Then, \(A_L = \emptyset\) and \(A_R = A\).
  Hence, \(p_L = 0\), \(p_R = 1\) and \(L_A(j,z) = \mathbb{V}(Y\mid\mathbf{X}^p\in A) - \mathbb{V}(Y\mid\mathbf{X}^p\in A) = 0\).
  Assume now that \(z = b^{j}\).
  Then, \(A_R \subseteq \{x \in A : x^{(j)} = b^{j}\}\).
  Since \(Z^{(j)}\) is absolutely continuous, \(p_R = 0\), and \(A_L\) coincides with \(A\) up to an event of probability zero.
  Hence, \(p_L = 1\) and \(L_A(j,z) = 0\) as well.

  \emph{Inner cuts.}
  Assume that \(a^{j} < z < b^{j}\).
  Let
  \begin{align*}
    \{\mathbf{X}^p\in A\}   &= \{(\mathbf{X}^p)^{(-j)}\in A^{(-j)}\}\cap\{Z^{(j)}\in[a^j,b^j]\},\\
    \{\mathbf{X}^p\in A_L\} &= \{(\mathbf{X}^p)^{(-j)}\in A^{(-j)}\}\cap\{Z^{(j)}\in[a^j,z)\},\\
    \{\mathbf{X}^p\in A_R\} &= \{(\mathbf{X}^p)^{(-j)}\in A^{(-j)}\}\cap\{Z^{(j)}\in[z,b^j]\}.
  \end{align*}
  Let \(E = \{(\mathbf{X}^p)^{(-j)} \in A^{(-j)}\}\).
  Let \(I \in \{[a^j, z),\, [z, b^j],\, [a^j, b^j]\}\).
  The event \(\{Z^{(j)} \in I\}\) is independent of the pair \((Y, \mathbbm{1}_{E})\), since \(Z^{(j)}\) is independent of \(((\mathbf{X}^p)^{(-j)}, Y)\).
  Moreover, \(\mathbb{P}(E) > 0\), since \(\mathbb{P}(\mathbf{X}^p \in A) > 0\).
  The interval \(I\) has positive length and is included in \([0,1]\), the support of \(Z^{(j)}\), so that \(\mathbb{P}(Z^{(j)} \in I) > 0\).
  By independence, \(\mathbb{P}(E \cap \{Z^{(j)} \in I\}) = \mathbb{P}(E)\,\mathbb{P}(Z^{(j)} \in I) > 0\).
  Applying \Cref{lem:irrelevant_cond} with \(U = Y\) and \(F = \{Z^{(j)} \in I\}\) to each of these three intervals, together with the decomposition above, gives
  \[
    \mathcal{L}(Y\mid\mathbf{X}^p\in A_L)
    = \mathcal{L}(Y\mid\mathbf{X}^p\in A_R)
    = \mathcal{L}(Y\mid\mathbf{X}^p\in A)
    = \mathcal{L}(Y \mid E).
  \]
  In particular,
  \begin{equation}\label{eq:var_equal_noise}
    \mathbb{V}(Y\mid\mathbf{X}^p\in A_L)
    = \mathbb{V}(Y\mid\mathbf{X}^p\in A_R)
    = \mathbb{V}(Y\mid\mathbf{X}^p\in A).
  \end{equation}
  Using that \(A_{L} \cup A_{R} = A\) and \(A_{L} \cap A_{R} = \emptyset\), we get
  \begin{align}
    p_L + p_R
    &= \mathbb{P}(\mathbf{X}^p \in A_L \mid \mathbf{X}^p \in A) + \mathbb{P}(\mathbf{X}^p \in A_R \mid \mathbf{X}^p \in A)\nonumber\\
    &= \frac{\mathbb{P}(\mathbf{X}^p \in A_L) + \mathbb{P}(\mathbf{X}^p \in A_R)}{\mathbb{P}(\mathbf{X}^p \in A)}\nonumber\\
    &= \frac{\mathbb{P}(\mathbf{X}^p \in A)}{\mathbb{P}(\mathbf{X}^p \in A)} = 1. \label{eq:pL_pR}
  \end{align}
  Substituting \eqref{eq:var_equal_noise} then \eqref{eq:pL_pR} into \eqref{eq:var_red_noise_proof} gives
  \begin{align*}
    L_A(j,z) &= \mathbb{V}(Y \mid \mathbf{X}^p \in A) - p_L\mathbb{V}(Y \mid \mathbf{X}^p \in A)
    - p_R\mathbb{V}(Y \mid \mathbf{X}^p \in A) \\
    &= \mathbb{V}(Y \mid \mathbf{X}^p \in A)\left[1 - (p_L + p_R)\right] \\
    &= 0.
  \end{align*}
  Therefore, for any cell \(A\) in a noisy tree \(\mathcal{T}^{p}\), for any \((j,z) \in \mathcal{C}_{A}\) such that \(j\in \{d+1,\dots,d+p\}\), \(L_{A}(j,z) = 0\).
  Injecting this in \eqref{eq:population_mdi} from \Cref{def:population_mdi}, it follows that, for any \(j\in \{d+1,\dots,d+p\}\), \(\operatorname{MDI}_{\mathcal{T}^p}(Z^{(j)}) = 0\).
\end{proof}

\begin{proof}[Proof of \Cref{lem:no_noise_split}]
  Let \(A = \prod^{d+p}_{j = 1} [a^{j}, b^{j}] \subseteq [0,1]^{d+p}\) be the cell associated to node \((k, \ell)\).
  Let \(S \in \mathcal{S}_{\texttt{mtry}}\) be a realisation of \(\mathcal{M}_{\texttt{try}}(k,\ell)\).
  We split it into its signal and noise parts \(S^{X} = S \cap \{1,\dots,d\}\) and \(S^{Z} = S \cap \{d+1,\dots,d+p\}\), so that \(S = S^{X} \sqcup S^{Z}\).
  Consequently,
  \begin{align*}
    \mathcal{C}_A(S)
    &= \bigsqcup_{j \in S} \{(j,z) : z \in [a^{j}, b^{j}]\} \\
    &= \bigsqcup_{j \in S^{X}} \{(j,z) : z \in [a^{j}, b^{j}]\}
    \;\sqcup\; \bigsqcup_{j \in S^{Z}} \{(j,z) : z \in [a^{j}, b^{j}]\} \\
    &= \mathcal{C}_A(S^{X}) \sqcup \mathcal{C}_A(S^{Z}).
  \end{align*}
  By \Cref{lem:var_red_noise}, for any \((j, z) \in \mathcal{C}_{A}(S^{Z})\),
  \[
    L_A(j,z) = 0.
  \]
  On the other hand, by \Cref{thm:scornet_linear}, for any \(j \in S^{X}\), there exists \(z = (a^{j} + b^{j}) / 2\) such that,

  \[
    L_A(j,z) = \frac{\alpha_{j}^2}{4}\left[\frac{b^{j}-a^{j}}{2}\right]^2 > 0,
  \]
  where the inequality is strict since \(\alpha_{j} \neq 0\) and \(b^{j} - a^{j} = 2^{-G^{j}_{(k,\ell)}} > 0\) by \Cref{lem:noisy_tree_technical}~\ref{item:length}.
  The hypothesis \(S^{X} \neq \emptyset\) implies \(\mathcal{C}_A(S^{X}) \neq \emptyset\), hence, with the convention \(\sup \emptyset = -\infty\),
  \[
    \sup_{(j,z) \in \mathcal{C}_A(S^{Z})} L_A(j,z) \;\leq\; 0 \;<\; \max_{(j,z) \in \mathcal{C}_A(S^{X})} L_A(j,z).
  \]
  Applying \Cref{lem:argmax_restriction} gives
  \[
    \argmax_{(j,z) \in \mathcal{C}_A(S)} L_A(j,z)
    = \argmax_{(j,z) \in \mathcal{C}_A(S^{X})} L_A(j,z).
  \]
  Thus, \(j^{\star}_{(k,\ell)} \in S^{X} \subseteq \{1,\dots,d\}\).
\end{proof}

\begin{proof}[Proof of \Cref{lem:gamma_0}]
  Recall from \Cref{def:noisy_tree} that \(\mathcal{M}_{\texttt{try}}(k,\ell)\) is uniform over \(\mathcal{S}_{\texttt{mtry}}\), and write \(S^{X} = S \cap \{1,\dots,d\}\) for the signal part of \(S \in \mathcal{S}_{\texttt{mtry}}\).
  Applying \Cref{lem:var_subsets}~\ref{item:card_E} gives \(|\mathcal{S}_{\texttt{mtry}}| = \binom{d+p}{\texttt{mtry}}\).

  \emph{Proof of~\ref{item:law_signal_part}.}
  Let \(S \subseteq \{1,\dots,d\}\).
  If \(|S| > \texttt{mtry}\), then \(\mathbb{P}(\mathcal{M}^{X}_{\texttt{try}}(k,\ell) = S) = 0\), since \(|\mathcal{M}^{X}_{\texttt{try}}(k,\ell)| \leq \texttt{mtry}\).
  In that case, \(\texttt{mtry} - |S| < 0\).
  Hence, \(\gamma_{S} = 0\) as well, by the convention of \Cref{lem:var_subsets}.
  Assume now that \(|S| \leq \texttt{mtry}\).
  By uniform distribution, we get
  \[
    \mathbb{P}(\mathcal{M}^{X}_{\texttt{try}}(k,\ell) = S)
    = \frac{\bigl|\{S'' \in \mathcal{S}_{\texttt{mtry}} \colon S''^{X} = S\}\bigr|}{|\mathcal{S}_{\texttt{mtry}}|}.
  \]
  Applying \Cref{lem:var_subsets}~\ref{item:card_fiber} gives
  \[
    \bigl|\{S'' \in \mathcal{S}_{\texttt{mtry}} \colon S''^{X} = S\}\bigr| = \binom{p}{\texttt{mtry}-|S|}.
  \]
  Combining this equality with the value of \(|\mathcal{S}_{\texttt{mtry}}|\), we get \(\mathbb{P}(\mathcal{M}^{X}_{\texttt{try}}(k,\ell) = S) = \gamma_{S}\).

  \emph{Proof of~\ref{item:hypergeometric}.}
  Let \(m \in \{0,\dots,\min(d,\texttt{mtry})\}\).
  Sorting the realizations of \(\mathcal{M}^{X}_{\texttt{try}}(k,\ell)\) gives the disjoint union
  \[
    \bigl\{|\mathcal{M}^{X}_{\texttt{try}}(k,\ell)| = m\bigr\}
    = \bigsqcup_{\substack{S \subseteq \{1,\dots,d\} \\ |S| = m}} \bigl\{\mathcal{M}^{X}_{\texttt{try}}(k,\ell) = S\bigr\}.
  \]
  Therefore, using~\ref{item:law_signal_part}, we get
  \begin{align}
    \mathbb{P}\bigl(|\mathcal{M}^{X}_{\texttt{try}}(k,\ell)| = m\bigr)
    = \sum_{\substack{S \subseteq \{1,\dots,d\} \\ |S| = m}} \mathbb{P}\bigl(\mathcal{M}^{X}_{\texttt{try}}(k,\ell) = S\bigr)
    = \sum_{\substack{S \subseteq \{1,\dots,d\} \\ |S| = m}} \gamma_{S}. \label{eq:proof_gamma_sum}
  \end{align}
  For all \(S \subseteq \{1,\dots,d\}\) such that \(|S| = m\), \(\gamma_{S} = \binom{p}{\texttt{mtry}-m}/\binom{d+p}{\texttt{mtry}}\) does not depend on \(S\).
  Hence, every term of the sum in \eqref{eq:proof_gamma_sum} is equal, and
  \[
    \mathbb{P}\bigl(|\mathcal{M}^{X}_{\texttt{try}}(k,\ell)| = m\bigr)
    = \bigl|\{S \subseteq \{1,\dots,d\} \colon |S| = m\}\bigr| \, \frac{\binom{p}{\texttt{mtry}-m}}{\binom{d+p}{\texttt{mtry}}}.
  \]
  Applying \Cref{lem:binom_count} with \(E = \{1,\dots,d\}\) and \(k = m\) gives
  \[
    \bigl|\{S \subseteq \{1,\dots,d\} \colon |S| = m\}\bigr| = \binom{d}{m}.
  \]
  Combining these two equalities, we get
  \[
    \mathbb{P}\bigl(|\mathcal{M}^{X}_{\texttt{try}}(k,\ell)| = m\bigr) = \frac{\binom{d}{m}\binom{p}{\texttt{mtry}-m}}{\binom{d+p}{\texttt{mtry}}}.
  \]
  This is the probability mass function of the \(\operatorname{Hypergeometric}(d+p, d, \texttt{mtry})\) distribution.

  \emph{Proof of~\ref{item:gamma_0}.}
  Drawing only noise variables is the event \(\{\mathcal{M}^{X}_{\texttt{try}}(k,\ell) = \emptyset\}\).
  Applying~\ref{item:law_signal_part} with \(S = \emptyset\) gives
  \[
    \mathbb{P}(\mathcal{M}^{X}_{\texttt{try}}(k,\ell) = \emptyset) = \gamma_{\emptyset} = \frac{\binom{p}{\texttt{mtry}}}{\binom{d+p}{\texttt{mtry}}}.
  \]

  \emph{Proof of~\ref{item:prob_eligible}.}
  Let \(j \in \{1,\dots,d\}\).
  By uniform distribution, we get
  \[
    \mathbb{P}(j \in \mathcal{M}_{\texttt{try}}(k,\ell))
    = \frac{\bigl|\{S \in \mathcal{S}_{\texttt{mtry}} \colon j \in S\}\bigr|}{|\mathcal{S}_{\texttt{mtry}}|}.
  \]
  Applying \Cref{lem:var_subsets}~\ref{item:card_containing} gives
  \[
    \bigl|\{S \in \mathcal{S}_{\texttt{mtry}} \colon j \in S\}\bigr| = \binom{d+p-1}{\texttt{mtry}-1}.
  \]
  Combining this equality with the value of \(|\mathcal{S}_{\texttt{mtry}}|\), we get
  \begin{align*}
    \mathbb{P}(j \in \mathcal{M}_{\texttt{try}}(k,\ell))
    &= \frac{\binom{d+p-1}{\texttt{mtry}-1}}{\binom{d+p}{\texttt{mtry}}} \\
    &= \frac{(d+p-1)! \, \texttt{mtry}!}{(\texttt{mtry}-1)! \, (d+p)!} \\
    &= \frac{\texttt{mtry}}{d+p} = \gamma.
  \end{align*}
\end{proof}

\begin{proof}[Proof of \Cref{prop:noisy_tree_complexity}]
  \begin{enumerate}[label=(\roman*)]
    \item
      Throughout this proof, the eligible set of a node \((k,\ell)\) refers to \(\mathcal{M}_{\texttt{try}}(k,\ell)\), as in \Cref{def:noisy_tree}.
      Since the root cell \([0,1]^{d+p}\) has positive Lebesgue measure, we have \(L_{0} = 1\).
      Let \(K \geq 0\).
      Let \((K,\ell_{1}),\dots,(K,\ell_{L_{K}})\) be the nodes of positive Lebesgue measure at depth \(K\).
      Once a node has zero Lebesgue measure, so do all its descendants.
      Hence, every node of positive Lebesgue measure at depth \(K+1\) is a child of one of the nodes \((K,\ell_{i})\).
      For all \(i \in \{1,\dots,L_{K}\}\), let \(\xi_{K,i}\) be the number of children of positive Lebesgue measure of \((K,\ell_{i})\), so that
      \[
        L_{K+1} = \sum_{i=1}^{L_{K}} \xi_{K,i}.
      \]
      Let \(i \in \{1,\dots,L_{K}\}\).
      If \(\mathcal{M}^{X}_{\texttt{try}}(K,\ell_{i}) \neq \emptyset\), then \((K,\ell_{i})\) is split along a signal feature by \Cref{lem:no_noise_split}.
      Otherwise, it is split along a noise feature.
      By \Cref{lem:noisy_tree_technical}~\ref{item:lebesgue}, \((K,\ell_{i})\) has two children of positive Lebesgue measure in the first case and exactly one in the second case.
      Hence,
      \[
        \xi_{K,i} = 2 - \ind{\mathcal{M}^{X}_{\texttt{try}}(K,\ell_{i}) = \emptyset},
      \]
      which is a function of the eligible set of \((K,\ell_{i})\) only.
      The nodes \((K,\ell_{1}),\dots,(K,\ell_{L_{K}})\) are determined by the eligible sets and the edge variables of the nodes of depth at most \(K-1\).
      By \Cref{def:noisy_tree} and \Cref{ass:noise_split}, these variables are independent of the eligible sets of the nodes of depth \(K\), which are i.i.d.\ uniform over \(\mathcal{S}_{\texttt{mtry}}\).
      Therefore, conditionally on the eligible sets and the edge variables of the nodes of depth at most \(K-1\), the variables \(\xi_{K,1},\dots,\xi_{K,L_{K}}\) are i.i.d., and \Cref{lem:gamma_0}~\ref{item:gamma_0} gives
      \[
        \mathbb{P}(\xi_{K,i} = 1) = \gamma_{\emptyset} \quad \text{and} \quad \mathbb{P}(\xi_{K,i} = 2) = 1 - \gamma_{\emptyset}.
      \]
      We conclude that \((L_{K})_{K \geq 0}\) is a branching process with \(L_{0} = 1\) and offspring distribution \(\mathbb{P}(L = 1) = \gamma_{\emptyset}\) and \(\mathbb{P}(L = 2) = 1 - \gamma_{\emptyset}\).
      This offspring distribution has mean \(\mu = 2 - \gamma_{\emptyset}\) and variance \(\sigma^{2} = \gamma_{\emptyset}(1 - \gamma_{\emptyset})\).
      Since \(d \geq 1\), we have \(\gamma_{\emptyset} < 1\), so that \(\mu > 1\).
      Classical results on branching processes \citep{harris1963theory} give, for all \(K \geq 1\),
      \[
        \mathbb{E}[L_{K}] = \mu^{K}
        \quad \text{and} \quad
        \mathbb{V}[L_{K}] = \sigma^{2}\mu^{K-1}\,\frac{\mu^{K} - 1}{\mu - 1}.
      \]
      Since \(\mu - 1 = 1 - \gamma_{\emptyset}\), we obtain \(\mathbb{E}[L_{K}] = (2-\gamma_{\emptyset})^{K}\) and \(\mathbb{V}[L_{K}] = \gamma_{\emptyset}(2-\gamma_{\emptyset})^{K-1}((2-\gamma_{\emptyset})^{K} - 1)\).

    \item Let \(k \geq 1\) and \(\ell \in \{0,\dots,2^{k}-1\}\).
      For all \(m \in \{0,\dots,k-1\}\), let
      \[
        \eta_{m} = \ind{\mathcal{M}_{\texttt{try}}(\tau_{(k,\ell)}(m)) \cap \{1,\dots,d\} \neq \emptyset}.
      \]
      By \Cref{def:noisy_tree}, the eligible sets \((\mathcal{M}_{\texttt{try}}(\tau_{(k,\ell)}(m)))_{0 \leq m \leq k-1}\) are i.i.d.\ uniform over \(\mathcal{S}_{\texttt{mtry}}\).
      By \Cref{def:noisy_tree_complexity}, \(D_{(k,\ell)} = \sum_{m=0}^{k-1} \eta_{m}\).
      Hence, \(\eta_{0},\dots,\eta_{k-1}\) are i.i.d.\ Bernoulli variables.
      By \Cref{lem:gamma_0}~\ref{item:gamma_0}, \(\mathbb{P}(\eta_{m} = 1) = 1 - \gamma_{\emptyset}\) for all \(m \in \{0,\dots,k-1\}\).
      Thus, \(D_{(k,\ell)}\) is a sum of \(k\) i.i.d.\ \(\operatorname{Bern}(1 - \gamma_{\emptyset})\) variables, that is, \(D_{(k,\ell)} \sim \operatorname{Bin}(k, 1 - \gamma_{\emptyset})\).
      The expectation and variance of \(D_{(k,\ell)}\) follow.
  \end{enumerate}
\end{proof}

\subsection{Proofs of \texorpdfstring{\Cref{sec:mdi_analysis}}{Section 4}}\label{app:proofs_mdi_analysis}

\begin{proof}[Proof of \Cref{lem:mdi_decomposition}]
  Let \(K \geq 1\).
  Let \(\mathcal{J}^{\star}_{K}\) be the vector of split indices of \(\mathcal{T}^p_{K}\), as in \Cref{lem:mdi_decomposition}.
  Let \(\ell \in \{0,\dots,2^{K}-1\}\).
  Let \(A_{(K, \ell)} = \prod^{d+p}_{i=1}[a^{i}_{(K, \ell)}, b^{i}_{(K, \ell)}] \subseteq [0,1]^{d+p}\) be the cell associated with the node \((K, \ell)\).
  Let
  \[
    A^{X}_{(K,\ell)} = \prod_{i=1}^{d} \bigl[a^{i}_{(K,\ell)}, b^{i}_{(K,\ell)}\bigr]
    \qquad \text{and} \qquad
    A^{Z}_{(K,\ell)} = \prod_{i=d+1}^{d+p} \bigl[a^{i}_{(K,\ell)}, b^{i}_{(K,\ell)}\bigr],
  \]
  be respectively the signal and noise parts of \(A_{(K,\ell)}\), so that \(A_{(K,\ell)} = A^{X}_{(K,\ell)} \times A^{Z}_{(K,\ell)}\).
  Define
  \[
    u_{(K, \ell)} = \mathbb{P}\bigl( \mathbf{X}^p \in A_{(K,\ell)} \bigm| \mathcal{J}^{\star}_{K} \bigr) \,
    \mathbb{V}\bigl( \alpha_j X^{(j)} \bigm| \mathbf{X}^p \in A_{(K,\ell)},\, \mathcal{J}^{\star}_{K} \bigr),
  \]
  and \(u_{K} = \sum_{\ell = 0}^{2^K - 1} u_{(K, \ell)}\).
  Following the proof of Theorem~2 in \citet{scornet2023trees}, the MDI of \(X^{(j)}\) admits the decomposition
  \begin{equation}\label{eq:MDI_decomp_realized}
    \mathbb{E}[\operatorname{MDI}_{\mathcal{T}^p_K}(X^{(j)}) \mid \mathcal{J}^{\star}_{K}] = u_0 - u_K.
  \end{equation}

  \textbf{Independence from the split indices.}
  By \Cref{lem:CART_indicators} and the conventions of \Cref{sec:noisy_tree_complexity} for empty cells and noise-only eligible sets, each split index \(j^{\star}_{(k',\ell')}\) is a function of the eligible set \(\mathcal{M}_{\texttt{try}}(k',\ell')\) and of the split counts \(G_{(k',\ell')}\).
  By \Cref{lem:noisy_tree_technical}~\ref{item:rec_G}, the split counts \(G_{(k',\ell')}\) are themselves functions of the split indices of the ancestors of \((k',\ell')\).
  By induction on the depth, \(\mathcal{J}^{\star}_{K}\) is thus a function of the eligible sets \((\mathcal{M}_{\texttt{try}}(k',\ell'))_{(k',\ell') \in \mathcal{N}_{K-1}}\) only.
  By \Cref{def:noisy_tree} and \Cref{ass:noise_split}, the pair \((\mathbf{X}^p, Y)\), the eligible sets and the edge variables \((\varepsilon_{(k',\ell')})_{(k',\ell') \in \mathcal{N}_{K-1}}\) are mutually independent.
  Hence, \((\mathbf{X}^p, Y)\), \(\mathcal{J}^{\star}_{K}\) and \((\varepsilon_{(k',\ell')})_{(k',\ell') \in \mathcal{N}_{K-1}}\) are mutually independent.

  \textbf{Root term.}
  Let us compute \(u_{0}\).
  Recall that the root cell is \(A_{(0,0)} = [0,1]^{d+p}\).
  Since \(\mathbf{X}^p\) is independent of \(\mathcal{J}^{\star}_{K}\), we have
  \begin{align}
    u_{0} &= \mathbb{P}\bigl(\mathbf{X}^{p} \in A_{(0,0)} \bigm| \mathcal{J}^{\star}_{K}\bigr)\, \mathbb{V}\bigl( \alpha_j X^{(j)} \bigm| \mathbf{X}^p \in A_{(0,0)},\, \mathcal{J}^{\star}_{K} \bigr) \nonumber \\
    &= \mathbb{P}\bigl(\mathbf{X}^{p} \in A_{(0,0)}\bigr)\, \mathbb{V}\bigl(\alpha_{j} X^{(j)} \bigm| X^{(j)} \in [0,1] \bigr) \nonumber \\
    &= 1 \times \alpha_{j}^{2}\, \mathbb{V}(X^{(j)}) \nonumber \\
    &= \frac{\alpha _{j}^{2}}{12}, \label{eq:u0}
  \end{align}
  where the last equality uses that \(X^{(j)} \sim  \mathcal{U}([0,1])\).

  \textbf{Probability factor.}
  Let us now compute the probability factor \(\mathbb{P}\bigl( \mathbf{X}^p \in A_{(K,\ell)} \bigm| \mathcal{J}^{\star}_{K} \bigr)\).
  Let \(\mathbf{X} = (X^{(1)},\dots,X^{(d)})\) and \(\mathbf{Z} = (Z^{(d+1)}, \dots, Z^{(d+p)})\), so that \(\mathbf{X}^{p} = (\mathbf{X}, \mathbf{Z})\).
  By \Cref{def:noisy_tree} and the first step of the proof, \(\mathbf{X}\), \(\mathbf{Z}\), the edge variables and \(\mathcal{J}^{\star}_{K}\) are mutually independent.
  By \Cref{lem:GD_measurable}, \(A^{X}_{(K,\ell)}\) is \(\mathcal{J}^{\star}_{K}\)-measurable.
  Moreover, \(A^{Z}_{(K,\ell)}\) is a function of \(\mathcal{J}^{\star}_{K}\) and of the edge variables.
  Thus, using that \(A_{(K,\ell)} = A^{X}_{(K,\ell)} \times A^{Z}_{(K,\ell)}\), we get
  \begin{equation}\label{eq:prob_split_XZ}
    \mathbb{P}\bigl( \mathbf{X}^p \in A_{(K,\ell)} \bigm| \mathcal{J}^{\star}_{K} \bigr)
    = \mathbb{P}\bigl( \mathbf{X} \in A^{X}_{(K,\ell)} \bigm| \mathcal{J}^{\star}_{K} \bigr)\, \mathbb{P}\bigl( \mathbf{Z} \in A^{Z}_{(K,\ell)} \bigm| \mathcal{J}^{\star}_{K} \bigr).
  \end{equation}
  We compute the signal factor, then the noise factor.

  \emph{Signal factor.}
  By \Cref{model:linear}, the signal variables \(X^{(1)}, \dots, X^{(d)}\) are mutually independent.
  Moreover, \(\mathbf{X}\) is independent of \(\mathcal{J}^{\star}_{K}\), and \(A^{X}_{(K,\ell)}\) is \(\mathcal{J}^{\star}_{K}\)-measurable.
  Therefore,
  \[
    \mathbb{P}\bigl( \mathbf{X} \in A^{X}_{(K,\ell)} \bigm| \mathcal{J}^{\star}_{K} \bigr)
    = \prod_{i=1}^{d} \mathbb{P}\bigl( X^{(i)} \in [a^{i}_{(K,\ell)}, b^{i}_{(K,\ell)}] \bigm| \mathcal{J}^{\star}_{K} \bigr).
  \]
  Using that, for all \(i \in \{1,\dots,d\}\), \(X^{(i)} \sim \mathcal{U}([0,1])\), we get
  \[
    \mathbb{P}\bigl( \mathbf{X} \in A^{X}_{(K,\ell)} \bigm| \mathcal{J}^{\star}_{K} \bigr)
    = \prod_{i=1}^{d} \bigl(b^{i}_{(K,\ell)} - a^{i}_{(K,\ell)}\bigr).
  \]
  By \Cref{lem:noisy_tree_technical}\ref{item:length}, for all \(i \in \{1,\dots,d\}\), \(b^{i}_{(K,\ell)} - a^{i}_{(K,\ell)} = 2^{-G^{i}_{(K,\ell)}}\).
  By \Cref{lem:noisy_tree_technical}\ref{item:D_k_sum}, \(D_{(K,\ell)} = \sum_{i=1}^{d} G^{i}_{(K,\ell)}\).
  Therefore,
  \begin{align}
    \mathbb{P}\bigl( \mathbf{X} \in A^{X}_{(K,\ell)} \bigm| \mathcal{J}^{\star}_{K} \bigr)
    &= \prod_{i=1}^{d} 2^{-G^{i}_{(K, \ell)}} \nonumber \\
    &= 2^{-\sum^{d}_{i=1} G^{i}_{(K, \ell)}} \nonumber \\
    &= 2^{-D_{(K,\ell)}}. \label{eq:prob_signal}
  \end{align}
  Let us now compute the noise factor.
  By \Cref{lem:noise_cell_indicator}, almost surely, \[\ind{\mathbf{Z} \in A^{Z}_{(K,\ell)}} = \lambda_{\text{Leb}}(A^{Z}_{(K,\ell)}).\]
  Taking the conditional expectation with respect to \(\mathcal{J}^{\star}_{K}\) yields
  \begin{equation}\label{eq:prob_noise}
    \mathbb{P}\bigl( \mathbf{Z} \in A^{Z}_{(K,\ell)} \bigm| \mathcal{J}^{\star}_{K} \bigr)
    = \mathbb{E}\bigl[\lambda_{\text{Leb}}(A^{Z}_{(K,\ell)}) \bigm| \mathcal{J}^{\star}_{K}\bigr].
  \end{equation}
  Let \(d_{(K,\ell)}(\cdot)\) be the direction function of \eqref{eq:direction_function}.
  Let
  \[
    \mathcal{P}^{Z}_{(K,\ell)} = \bigl\{ \tau_{(K,\ell)}(m) \mid 0 \leq m \leq K-1,\ j^{\star}_{\tau_{(K,\ell)}(m)} \in \{d+1,\dots,d+p\} \bigr\}
  \]
  be the set of noise splits on the path from the root to \((K,\ell)\), as in \Cref{lem:noise_measure_product}.
  Applying \Cref{lem:noise_measure_product}, we get
  \begin{equation}\label{eq:alive_product}
    \lambda_{\text{Leb}}(A^{Z}_{(K,\ell)})
    = \prod_{\tau_{(K,\ell)}(m) \in \mathcal{P}^{Z}_{(K,\ell)}} \ind{\varepsilon_{\tau_{(K,\ell)}(m)} = 1 - d_{(K,\ell)}(m)}.
  \end{equation}
  Let us now take the conditional expectation of \eqref{eq:alive_product} with respect to \(\mathcal{J}^{\star}_{K}\).
  Since \(\mathcal{P}^{Z}_{(K,\ell)}\) is a function of the split indices \(\bigl(j^{\star}_{\tau_{(K,\ell)}(m)}\bigr)_{0 \leq m \leq K-1}\), it is \(\mathcal{J}^{\star}_{K}\)-measurable.
  By the first step of the proof, the edge variables \((\varepsilon_{(k',\ell')})_{(k',\ell') \in \mathcal{N}_{K-1}}\) are independent of \(\mathcal{J}^{\star}_{K}\), and they are i.i.d.\ \(\operatorname{Bern}(1/2)\) by \Cref{ass:noise_split}.
  Therefore,
  \begin{align}
    \mathbb{E}\bigl[ \lambda_{\text{Leb}}(A^{Z}_{(K,\ell)}) \bigm| \mathcal{J}^{\star}_{K} \bigr]
    &= \mathbb{E}\!\left[ \prod_{\tau_{(K,\ell)}(m) \in \mathcal{P}^{Z}_{(K,\ell)}} \ind{\varepsilon_{\tau_{(K,\ell)}(m)} = 1 - d_{(K,\ell)}(m)} \Bigm| \mathcal{J}^{\star}_{K} \right] \nonumber \\
    &= \prod_{\tau_{(K,\ell)}(m) \in \mathcal{P}^{Z}_{(K,\ell)}} \mathbb{E}\bigl[ \ind{\varepsilon_{\tau_{(K,\ell)}(m)} = 1 - d_{(K,\ell)}(m)} \bigm| \mathcal{J}^{\star}_{K} \bigr] \nonumber \\
    &= \prod_{\tau_{(K,\ell)}(m) \in \mathcal{P}^{Z}_{(K,\ell)}} \mathbb{P}\bigl(\varepsilon_{\tau_{(K,\ell)}(m)} = 1 - d_{(K,\ell)}(m)\bigr) \nonumber \\
    &= \prod_{\tau_{(K,\ell)}(m) \in \mathcal{P}^{Z}_{(K,\ell)}} \frac{1}{2} \nonumber \\
    &= 2^{-\lvert \mathcal{P}^{Z}_{(K,\ell)} \rvert}. \label{eq:noise_alive_value_raw}
  \end{align}
  It remains to compute the cardinality \(\lvert \mathcal{P}^{Z}_{(K,\ell)} \rvert\).
  We have
  \begin{align}
    \lvert \mathcal{P}^{Z}_{(K,\ell)} \rvert
    &= \sum_{m = 0}^{K-1} \ind{j^{\star}_{\tau_{(K,\ell)}(m)} \in \{d+1,\dots,d+p\}} \nonumber \\
    &= \sum_{m = 0}^{K-1} \Bigl(1 - \ind{j^{\star}_{\tau_{(K,\ell)}(m)} \in \{1,\dots,d\}} \Bigr). \label{eq:cardinality_E_step1}
  \end{align}
  Using \Cref{lem:no_noise_split}, we obtain
  \begin{align}
    \lvert \mathcal{P}^{Z}_{(K,\ell)} \rvert
    &= K - \sum_{m = 0}^{K-1} \ind{\mathcal{M}_{\text{try}}(\tau_{(K,\ell)}(m)) \cap \{1,\dots,d\} \neq \emptyset} \nonumber \\
    &= K - D_{(K,\ell)}, \label{eq:cardinality_E}
  \end{align}
  where we concluded using \Cref{def:noisy_tree_complexity}.
  Substituting \eqref{eq:cardinality_E} into \eqref{eq:noise_alive_value_raw}, we get
  \begin{equation}\label{eq:noise_alive_value}
    \mathbb{E}\bigl[ \lambda_{\text{Leb}}(A^{Z}_{(K,\ell)}) \bigm| \mathcal{J}^{\star}_{K} \bigr]
    = 2^{-K + D_{(K,\ell)}}.
  \end{equation}
  In particular, combining \eqref{eq:prob_noise} and \eqref{eq:noise_alive_value},
  \[
    \mathbb{P}\bigl( \mathbf{Z} \in A^{Z}_{(K,\ell)} \bigm| \mathcal{J}^{\star}_{K} \bigr) = 2^{-K + D_{(K,\ell)}}.
  \]

  \emph{Product of the two factors.}
  Injecting \eqref{eq:prob_signal} and \eqref{eq:noise_alive_value} into \eqref{eq:prob_split_XZ}, we get
  \begin{align}
    \mathbb{P}\bigl( \mathbf{X}^p \in A_{(K,\ell)} \bigm| \mathcal{J}^{\star}_{K} \bigr)
    &= 2^{-D_{(K,\ell)}}\, 2^{-K + D_{(K,\ell)}} \nonumber \\
    &= 2^{-K}. \label{eq:prob_cell_product}
  \end{align}
  In particular, the probability factor does not depend on \(\ell\).

  \textbf{Variance factor.}
  Let us now compute the variance factor of \(u_{(K, \ell)}\).
  By \Cref{lem:GD_measurable}, \(G_{(K,\ell)}\), \(D_{(K,\ell)}\) and \(A^{X}_{(K,\ell)}\) are \(\mathcal{J}^{\star}_{K}\)-measurable.
  The event \(\{\mathbf{X}^p \in A_{(K,\ell)}\}\) is the intersection of \(\{X^{(j)} \in [a^{j}_{(K,\ell)}, b^{j}_{(K,\ell)}]\}\) and \(\{(\mathbf{X}^p)^{(-j)} \in A^{(-j)}_{(K,\ell)}\}\), where \(A^{(-j)}_{(K,\ell)}\) is a function of \(\mathcal{J}^{\star}_{K}\) and of the edge variables.
  By \Cref{lem:coord_independence}~\ref{item:indep_signal} and the first step of the proof, \(X^{(j)}\) is independent of
  \[
    \Bigl((\mathbf{X}^p)^{(-j)},\, \mathcal{J}^{\star}_{K},\, (\varepsilon_{(k',\ell')})_{(k',\ell') \in \mathcal{N}_{K-1}}\Bigr).
  \]
  Hence,
  \[
    \mathbb{V}\bigl( \alpha_j X^{(j)} \bigm| \mathbf{X}^p \in A_{(K,\ell)},\, \mathcal{J}^{\star}_{K} \bigr)
    = \alpha_j^2 \, \mathbb{V}\bigl( X^{(j)} \bigm| X^{(j)} \in [a^{j}_{(K,\ell)}, b^{j}_{(K,\ell)}], \mathcal{J}^{\star}_{K} \bigr).
  \]
  Using that \(X^{(j)} \sim \mathcal{U}([0,1])\), we obtain
  \[
    \mathbb{V}\bigl( X^{(j)} \bigm| X^{(j)} \in [a^{j}_{(K,\ell)}, b^{j}_{(K,\ell)}], \mathcal{J}^{\star}_{K} \bigr)
    = \frac{\bigl(b^{j}_{(K,\ell)} - a^{j}_{(K,\ell)}\bigr)^2}{12}.
  \]
  By \Cref{lem:noisy_tree_technical}\ref{item:length}, \(b^{j}_{(K,\ell)} - a^{j}_{(K,\ell)} = 2^{-G^{j}_{(K,\ell)}}\).
  Thus,
  \begin{equation}\label{eq:var_leaf_clean}
    \mathbb{V}\bigl( \alpha_j X^{(j)} \bigm| \mathbf{X}^p \in A_{(K,\ell)},\, \mathcal{J}^{\star}_{K} \bigr)
    = \frac{\alpha_j^2}{12} \bigl(2^{-G^{j}_{(K,\ell)}}\bigr)^2
    = \frac{\alpha_j^2}{12} 4^{-G^{j}_{(K,\ell)}}.
  \end{equation}
  Substituting \eqref{eq:u0} and \eqref{eq:var_leaf_clean} into the decomposition \eqref{eq:MDI_decomp_realized}, we get
  \begin{equation}\label{eq:mdi_step}
    \mathbb{E}[\operatorname{MDI}_{\mathcal{T}^p_K}(X^{(j)}) \mid \mathcal{J}^{\star}_{K}]
    = \frac{\alpha_{j}^{2}}{12} - \sum_{\ell=0}^{2^{K}-1} \mathbb{P}\bigl( \mathbf{X}^p \in A_{(K,\ell)} \bigm| \mathcal{J}^{\star}_{K} \bigr)\, \frac{\alpha_j^2}{12} 4^{-G^{j}_{(K,\ell)}}.
  \end{equation}
  Finally, injecting \eqref{eq:prob_cell_product} into \eqref{eq:mdi_step}, then using the definition of \(V^{j}_{K}\), we get
  \begin{align*}
    \mathbb{E}[\operatorname{MDI}_{\mathcal{T}^p_K}(X^{(j)}) \mid \mathcal{J}^{\star}_{K}]
    &= \frac{\alpha_j^{2}}{12} - \sum_{\ell=0}^{2^{K}-1} 2^{-K}\, \frac{\alpha_j^2}{12} 4^{-G^{j}_{(K,\ell)}} \\
    &= \frac{\alpha_j^2}{12} - \frac{\alpha_j^2}{12}\, 2^{-K} \sum_{\ell = 0}^{2^K - 1} 4^{-G^{j}_{(K,\ell)}} \\
    &= \frac{\alpha_j^2}{12}\bigl(1 - V^{j}_{K}\bigr),
  \end{align*}
  which proves the first claim.
  Furthermore, taking the expectation on both sides yields
  \[
    \mathbb{E}[\operatorname{MDI}_{\mathcal{T}^p_K}(X^{(j)})]
    = \mathbb{E}\bigl[\mathbb{E}[\operatorname{MDI}_{\mathcal{T}^p_K}(X^{(j)}) \mid \mathcal{J}^{\star}_{K}]\bigr]
    = \frac{\alpha_j^2}{12}\bigl(1 - \mathbb{E}[V^{j}_{K}]\bigr),
  \]
  which proves \eqref{eq:mdi_EV}.
\end{proof}

\begin{proof}[Proof of \Cref{thm:data_independent_case}]
  Let \(K\geq 0\), \(d\geq 1\), \(p\geq 0\) and \(j \in \{1,\dots,d\}\).
  Let \((k,\ell)\) be a node in \(\mathcal{T}^p\) with \(k \geq 1\).
  Recall that
  \begin{equation}\label{eq:Gj_def}
    G^j_{(k,\ell)} = \sum_{h=0}^{k-1}\ind{j = j^{\star}_{\tau_{(k,\ell)}(h)}}
  \end{equation}
  is the total number of splits on the \(j\)-th signal feature for the path from the root to \((k, \ell)\), as in \Cref{def:noisy_tree_complexity}.
  Let us now  prove that
  \[
    \mathbb{E}[V^{j}_{K}] = \left(1 - \frac{3}{4(d+p)}\right)^{K},
  \]
  where, for all \(k \geq 0\),
  \[
    V^{j}_{k} = 2^{-k}\sum_{\ell = 0}^{2^k-1} 4^{-G^j_{(k,\ell)}}.
  \]
  Recall from \Cref{app:notation} that \(\tau_{(k,\ell)}(k-1)\) is the parent of \((k, \ell)\).
  By \Cref{lem:noisy_tree_technical}~\ref{item:rec_G}, we have
  \begin{equation}\label{eq:Gj_rec}
    G^j_{(k,\ell)} = G^j_{\tau_{(k,\ell)}(k-1)} + \ind{j = j^{\star}_{\tau_{(k,\ell)}(k-1)}}.
  \end{equation}
  Given that \(\texttt{mtry} = 1\), the support of \(\mathcal{M}_{\texttt{try}}\) reduces to
  \[
    \mathcal{S}_{\texttt{mtry}} = \{\{i\} : i \in \{1,\dots,d+p\}\},
  \]
  and the selected variable is the one being split.
  Hence, for any node \((s,t)\) of \(\mathcal{T}^p\),
  \[
    \ind{j = j^{\star}_{(s,t)}} = \ind{\mathcal{M}_{\text{try}}(s,t) = \{j\}}.
  \]
  Applying the above to the node \(\tau_{(k,\ell)}(k-1)\) in \eqref{eq:Gj_rec}, we get
  \begin{equation}\label{eq:Gj_def2}
    G^j_{(k,\ell)} = G^j_{\tau_{(k,\ell)}(k-1)} + \ind{\mathcal{M}_{\text{try}}(\tau_{(k,\ell)}(k-1)) = \{j\}}.
  \end{equation}
  Let \(k \geq 0\).
  We now aim to express \(V^{j}_{k+1}\) in terms of \(V^{j}_{k}\).
  We start by summing over both odd and even leaves at depth \(k+1\) separately.
  \begin{align*}
    V^{j}_{k+1} &= 2^{-(k+1)} \sum_{\ell=0}^{2^{k+1}-1} 4^{-G^j_{(k+1,\ell)}} \\
    &= 2^{-(k+1)} \sum_{\ell=0}^{2^k-1} \left[ 4^{-G^j_{(k+1,2\ell)}} + 4^{-G^j_{(k+1,2\ell+1)}} \right].
  \end{align*}
  Since \((k+1,2\ell)\) and \((k+1,2\ell+1)\) are both children of \((k,\ell)\), we have using \eqref{eq:Gj_def2} that
  \begin{align*}
    V^{j}_{k+1} &= 2^{-(k+1)} \sum_{\ell=0}^{2^k-1} 2 \cdot 4^{-G^j_{(k,\ell)} - \ind{\mathcal{M}_{\text{try}}(k,\ell) = \{j\}}} \\
    & = 2^{-k} \sum_{\ell=0}^{2^k-1} 4^{-G^j_{(k,\ell)}} 4^{-\ind{\mathcal{M}_{\text{try}}(k,\ell) = \{j\}}}.
  \end{align*}
  Let \(\mathcal{J}^{\star}_{k} = (j^{\star}_{(k',\ell')})_{(k',\ell') \in \mathcal{N}_{k-1}}\) be the split indices of \(\mathcal{T}^p_{k}\), with \(\mathcal{J}^{\star}_{0} = \emptyset\).
  For all \(\ell \in \{0,\dots,2^k-1\}\), \(G^j_{(k,\ell)}\) is \(\mathcal{J}^{\star}_{k}\)-measurable by \Cref{lem:GD_measurable}.
  Moreover, as shown in the proof of \Cref{lem:mdi_decomposition}, \(\mathcal{J}^{\star}_{k}\) is a function of the eligible sets \((\mathcal{M}_{\texttt{try}}(k',\ell'))_{(k',\ell') \in \mathcal{N}_{k-1}}\) only.
  Since the eligible sets are mutually independent by \Cref{def:noisy_tree}, \(\mathcal{M}_{\texttt{try}}(k,\ell)\) is independent of \(\mathcal{J}^{\star}_{k}\).
  Taking the conditional expectation with respect to \(\mathcal{J}^{\star}_{k}\) thus yields
  \begin{align}
    \mathbb{E}[V^{j}_{k+1} \mid \mathcal{J}^{\star}_{k}]
    &= 2^{-k} \sum_{\ell=0}^{2^k-1}  4^{-G^j_{(k,\ell)}} \mathbb{E}\left[4^{-\ind{\mathcal{M}_{\text{try}}(k,\ell) = \{j\}}} \mid \mathcal{J}^{\star}_{k}\right] \nonumber \\
    &= 2^{-k} \sum_{\ell=0}^{2^k-1}  4^{-G^j_{(k,\ell)}} \mathbb{E}\left[4^{-\ind{\mathcal{M}_{\text{try}}(k,\ell) = \{j\}}}\right]. \label{eq:Vk1_factored}
  \end{align}
  Let us now compute the inner expectation. We have
  \begin{align*}
    \mathbb{E}\left[4^{-\ind{\mathcal{M}_{\text{try}}(k,\ell) = \{j\}}}\right] &=
    \mathbb{E}\left[\frac{1}{4}\ind{\mathcal{M}_{\text{try}}(k,\ell) = \{j\}} + (1 - \ind{\mathcal{M}_{\text{try}}(k,\ell) = \{j\}})\right] \\
    &= \frac{1}{4}\mathbb{P}(\mathcal{M}_{\texttt{try}}(k, \ell) = \{j\}) + (1 - \mathbb{P}(\mathcal{M}_{\texttt{try}}(k, \ell) = \{j\})).
  \end{align*}
  Now, using that \(\mathcal{M}_{\texttt{try}}(k, \ell)\) is uniform over \(\mathcal{S}_{\texttt{mtry}}\) and \(|\mathcal{S}_{\texttt{mtry}}| = d + p\), we get
  \begin{align*}
    \mathbb{E}\left[4^{-\ind{\mathcal{M}_{\text{try}}(k,\ell) = \{j\}}}\right]
    &= \frac{1}{4} \cdot \frac{1}{d+p} + \left(1 - \frac{1}{d+p}\right) \\
    &= 1 - \frac{3}{4(d+p)}.
  \end{align*}
  Injecting the above into \eqref{eq:Vk1_factored} yields
  \begin{align*}
    \mathbb{E}[V^{j}_{k+1} \mid \mathcal{J}^{\star}_{k}]
    &= \left(1 - \frac{3}{4(d+p)}\right)2^{-k} \sum_{\ell=0}^{2^k-1}  4^{-G^j_{(k,\ell)}} \\
    &= \left(1 - \frac{3}{4(d+p)}\right) V^{j}_{k}.
  \end{align*}
  Taking the expectation on both sides gives
  \[
    \mathbb{E}[V^{j}_{k+1}] = \left(1 - \frac{3}{4(d+p)}\right) \mathbb{E}[V^{j}_{k}].
  \]
  Since \(V^{j}_{0} = 1\), we deduce by induction that
  \[
    \mathbb{E}[V^{j}_{K}] = \left(1 - \frac{3}{4(d+p)}\right)^K
  \]
  for all \(K \geq 0\).
  For \(K \geq 1\), substituting the above into \eqref{eq:mdi_EV} from \Cref{lem:mdi_decomposition} gives the result.
  For \(K = 0\), the tree \(\mathcal{T}^p_{0}\) contains no split.
  Hence, its MDI is zero, which matches the formula since \(\mathbb{E}[V^{j}_{0}] = 1\).
  This concludes the proof.
\end{proof}

\begin{proof}[Proof of \Cref{lem:CART_indicators}]
  Fix a node \((k,\ell)\) of \(\mathcal{T}^p\).
  To lighten notation, we omit the subscript \((k,\ell)\), writing \(j^{\star}\), \(G\), \(\mathcal{M}_{\texttt{try}}\) and \(\mathcal{M}^{X}_{\texttt{try}}\).
  Let \(A = \prod_{j=1}^{d+p}[a^{j}, b^{j}]\) be the cell associated to \((k, \ell)\).

  \emph{Noise-only eligible set.}
  Assume that \(\mathcal{M}^{X}_{\texttt{try}} = \emptyset\).
  Then, \(j^{\star} \in \mathcal{M}_{\texttt{try}} \subseteq \{d+1,\dots,d+p\}\).
  Hence, for all \(j \in \{1,\dots,d\}\), \(\ind{j = j^{\star}} = 0\).
  Moreover, \(\ind{j \in \mathcal{M}^{X}_{\texttt{try}}} = 0\).
  Thus, both sides of \eqref{eq:j_is_jstar} are zero, which proves \ref{item:j_is_jstar}.
  Statement~\ref{item:jstar_unique} is void in that case.
  We assume from now on that \(\mathcal{M}^{X}_{\texttt{try}} \neq \emptyset\).

  \emph{Reduction of the criterion.}
  By \Cref{lem:no_noise_split}, any coordinate maximizing the population CART-split criterion as per \eqref{eq:cart_split_criterion_mtry} on cell \(A\) belongs to \(\mathcal{M}^{X}_{\texttt{try}}\).
  Hence, maximizing the criterion over \(\mathcal{C}_{A}(\mathcal{M}_{\texttt{try}})\) amounts to maximizing it over \(\mathcal{C}_{A}(\mathcal{M}^{X}_{\texttt{try}})\).
  By \Cref{thm:scornet_linear}, the coordinate \(j^{\star}\) thus satisfies
  \[
    j^{\star} \in \argmax_{j \in \mathcal{M}^{X}_{\texttt{try}}} \alpha_{j}^{2}\bigl(b^{j} - a^{j}\bigr)^{2}.
  \]
  By \Cref{lem:noisy_tree_technical}~\ref{item:length}, \(b^{j} - a^{j} = 2^{-G^{j}}\) for all \(j \in \{1,\dots,d\}\).
  Hence,
  \begin{align}
    j^{\star} \in \argmax_{j \in \mathcal{M}^{X}_{\texttt{try}}} \alpha_{j}^{2}2^{-2G^{j}}.\label{eq_proof_max_crit_jG}
  \end{align}

  \emph{Pairwise comparison.}
  Let \(i,j \in \mathcal{M}^{X}_{\texttt{try}}\) such that \(i \neq j\).
  Recall that, from \Cref{model:linear}, \(\alpha_{i}, \alpha_{j} \in \mathbb{R}^{*}\).
  Then,
  \begin{align*}
    \alpha_{j}^{2}2^{-2G^{j}} > \alpha_{i}^{2}2^{-2G^{i}}
    &\iff \frac{\alpha_{j}^{2}}{\alpha_{i}^{2}} > 2^{2\left(G^{j} - G^{i}\right)} \\
    &\iff \log_{2}\!\left(\frac{\alpha_{j}^{2}}{\alpha_{i}^{2}}\right) > 2\left(G^{j} - G^{i}\right) \\
    &\iff \log_{2}\!\left(\frac{|\alpha_{j}|}{|\alpha_{i}|}\right) > G^{j} - G^{i} \\
    &\iff G^{j} - G^{i} < \phi_{ji}.
  \end{align*}
  By \Cref{lem:coefficients}, \(\phi_{ji} \notin \mathbb{Z}\).
  Furthermore, \(G^{j} - G^{i} \in \mathbb{Z}\).
  Hence, \(G^{j} - G^{i} \neq \phi_{ji}\).
  Therefore, \(G^{j} - G^{i} < \phi_{ji} \iff  G^{j} - G^{i} \leq \phi_{ji}\), and \eqref{eq:thresholds} gives
  \begin{align}
    \alpha_{j}^{2}2^{-2G^{j}} > \alpha_{i}^{2}2^{-2G^{i}}
    \iff G^{j} - G^{i} \leq \phi_{ji}
    \iff F^{ji}(G) = 1. \label{eq_proof_beats}
  \end{align}

  Let us prove the uniqueness of the maximizer in \eqref{eq_proof_max_crit_jG}.
  Let \(i,j \in \mathcal{M}^{X}_{\texttt{try}}\) such that \(i \neq j\).
  By \Cref{lem:coefficients}, \(F^{ij}(G) + F^{ji}(G) = 1\), hence exactly one of \(F^{ij}(G)\) and \(F^{ji}(G)\) equals \(1\).
  Furthermore, \(F^{ij}(G), F^{ji}(G) \in \{0,1\}\).
  Using \eqref{eq_proof_beats}, we can conclude that the maximum in \eqref{eq_proof_max_crit_jG} is thus attained at a single coordinate \(j^{\star} \in \mathcal{M}^{X}_{\texttt{try}}\).
  This proves \ref{item:jstar_unique}.

  Let us now prove \eqref{eq:j_is_jstar} by case analysis.
  Let \(j^{\star}\) be the maximizer as in \eqref{eq_proof_max_crit_jG}.
  Let, for any \(j \in \{1,\dots,d\}\),
  \[
    Q(j) = \ind{j \in \mathcal{M}^{X}_{\texttt{try}}} \prod_{i \in \mathcal{M}^{X}_{\texttt{try}}} F^{ji}(G).
  \]

  Let \(j \notin \mathcal{M}^{X}_{\texttt{try}}\).
  Then, \(\ind{j \in \mathcal{M}^{X}_{\texttt{try}}} = 0\) and thus \(Q(j) = 0\).
  By \eqref{eq_proof_max_crit_jG}, \(j^{\star} \in \mathcal{M}^{X}_{\texttt{try}}\).
  Therefore, \(\ind{j = j^{\star}} = 0 = Q(j)\).

  Now let \(j \in \mathcal{M}^{X}_{\texttt{try}}\).
  If \(j = j^{\star}\), the maximality of \(j^{\star}\) and \eqref{eq_proof_beats} give \(F^{j^{\star} i}(G) = 1\) for all \(i \in \mathcal{M}^{X}_{\texttt{try}}\).
  Furthermore, \(\phi_{j^{\star}j^{\star}} = 0\) and \(G^{j^{\star}} - G^{j^{\star}} = 0\), hence \(F^{j^{\star}j^{\star}}(G) = 1\).
  Therefore,
  \begin{align*}
    Q(j^{\star})
    &= \ind{j^{\star} \in \mathcal{M}^{X}_{\texttt{try}}}\prod_{i \in \mathcal{M}^{X}_{\texttt{try}}} F^{j^{\star} i}(G) \\
    &= 1 = \ind{j^{\star} = j^{\star}}.
  \end{align*}
  If \(j \neq j^{\star}\), then \(\alpha_{j^{\star}}^{2}2^{-2G^{j^{\star}}} > \alpha_{j}^{2}2^{-2G^{j}}\) and \(F^{j^{\star} j}(G) = 1\) by \eqref{eq_proof_beats}.
  \Cref{lem:coefficients} gives \(F^{j j^{\star}}(G) = 1 - F^{j^{\star} j}(G) = 0\).
  Thus,
  \[
    Q(j) = \ind{j \in \mathcal{M}^{X}_{\texttt{try}}}\prod_{i \in \mathcal{M}^{X}_{\texttt{try}}} F^{ji}(G)
    = F^{j j^{\star}}(G) \prod_{\substack{i \in \mathcal{M}^{X}_{\texttt{try}} \\ i \neq j^{\star}}} F^{ji}(G)
    = 0 = \ind{j = j^{\star}}.
  \]
  Finally, for any \(j \in \{1,\dots,d\}\),
  \[
    \ind{j = j^{\star}} = Q(j),
  \]
  which proves \ref{item:j_is_jstar}.
\end{proof}

\begin{proof}[Proof of \Cref{thm:markov_chain}]
  \emph{One-step recursion.}
  Let \((k,\ell) \in \mathcal{N}\) with \(k \geq 1\).
  Let \(\tau_{(k,\ell)}\) be the ancestor function of \((k,\ell)\), as in \Cref{app:notation}.
  Taking \(m = k-1\) in its definition gives \(\tau_{(k,\ell)}(k-1) = (k-1, \lfloor \ell / 2^{k-(k-1)} \rfloor) = (k-1, \lfloor \ell / 2 \rfloor)\), which is the parent of \((k,\ell)\).
  By \Cref{lem:noisy_tree_technical}~\ref{item:rec_G}, we have, for all \(j \in \{1,\dots,d\}\),
  \[
    G^{j}_{(k, \ell)} = G^{j}_{\tau_{(k,\ell)}(k-1)} + \ind{j = j^{\star}_{\tau_{(k,\ell)}(k-1)}}.
  \]
  Thus, we can write
  \[
    G_{(k, \ell)} = G_{\tau_{(k,\ell)}(k-1)} + \sum_{j = 1}^{d}e_{j}\ind{j = j^{\star}_{\tau_{(k,\ell)}(k-1)}}.
  \]
  Applying \Cref{lem:CART_indicators}~\ref{item:j_is_jstar} at the parent node \(\tau_{(k,\ell)}(k-1)\), we obtain
  \begin{equation*}
    G_{(k, \ell)} = G_{\tau_{(k,\ell)}(k-1)} + \sum_{j = 1}^{d} e_{j}\ind{j \in \mathcal{M}^{X}_{\texttt{try}}(\tau_{(k,\ell)}(k-1))} \prod_{i \in \mathcal{M}^{X}_{\texttt{try}}(\tau_{(k,\ell)}(k-1))} F^{ji}(G_{\tau_{(k,\ell)}(k-1)}).
  \end{equation*}
  By definition of \(W_{u,S}\) in the theorem statement, with \(u = G_{\tau_{(k,\ell)}(k-1)}\) and \(S = \mathcal{M}^{X}_{\texttt{try}}(\tau_{(k,\ell)}(k-1))\), this reads
  \begin{equation}\label{eq:Gkl_recursive}
    G_{(k, \ell)} = G_{\tau_{(k,\ell)}(k-1)} + \sum_{j = 1}^{d} e_{j}\, W_{u,S}(j).
  \end{equation}
  Let \(\mathcal{P}(\{1,\dots,d\})\) be the set of subsets of \(\{1,\dots,d\}\).
  Let \(f \colon \mathbb{N}^d \times \mathcal{P}(\{1,\dots,d\}) \to \mathbb{N}^d\) be the function defined, for all \(u \in \mathbb{N}^{d}\) and \(S \subseteq \{1,\dots,d\}\), by
  \begin{equation}\label{eq:f_sum}
    f(u, S) = u + \sum_{j=1}^{d} e_{j} W_{u,S}(j).
  \end{equation}

  \emph{Markov property.}
  Fix a node \((k, \ell) \in  \mathcal{N}\).
  Along the path \(\mathcal{P}_{(k, \ell)}\), the node \(\tau_{(k,\ell)}(m+1)\) is the child of \(\tau_{(k,\ell)}(m)\), for all \(m \in \{0,\dots,k-1\}\).
  Combining \eqref{eq:Gkl_recursive} and \eqref{eq:f_sum}, we can write, for any \(m \in \{0,\dots,k-1\}\),
  \[
    G_{\tau_{(k,\ell)}(m+1)} = f\bigl(G_{\tau_{(k,\ell)}(m)},\, \mathcal{M}^{X}_{\texttt{try}}(\tau_{(k,\ell)}(m))\bigr).
  \]
  By \Cref{def:noisy_tree}, the eligible sets \(\bigl(\mathcal{M}_{\texttt{try}}(\tau_{(k,\ell)}(m))\bigr)_{0 \leq m \leq k-1}\) are i.i.d.\ uniform over \(\mathcal{S}_{\texttt{mtry}}\) and independent of \((\mathbf{X}^{p}, Y)\).
  Hence, their signal parts \(\bigl(\mathcal{M}^{X}_{\texttt{try}}(\tau_{(k,\ell)}(m))\bigr)_{0 \leq m \leq k-1}\) are i.i.d.\ as well.
  Moreover, \(G_{(0,0)} = 0_{\mathbb{N}^d}\).
  Therefore, the process \(\bigl(G_{\tau_{(k,\ell)}(m)}\bigr)_{0 \leq m \leq k}\) along \(\mathcal{P}_{(k, \ell)}\) is a time-homogeneous Markov chain on \(\mathbb{N}^d\) with initial distribution \(\delta_{0_{\mathbb{N}^d}}\) \citep{Levin2017markov}.
  Let \(\mathcal{M}^{X}_{\texttt{try}}\) be a random set with the common law of the \(\mathcal{M}^{X}_{\texttt{try}}(k',\ell')\), for \((k',\ell') \in \mathcal{N}\).
  The transition kernel \(P\) of the chain is then given, for all \(u,v \in \mathbb{N}^d\), by
  \[
    P(u,v) = \mathbb{P}(f(u,\mathcal{M}^{X}_{\texttt{try}}) = v) = \sum_{S \subseteq \{1,\dots,d\}} \mathbb{P}(\mathcal{M}^{X}_{\texttt{try}} = S) \ind{f(u,S) = v}.
  \]

  \emph{Law of the signal part.}
  By \Cref{lem:gamma_0}~\ref{item:law_signal_part}, for all \(S \subseteq \{1,\dots,d\}\), \(\mathbb{P}(\mathcal{M}^{X}_{\texttt{try}} = S) = \gamma_{S}\).
  Thus, for all \(u,v \in \mathbb{N}^d\),
  \[
    P(u,v) = \sum_{S \subseteq \{1,\dots,d\}} \gamma_{S} \ind{f(u,S) = v}.
  \]

  \emph{Reachable states.}
  Let us enumerate the reachable states from a given \(u \in  \mathbb{N}^d\).
  Let \(S \subseteq \{1,\dots,d\}\) with \(S \neq \emptyset\).
  The equivalence \eqref{eq_proof_beats} in the proof of \Cref{lem:CART_indicators} only uses that \(G \in \mathbb{N}^{d}\), and thus holds with \(u\) in place of \(G\).
  By \Cref{lem:coefficients}, for all \(i, j \in S\) such that \(i \neq j\), exactly one of \(F^{ij}(u)\) and \(F^{ji}(u)\) equals \(1\).
  Hence, the maximizer \(j^{\star}_{u,S}\) of \(j \mapsto \alpha_{j}^{2}2^{-2u_{j}}\) over \(S\) is unique.
  Since \(\phi_{jj} = 0\) for all \(j \in S\), we have \(F^{jj}(u) = 1\).
  By \eqref{eq_proof_beats}, \(W_{u,S}(j^{\star}_{u,S}) = 1\) and \(W_{u,S}(i) = 0\) for all \(i \in S\) such that \(i \neq j^{\star}_{u,S}\).
  Moreover, \(W_{u,S}(i) = 0\) for all \(i \notin S\).
  Therefore,
  \[
    f(u,S) = u + e_{j^{\star}_{u,S}}.
  \]
  Consequently, for any \(j \in \{1,\dots,d\}\), \(\ind{f(u,S) = u + e_{j}} = 1\) if and only if \(W_{u,S}(j) = 1\).
  Let \(S = \emptyset\).
  Then, for all \(j \in \{1,\dots,d\}\), \(\ind{j \in S} = 0\) and thus \(W_{u,S}(j) = 0\).
  Therefore,
  \[
    f(u, \emptyset) = u + \sum_{j=1}^{d} e_{j} W_{u,\emptyset}(j) = u.
  \]
  Combined with the case \(S \neq \emptyset\), for which \(f(u,S) = u + e_{j^{\star}_{u,S}} \neq u\), we obtain that \(f(u,S) = u\) if and only if \(S = \emptyset\).
  It follows that
  \begin{align*}
    P(u,u + e_{j}) &= \sum_{S \subseteq \{1,\dots,d\}} \gamma_{S} \ind{f(u,S) = u + e_{j}} \\
    &= \sum_{S \subseteq \{1,\dots,d\}} \gamma_{S} W_{u,S}(j).
  \end{align*}
  Moreover,
  \begin{align*}
    P(u,u) &= \sum_{S \subseteq \{1,\dots,d\}} \gamma_{S} \ind{f(u,S) = u} \\
    &= \gamma_{\emptyset} \ind{f(u,\emptyset) = u} \\
    &= \gamma_{\emptyset}.
  \end{align*}
  Since every \(f(u,S)\) is either \(u\) or of the form \(u + e_{j}\), we have \(P(u,v) = 0\) for any other state \(v \in \mathbb{N}^{d}\).
  The transition kernel is thus the one given in the theorem statement, which concludes the proof.
\end{proof}

\begin{proof}[Proof of \Cref{thm:bounds}]
  Let \(j \in \{1,\dots,d\}\).
  Let \(u \in \mathbb{N}^{d}\).
  Let \(P\) and \((\gamma_{S})_{S \subseteq \{1,\dots,d\}}\) be the transition kernel and the weights of \Cref{thm:markov_chain}, applied to \(\mathcal{T}^p\).
  Let us first prove the bounds \(\gamma_1 \leq P(u, u + e_j) \leq \gamma\).
  From the definition of \(W_{u,S}\) in \Cref{thm:markov_chain}, we have, for any \(S \subseteq \{1,\dots,d\}\),
  \begin{align}\label{eq:W_bounds}
    0 \leq W_{u,S}(j) \leq 1.
  \end{align}
  We first prove the lower bound.
  We have
  \begin{align*}
    P(u,u + e_{j}) &= \sum_{S \subseteq \{1,\dots,d\}} \gamma_{S}W_{u,S}(j) \\
    &= \gamma_{\{j\}}F^{jj}(u) + \sum_{\substack{S \subseteq \{1,\dots,d\} \\ S \neq \{j\}}} \gamma_{S}W_{u,S}(j) \\
    &\geq \gamma_{\{j\}}F^{jj}(u),
  \end{align*}
  where the inequality holds using the lower bound in \eqref{eq:W_bounds}.
  Since \(\phi_{jj} = 0\), we have \(F^{jj}(u) = 1\).
  It follows that
  \[
    P(u, u+e_{j}) \geq \gamma_{\{j\}} = \frac{\binom{p}{\texttt{mtry} - 1}}{\binom{d + p}{\texttt{mtry}}} = \gamma_1.
  \]

  It remains to prove the upper bound.
  Using that, for all \(i \in \{1,\dots,d\}\), \(F^{ji}(u)\leq 1\), we have
  \begin{align*}
    P(u,u + e_{j}) &= \sum_{S \subseteq \{1,\dots,d\}} \gamma_{S}W_{u,S}(j) \\
    &= \sum_{S \subseteq \{1,\dots,d\}} \gamma_{S}\ind{j \in S}\prod_{i \in S}F^{ji}(u) \\
    &\leq  \sum_{\substack{S \subseteq \{1,\dots,d\} \\ j \in S}} \gamma_S.
  \end{align*}
  Let \((k',\ell') \in \mathcal{N}\).
  By \Cref{lem:gamma_0}~\ref{item:law_signal_part}, for all \(S \subseteq \{1,\dots,d\}\), \(\gamma_{S} = \mathbb{P}(\mathcal{M}^{X}_{\texttt{try}}(k',\ell') = S)\).
  Since \(j \leq d\), the event \(\{j \in \mathcal{M}_{\texttt{try}}(k',\ell')\}\) is the disjoint union of the events \(\{\mathcal{M}^{X}_{\texttt{try}}(k',\ell') = S\}\) over \(S \subseteq \{1,\dots,d\}\) such that \(j \in S\).
  Therefore, using \Cref{lem:gamma_0}~\ref{item:prob_eligible}, we obtain
  \[
    P(u,u + e_{j})
    \leq \mathbb{P}(j \in \mathcal{M}_{\texttt{try}}(k',\ell'))
    = \frac{\texttt{mtry}}{d+p} = \gamma.
  \]
  Combining the above, we deduce that, for all \(u \in \mathbb{N}^{d}\),
  \begin{align}
    \gamma_1 \leq P(u, u + e_j) \leq \gamma. \label{eq:bounds_noisy_tree}
  \end{align}

  By \Cref{thm:markov_chain}, for any node \((k,\ell)\) of \(\mathcal{T}^p\), the process \(\bigl(G_{\tau_{(k,\ell)}(m)}\bigr)_{0 \leq m \leq k}\) along the path \(\mathcal{P}_{(k,\ell)}\) is a Markov chain on \(\mathbb{N}^d\) with initial distribution \(\delta_{0_{\mathbb{N}^d}}\) and transition kernel \(P\).
  In particular, the law of \(G_{(k,\ell)}\) is that of this chain at step \(k\), and thus does not depend on \(\ell\).
  We may therefore define, for all \(k \geq 0\),
  \[
    \mu_{k}^{j} = \mathbb{E}\bigl[4^{-G^{j}_{(k,\ell)}}\bigr].
  \]
  Let us now bound \(\mu_{k}^{j}\) by performing a one-step analysis along the path.
  Let \(k \geq 1\).
  Let \((k,\ell)\) be a node of \(\mathcal{T}^p\), so that its parent along \(\mathcal{P}_{(k,\ell)}\) is \(\tau_{(k,\ell)}(k-1)\).
  For all \(u \in \mathbb{N}^d\), let \(p_{j}(u) = P(u, u + e_{j})\).
  By \Cref{lem:noisy_tree_technical}~\ref{item:rec_G},
  \[
    G^{j}_{(k,\ell)} = G^{j}_{\tau_{(k,\ell)}(k-1)} + \ind{j = j^{\star}_{\tau_{(k,\ell)}(k-1)}}.
  \]
  By definition of the transition kernel \(P\), conditionally on \(G_{\tau_{(k,\ell)}(k-1)}\) the event \(\{j = j^{\star}_{\tau_{(k,\ell)}(k-1)}\}\) is the transition \(G_{\tau_{(k,\ell)}(k-1)} \to G_{\tau_{(k,\ell)}(k-1)} + e_{j}\), which occurs with probability \(p_{j}\bigl(G_{\tau_{(k,\ell)}(k-1)}\bigr)\).
  Splitting on this event, we obtain
  \begin{align*}
    \mathbb{E}\bigl[4^{-G^{j}_{(k,\ell)}} \mid G_{\tau_{(k,\ell)}(k-1)}\bigr]
    &= 4^{-\bigl(G^{j}_{\tau_{(k,\ell)}(k-1)} + 1\bigr)}\, \mathbb{P}\bigl(j = j^{\star}_{\tau_{(k,\ell)}(k-1)} \mid G_{\tau_{(k,\ell)}(k-1)}\bigr) \\
    &\quad + 4^{-G^{j}_{\tau_{(k,\ell)}(k-1)}}\, \mathbb{P}\bigl(j \neq j^{\star}_{\tau_{(k,\ell)}(k-1)} \mid G_{\tau_{(k,\ell)}(k-1)}\bigr) \\
    &= 4^{-\bigl(G^{j}_{\tau_{(k,\ell)}(k-1)} + 1\bigr)}\, p_{j}\bigl(G_{\tau_{(k,\ell)}(k-1)}\bigr) \\
    &\quad + 4^{-G^{j}_{\tau_{(k,\ell)}(k-1)}}\, \bigl(1 - p_{j}\bigl(G_{\tau_{(k,\ell)}(k-1)}\bigr)\bigr) \\
    &= \left(1 - \frac{3}{4}\, p_{j}\bigl(G_{\tau_{(k,\ell)}(k-1)}\bigr)\right) 4^{-G^{j}_{\tau_{(k,\ell)}(k-1)}}.
  \end{align*}
  By the bounds \(\gamma_1 \leq p_{j}(u) \leq \gamma\) of \eqref{eq:bounds_noisy_tree}, which hold for all \(u \in \mathbb{N}^d\),
  \[
    \left(1 - \frac{3}{4}\gamma\right) 4^{-G^{j}_{\tau_{(k,\ell)}(k-1)}}
    \leq \mathbb{E}\bigl[4^{-G^{j}_{(k,\ell)}} \mid G_{\tau_{(k,\ell)}(k-1)}\bigr]
    \leq \left(1 - \frac{3}{4}\gamma_1\right) 4^{-G^{j}_{\tau_{(k,\ell)}(k-1)}}.
  \]
  Therefore, taking the expectation yields
  \[
    \left(1 - \frac{3}{4}\gamma\right) \mu_{k-1}^{j} \leq \mu_{k}^{j} \leq \left(1 - \frac{3}{4}\gamma_1\right) \mu_{k-1}^{j}.
  \]
  Let \(K \geq 0\).
  Iterating this inequality over \(k \in \{1,\dots,K\}\) from the initial value \(\mu_{0}^{j} = 1\), we obtain
  \begin{align}
    \left(1 - \frac{3}{4}\gamma\right)^{K} \leq \mu_{K}^{j} \leq \left(1 - \frac{3}{4}\gamma_1\right)^{K}. \label{eq:bounds_mu}
  \end{align}

  If \(K = 0\), the tree \(\mathcal{T}^p_{0}\) contains no split.
  Hence, its MDI is zero, and both bounds in \eqref{eq:thm_bounds} equal zero.
  Let now \(K \geq 1\).
  By \Cref{lem:mdi_decomposition}, and using that \(\mathbb{E}\bigl[4^{-G^{j}_{(K,\ell)}}\bigr] = \mu_{K}^{j}\) for every \(\ell\),
  \begin{align}
    \mathbb{E}[\operatorname{MDI}_{\mathcal{T}^p_{K}}(X^{(j)})]
    &= \frac{\alpha_j^2}{12}\left(1 - \frac{1}{2^K}\sum_{\ell=0}^{2^K-1} \mathbb{E}\bigl[4^{-G^{j}_{(K,\ell)}}\bigr]\right) \label{eq:mdi_mean_decomp} \\
    &= \frac{\alpha_j^2}{12}\left(1 - \mu_{K}^{j}\right). \nonumber
  \end{align}
  Injecting \eqref{eq:bounds_mu}, we conclude that
  \[
    \frac{\alpha_j^2}{12}\left(1 - \left(1 - \frac{3}{4}\gamma_1\right)^{K}\right)
    \leq \mathbb{E}[\operatorname{MDI}_{\mathcal{T}^p_{K}}(X^{(j)})]
    \leq \frac{\alpha_j^2}{12}\left(1 - \left(1 - \frac{3}{4}\gamma\right)^{K}\right),
  \]
  which proves \eqref{eq:thm_bounds}.
\end{proof}

\begin{proof}[Proof of \Cref{lem:q_bounds}]
  If \(\texttt{mtry} = 1\), then \(q = 1\) and both exponents are zero.
  Assume now that \(\texttt{mtry} \geq 2\).
  Expanding both binomial coefficients in \eqref{eq:q_factor}, we obtain
  \[
    q = \prod_{i=0}^{\texttt{mtry}-2}\frac{p-i}{d+p-1-i} = \prod_{i=0}^{\texttt{mtry}-2}\left(1 - a_{i}\right),
  \]
  where \(a_{i} = (d-1)/(d+p-1-i)\), for all \(i \in \{0,\dots,\texttt{mtry}-2\}\).
  Since \(d \geq \texttt{mtry} \geq 2\) and \(p - i \geq p - \texttt{mtry} + 2 \geq 1\), we have \(a_{i} \in (0,1)\) for all \(i \in \{0,\dots,\texttt{mtry}-2\}\).
  Since \(i \mapsto d+p-1-i\) is decreasing, we have \(a_{0} \leq a_{i} \leq a_{\texttt{mtry}-2}\) for all \(i \in \{0,\dots,\texttt{mtry}-2\}\).

  \emph{Upper bound.}
  Since \(1 - a \leq e^{-a}\) for all \(a \in \mathbb{R}\), we have \(q \leq (1-a_{0})^{\texttt{mtry}-1} \leq e^{-(\texttt{mtry}-1)a_{0}}\).
  Since \((\texttt{mtry}-1)a_{0} = (\texttt{mtry}-1)(d-1)/(d+p-1)\), this is the upper bound.

  \emph{Lower bound.}
  Since \(\log(1-a) \geq -a/(1-a)\) for all \(a \in [0,1)\), and \(a \mapsto a/(1-a)\) is nondecreasing on \([0,1)\), we have
  \[
    \log q \geq -(\texttt{mtry}-1)\,\frac{a_{\texttt{mtry}-2}}{1 - a_{\texttt{mtry}-2}}.
  \]
  Since \(a_{\texttt{mtry}-2} = (d-1)/(d+p-\texttt{mtry}+1)\), we have \(a_{\texttt{mtry}-2}/(1 - a_{\texttt{mtry}-2}) = (d-1)/(p-\texttt{mtry}+2)\).
  Thus \(q \geq \exp(-(\texttt{mtry}-1)(d-1)/(p-\texttt{mtry}+2))\).
\end{proof}

\begin{proof}[Proof of \Cref{cor:consequences_thm_bound1}]
  Since \(\lvert p - \texttt{mtry} \rvert \leq \texttt{mtry} \cdot d\) whenever \(p \leq \texttt{mtry}\), the assumption \(\texttt{mtry} \cdot d = o(p-\texttt{mtry})\) gives \(p > \texttt{mtry}\) for all \(p\) large enough, which we assume from now on.
  Let \(K \geq 0\).
  Let \(f \colon [0,1] \to \mathbb{R}\) be defined, for all \(r \in [0,1]\), by \(f(r) = 1 - (1 - 3r/4)^{K}\).
  For all \(r \in [0,1]\), we have \(f''(r) = -\frac{9}{16}K(K-1)(1 - 3r/4)^{K-2} \leq 0\).
  Hence \(f\) is concave on \([0,1]\).
  Since \(f(0) = 0\), concavity gives \(f(\lambda r) \geq \lambda f(r)\) for all \(\lambda, r \in [0,1]\).
  Since \(\gamma_{1} = q\gamma\) by \eqref{eq:q_factor}, with \(q \in [0,1]\) and \(\gamma \in [0,1]\), we obtain \(f(\gamma_{1}) \geq q\,f(\gamma)\).

  Let \(j \in \{1,\dots,d\}\).
  Rewriting the bounds of \Cref{thm:bounds} using \(f\) and \(\Phi\) as in \eqref{eq:upper_bound} yields, for all \(K\geq 0\), \(j \in \{1,\dots,d\}\)
  \begin{equation}\label{eq:bounds_ratio}
    q\,\Phi_{j}(K) \leq \frac{\alpha_{j}^{2}}{12}f(\gamma_{1}) \leq \mathbb{E}[\operatorname{MDI}_{\mathcal{T}^p_{K}}(X^{(j)})] \leq \Phi_{j}(K).
  \end{equation}
  Since \((\texttt{mtry}-1)(d-1) \leq \texttt{mtry} \cdot d\) and \(p - \texttt{mtry} + 2 > p - \texttt{mtry} > 0\), \Cref{lem:q_bounds} gives
  \[
    1 \geq q \geq \exp\left(-\frac{\texttt{mtry} \cdot d}{p-\texttt{mtry}}\right).
  \]
  Since \(\texttt{mtry} \cdot d = o(p-\texttt{mtry})\), the right-hand side tends to \(1\) as \(p \to \infty\).
  Thus \(q \to 1\) as \(p \to \infty\).

  \emph{Item~\ref{item:cor1_profile}.}
  Let \(K \geq 1\).
  Let \(j \in \{1,\dots,d\}\).
  Since \(\alpha_{j} \neq 0\) by \Cref{ass:coefficients} and \(\gamma > 0\), we have \(\Phi_{j}(K) > 0\).
  Dividing \eqref{eq:bounds_ratio} by \(\Phi_{j}(K)\) gives
  \[
    q - 1 \leq \frac{\mathbb{E}[\operatorname{MDI}_{\mathcal{T}^p_{K}}(X^{(j)})]}{\Phi_{j}(K)} - 1 \leq 0.
  \]
  Since \(1 - q\) depends neither on \(K\) nor on \(j\), we have
  \begin{align}
    \sup_{K \geq 1}\, \max_{j \in \{1,\dots,d\}} \left\lvert \frac{\mathbb{E}[\operatorname{MDI}_{\mathcal{T}^p_{K}}(X^{(j)})]}{\Phi_{j}(K)} - 1 \right\rvert \leq 1- q,
  \end{align}
  which concludes the proof of \ref{item:cor1_profile}, since \(q \to 1\) as \(p \to \infty\).

  \emph{Item~\ref{item:cor1_linear}.}
  For all \(x \in [0,1]\) and all \(K \geq 1\), we have \(1-(1-x)^{K} = x\sum_{k=0}^{K-1}(1-x)^{k}\).
  Since, by Bernoulli's inequality, \(1 - kx \leq (1-x)^{k} \leq 1\) for all \(k \in \{0,\dots,K-1\}\), we obtain, for all \(x \in [0,1]\) and all \(K \geq 1\),
  \begin{equation}\label{eq:bernoulli_bounds}
    Kx - \frac{K(K-1)}{2}x^{2} \leq 1 - (1-x)^{K} \leq Kx.
  \end{equation}
  Let \(K \geq 1\).
  Let \(j \in \{1,\dots,d\}\).
  Since \(\gamma \in [0,1]\), we have \(3\gamma/4 \in [0,1]\).
  Applying \eqref{eq:bernoulli_bounds} with \(x = 3\gamma/4\) gives
  \[
    \frac{3}{4}K\gamma - \frac{9}{32}K(K-1)\gamma^{2} \leq 1 - \left(1 - \frac{3}{4}\gamma\right)^{K} \leq \frac{3}{4}K\gamma.
  \]
  Multiplying by \(\alpha_{j}^{2}/12\) and using \eqref{eq:upper_bound}, we obtain
  \[
    \frac{\alpha_{j}^{2}K\gamma}{16}\left(1 - \frac{3}{8}(K-1)\gamma\right) \leq \Phi_{j}(K) \leq \frac{\alpha_{j}^{2}K\gamma}{16}.
  \]
  Since \(\alpha_{j}^{2}K\gamma/16 > 0\), dividing by \(\alpha_{j}^{2}K\gamma/16\) gives
  \begin{equation}\label{eq:phi_linear_bounds}
    1 - \frac{3}{8}(K-1)\gamma \leq \frac{\Phi_{j}(K)}{\alpha_{j}^{2}K\gamma/16} \leq 1.
  \end{equation}
  Combining \eqref{eq:phi_linear_bounds} with \eqref{eq:bounds_ratio} gives
  \[
    q\left(1 - \frac{3}{8}(K-1)\gamma\right) \leq \frac{\mathbb{E}[\operatorname{MDI}_{\mathcal{T}^p_{K}}(X^{(j)})]}{\alpha_{j}^{2}K\gamma/16} \leq 1.
  \]
  Since \(q \in [0,1]\) and \((K-1)\gamma \geq 0\), the left-hand side is at least \(q - \frac{3}{8}(K-1)\gamma \geq 1 - (1-q) - \frac{3}{8}K\gamma\).
  Subtracting \(1\) from each side gives
  \[
    -(1-q) - \frac{3}{8}K\gamma \leq \frac{\mathbb{E}[\operatorname{MDI}_{\mathcal{T}^p_{K}}(X^{(j)})]}{\alpha_{j}^{2}K\gamma/16} - 1 \leq 0.
  \]
  Thus item~\ref{item:cor1_linear} holds.
\end{proof}

\begin{proof}[Proof of \Cref{thm:mdi_signal_only_tree_mtry}]
  \emph{Threshold against a single competitor.}
  For all \(i \in \{1,\dots,d-1\}\), let \(k_{id} = \lceil \phi_{id} \rceil\), where \(\phi_{id} = \log_{2} (\lvert \alpha_{i} \rvert / \lvert \alpha_{d} \rvert)\) is defined in \eqref{eq:thresholds}.
  By definition of \(K^{\star}_{\texttt{mtry}}\), we have \(K^{\star}_{\texttt{mtry}} = \sum_{i=d-\texttt{mtry}+1}^{d-1} k_{id}\).
  Let \(i \in \{1,\dots,d-1\}\).
  By \Cref{lem:coefficients}, \(\phi_{id} \notin \mathbb{Z}\) and \(\phi_{di} = -\phi_{id}\).
  Let \(u \in \mathbb{N}^{d}\) such that \(u_{d} = 0\).
  By \eqref{eq:thresholds},
  \[
    F^{di}(u) = \ind{u_{d} - u_{i} \leq \phi_{di}} = \ind{u_{i} \geq \phi_{id}}.
  \]
  Since \(u_{i} \in \mathbb{Z}\) and \(\phi_{id} \notin \mathbb{Z}\), \(u_{i} \geq \phi_{id}\) if and only if \(u_{i} \geq k_{id}\).
  Thus, for all \(i \in \{1,\dots,d-1\}\) and all \(u \in \mathbb{N}^{d}\) such that \(u_{d} = 0\),
  \begin{equation}\label{eq:F_di_zero}
    F^{di}(u) = 1 \iff u_{i} \geq k_{id}.
  \end{equation}
  In other words, as long as \(X^{(d)}\) has not been split, \(X^{(d)}\) beats \(X^{(i)}\) if and only if \(X^{(i)}\) has been split at least \(k_{id}\) times.

  \emph{Split counts sum to the depth.}
  Let \((m,\ell) \in \mathcal{N}\).
  In a signal-only CART, every split is performed on a signal feature.
  Hence, for all \(m' \in \{0,\dots,m-1\}\), \(j^{\star}_{\tau_{(m,\ell)}(m')} \in \{1,\dots,d\}\).
  Summing the split counts of \Cref{def:noisy_tree_complexity} over the features, we obtain
  \begin{equation}\label{eq:sum_G_depth}
    \sum_{j=1}^{d} G^{j}_{(m,\ell)} = \sum_{m'=0}^{m-1} \ind{j^{\star}_{\tau_{(m,\ell)}(m')} \in \{1,\dots,d\}} = m.
  \end{equation}

  \emph{The weakest competitors minimize the total threshold.}
  Let \(S \subseteq \{1,\dots,d-1\}\) such that \(\lvert S \rvert = \texttt{mtry} - 1\).
  Let \(i_{1} < \dots < i_{\texttt{mtry}-1}\) be the elements of \(S\).
  Let \(r \in \{1,\dots,\texttt{mtry}-1\}\).
  The \(\texttt{mtry} - 1 - r\) distinct integers \(i_{r+1},\dots,i_{\texttt{mtry}-1}\) lie in \(\{i_{r}+1,\dots,d-1\}\).
  Hence, \(i_{r} \leq d - \texttt{mtry} + r\).
  By \Cref{ass:coefficients}, \(i \mapsto \phi_{id}\) is decreasing on \(\{1,\dots,d-1\}\).
  Hence, \(i \mapsto k_{id}\) is non-increasing, and \(k_{i_{r}d} \geq k_{(d-\texttt{mtry}+r)d}\).
  Summing over \(r \in \{1,\dots,\texttt{mtry}-1\}\), we obtain
  \begin{equation}\label{eq:sum_k_weakest}
    \sum_{i \in S} k_{id} \geq \sum_{r=1}^{\texttt{mtry}-1} k_{(d-\texttt{mtry}+r)d} = K^{\star}_{\texttt{mtry}}.
  \end{equation}

  \emph{No node of depth below \(K^{\star}_{\texttt{mtry}}\) splits on \(X^{(d)}\).}
  Let \((m,\ell) \in \mathcal{N}\) be a node such that \(j^{\star}_{(m,\ell)} = d\) and \(G^{d}_{(m,\ell)} = 0\).
  In other words, \((m,\ell)\) is the first split on \(X^{(d)}\) along its branch.
  Let \(S = \mathcal{M}_{\texttt{try}}(m,\ell)\).
  By \eqref{eq:j_is_jstar} with \(j = d\), \(d \in S\) and, for all \(i \in S\), \(F^{di}(G_{(m,\ell)}) = 1\).
  The set \(S \setminus \{d\}\) is a subset of \(\{1,\dots,d-1\}\) with \(\texttt{mtry} - 1\) elements.
  Since \(G^{d}_{(m,\ell)} = 0\), applying \eqref{eq:F_di_zero} with \(u = G_{(m,\ell)}\) gives \(G^{i}_{(m,\ell)} \geq k_{id}\) for all \(i \in S \setminus \{d\}\).
  Combining \eqref{eq:sum_G_depth} and \eqref{eq:sum_k_weakest}, we get
  \[
    m = \sum_{j=1}^{d} G^{j}_{(m,\ell)} \geq \sum_{i \in S \setminus \{d\}} G^{i}_{(m,\ell)} \geq \sum_{i \in S \setminus \{d\}} k_{id} \geq K^{\star}_{\texttt{mtry}}.
  \]

  Now let \((m,\ell) \in \mathcal{N}\) such that \(j^{\star}_{(m,\ell)} = d\).
  Let \(m_{0} = \min\{m' \in \{0,\dots,m\} : j^{\star}_{\tau_{(m,\ell)}(m')} = d\}\), which is well defined since \(\tau_{(m,\ell)}(m) = (m,\ell)\).
  By minimality of \(m_{0}\), no ancestor of \(\tau_{(m,\ell)}(m_{0})\) splits on \(X^{(d)}\), so \(G^{d}_{\tau_{(m,\ell)}(m_{0})} = 0\).
  Applying the previous inequality to the node \(\tau_{(m,\ell)}(m_{0})\), we get \(m \geq m_{0} \geq K^{\star}_{\texttt{mtry}}\).
  Hence, for all \((m,\ell) \in \mathcal{N}_{K^{\star}_{\texttt{mtry}}-1}\),
  \(
    j^{\star}_{(m,\ell)} \neq d
  \).

  \emph{Conclusion.}
  Let \(K \in \{0,\dots,K^{\star}_{\texttt{mtry}}\}\).
  The truncated tree \(\mathcal{T}^{0}_{K}\) only contains the splits of the nodes in \(\mathcal{N}_{K-1}\), where \(\mathcal{N}_{-1} = \emptyset\).
  Applying \eqref{eq:population_mdi} to \(\mathcal{T}^{0}_{K}\), we get
  \[
    \operatorname{MDI}_{\mathcal{T}^0_{K}}(X^{(d)}) = \sum_{(m,\ell) \in \mathcal{N}_{K-1}} \ind{j^{\star}_{(m,\ell)} = d}\, \mathbb{P}(\mathbf{X} \in A_{(m,\ell)})\, L_{A_{(m,\ell)}}\bigl(j^{\star}_{(m,\ell)}, z^{\star}_{(m,\ell)}\bigr).
  \]
  Since \(K \leq K^{\star}_{\texttt{mtry}}\), we have \(\mathcal{N}_{K-1} \subseteq \mathcal{N}_{K^{\star}_{\texttt{mtry}}-1}\).
  Hence, every indicator \(\ind{j^{\star}_{(m,\ell)} = d}\) in the sum above is zero, and
  \[
    \operatorname{MDI}_{\mathcal{T}^0_{K}}(X^{(d)}) = 0,
  \]
  which concludes the proof.
\end{proof}

\clearpage
\section{Technical Lemmas}\label{sec:appendix_technical}
\begin{lemma}\label{lem:argmax_restriction}
  Let \(f : A \to \mathbb{R}\) and let \(B \subseteq A\).
  If \(\sup_{a \in A \setminus B} f(a) < \sup_{b \in B} f(b)\), then
  \[
    \argmax_{a \in A} f(a) = \argmax_{b \in B} f(b).
  \]
\end{lemma}
\begin{proof}
  Let \(M = \sup_{b \in B} f(b)\).
  For any \(b \in B\), we have \(f(b) \leq M\).
  For every \(a \in A \setminus B\), the assumption gives \(f(a) \leq \sup_{A\setminus B} f < M\).
  Thus the supremum of \(f\) on \(A\) is \(M\), and it is attained only in \(B\).
  Therefore \(\argmax_{a\in A} f(a) = \argmax_{b\in B} f(b)\).
\end{proof}

\begin{lemma}\label{lem:irrelevant_cond}
  Let \(U\) be a random vector.
  Let \(E\) and \(F\) be two events such that \(\mathbb{P}(E \cap F) > 0\).
  Assume that \(F\) is independent of the pair \((U, \mathbbm{1}_{E})\).
  Then,
  \[
    \mathcal{L}(U \mid E \cap F) = \mathcal{L}(U \mid E).
  \]
\end{lemma}
\begin{proof}
  Let \(B\) be a Borel set.
  Since \(F\) is independent of the pair \((U, \mathbbm{1}_{E})\), it is independent of both \(\{U \in B\} \cap E\) and \(E\).
  Hence,
  \begin{align*}
    \mathbb{P}(U \in B \mid E \cap F)
    &= \frac{\mathbb{P}(\{U \in B\} \cap E \cap F)}{\mathbb{P}(E \cap F)} \\
    &= \frac{\mathbb{P}(\{U \in B\} \cap E)\, \mathbb{P}(F)}{\mathbb{P}(E)\, \mathbb{P}(F)} \\
    &= \mathbb{P}(U \in B \mid E).
  \end{align*}
  Thus the conditional laws \(\mathcal{L}(U \mid E \cap F)\) and \(\mathcal{L}(U \mid E)\) coincide.
\end{proof}

\begin{lemma}\label{lem:coord_independence}
  Let \Cref{model:linear} hold.
  Let \(p \geq 0\).
  Let \(\mathcal{T}^p\) be a noisy CART as in \Cref{def:noisy_tree}.
  Then, the following statements hold:
  \begin{enumerate}[label=(\roman*)]
    \item\label{item:indep_signal} For every signal coordinate \(j \in \{1, \dots, d\}\), \(X^{(j)}\) is independent of \((\mathbf{X}^p)^{(-j)}\).
    \item\label{item:indep_noise} For every noise coordinate \(j \in \{d+1, \dots, d+p\}\), \(Z^{(j)}\) is independent of \(\bigl((\mathbf{X}^p)^{(-j)}, Y\bigr)\).
  \end{enumerate}
\end{lemma}
\begin{proof}
  Let \(\mathbf{Z} = (Z^{(d+1)}, \dots, Z^{(d+p)})\) be the noise vector.
  By \Cref{def:noisy_tree},
  \[
    \mathbf{X}^p = (X^{(1)}, \dots, X^{(d)}, Z^{(d+1)}, \dots, Z^{(d+p)}) = (\mathbf{X}, \mathbf{Z}).
  \]

  We first prove \ref{item:indep_signal}.
  By \Cref{model:linear}, \(\mathbf{X} \sim \mathcal{U}([0,1]^d)\), so the signal variables \(X^{(1)}, \dots, X^{(d)}\) are mutually independent.
  In particular, \(X^{(j)}\) is independent of \(\mathbf{X}^{(-j)}\).
  By \Cref{def:noisy_tree}, \(\mathbf{Z}\) is independent of \(\mathbf{X}\).
  Hence \(X^{(j)}\) is independent of \((\mathbf{X}^{(-j)}, \mathbf{Z}) = (\mathbf{X}^p)^{(-j)}\).

  We now prove \ref{item:indep_noise}.
  By \Cref{def:noisy_tree}, the noise variables \(Z^{(d+1)}, \dots, Z^{(d+p)}\) are mutually independent and independent of \((\mathbf{X}, Y)\), so \(Z^{(d+1)}, \dots, Z^{(d+p)}\) and the pair \((\mathbf{X}, Y)\) are jointly independent.
  In particular, \(Z^{(j)}\) is independent of \(\bigl(\mathbf{Z}^{(-j)}, \mathbf{X}, Y\bigr) = \bigl((\mathbf{X}^p)^{(-j)}, Y\bigr)\).
\end{proof}

\begin{lemma}\label{lem:binom_count}
  Let \(E\) be a finite set.
  Let \(k \in \mathbb{N}\).
  Then, with the convention \(\binom{n}{k} = 0\) for \(k > n\),
  \[
    \#\bigl\{ F \subseteq E : |F| = k \bigr\} = \binom{ |E| }{ k }.
  \]
\end{lemma}
\begin{proof}
  Let \(n = |E|\).
  If \(k > n\), then \(E\) has no subset with \(k\) elements, and both sides are zero.
  Assume now that \(k \in \{0,1,\dots,n\}\).
  Define
  \[
    A = \{(a_1,\dots,a_k) \in E^k : a_i \neq a_j \text{ for all } i,j \in \{1,\dots,k\}\text{ s.t. }i \neq j\}.
  \]
  Then,
  \[
    |A| = n(n-1)\cdots(n-k+1) = \frac{n!}{(n-k)!}.
  \]
  Also, for each \(F \subseteq E\) with \(|F|=k\), the set
  \[
    \{(a_1,\dots,a_k) \in A : \{a_1,\dots,a_k\} = F\}
  \]
  has cardinality \(k!\). Hence,
  \[
    |A| = k! \cdot \#\{F \subseteq E : |F| = k\}.
  \]
  Therefore,
  \[
    \#\{F \subseteq E : |F| = k\}
    = \frac{n!}{k!(n-k)!}
    = \binom{n}{k}
    = \binom{|E|}{k}.
  \]
\end{proof}

\begin{lemma}\label{lem:coefficients}
  Let \Cref{ass:coefficients} hold.
  For all \(i,j \in \{1,\ldots,d\}\), let \(\phi_{ij}\) and \(F^{ij}\) be as in \eqref{eq:thresholds}.
  Then, for all \(i,j \in \{1,\ldots,d\}\) with \(i \neq j\), \(\phi_{ij} \notin \mathbb{Z}\) and \(\phi_{ij} = -\phi_{ji}\).
  Furthermore, for all \(s \in \mathbb{N}^d\),
  \[
    F^{ij}(s) = 1 - F^{ji}(s).
  \]
\end{lemma}
\begin{proof}
  Let \(i,j \in \{1,\ldots,d\}\) with \(i \neq j\).
  Let \(s \in \mathbb{N}^d\).
  Then, we have

  \[
    \phi_{ij} = \log_2\left(\frac{|\alpha_i|}{|\alpha_j|}\right)
    = -\log_2\left(\frac{|\alpha_j|}{|\alpha_i|}\right)
    = -\phi_{ji}.
  \]

  By \Cref{ass:coefficients} applied to \((i,j)\), \(|\alpha_i|/|\alpha_j| \neq 2^{m}\) for all \(m \in \mathbb{N}\).
  By \Cref{ass:coefficients} applied to \((j,i)\), \(|\alpha_j|/|\alpha_i| \neq 2^{m}\) for all \(m \in \mathbb{N}\), that is, \(|\alpha_i|/|\alpha_j| \neq 2^{-m}\) for all \(m \in \mathbb{N}\).
  Hence \(\phi_{ij} = \log_2\!\left(|\alpha_i|/|\alpha_j|\right) \notin \mathbb{Z}\).
  It remains to show that \(F^{ij}(s) = 1 - F^{ji}(s)\).
  Using \(\phi_{ij} = -\phi_{ji}\), we get
  \begin{align*}
    F^{ij}(s) &= \ind{s_i - s_j \leq -\phi_{ji}} \\
    &= \ind{s_j - s_i \geq \phi_{ji}} \\
    &= 1 - \ind{s_j - s_i < \phi_{ji}}.
  \end{align*}
  Since \(\phi_{ji} \notin \mathbb{Z}\) and \(s_j - s_i \in \mathbb{Z}\), the events \(\{s_j - s_i < \phi_{ji}\}\) and \(\{s_j - s_i \leq \phi_{ji}\}\) coincide.
  Applying \eqref{eq:thresholds}, we conclude that
  \[
    F^{ij}(s) = 1 - \ind{s_j - s_i \leq \phi_{ji}} = 1 - F^{ji}(s).
  \]
\end{proof}

\begin{lemma}\label{lem:noisy_tree_technical}
  Let \(\mathcal{T}^p\) be a noisy CART as in \Cref{def:noisy_tree}.
  Then, the following statements hold:
  \begin{enumerate}[label=(\roman*)]
    \item Let \Cref{model:linear} hold.
      Let \(j \in \{1,\dots,d\}\) and let \(A_{(k,\ell)} = \prod_{i=1}^{d+p} [a^{i}_{(k,\ell)}, b^{i}_{(k,\ell)}] \subseteq [0,1]^{d+p}\) be the cell associated to node \((k,\ell)\).
      Then,
      \[
        b^{j}_{(k,\ell)} - a^{j}_{(k,\ell)} = 2^{-G^j_{(k,\ell)}}.
      \]
      \label{item:length}

    \item For all \(k \geq 1\), \(\ell \in \{0,\ldots,2^k-1\}\), \(j \in  \{1,\dots,d\}\),
      \[
        G^{j}_{(k, \ell)} = G^{j}_{\tau_{(k,\ell)}(k-1)} + \ind{j = j^{\star}_{\tau_{(k,\ell)}(k-1)}}.
      \]
      \label{item:rec_G}

    \item Let \Cref{model:linear} hold.
      Then, for all \(k \geq 0\), \(\ell \in \{0,\ldots,2^k-1\}\), \[D_{(k,\ell)} = \sum_{j=1}^{d} G^j_{(k,\ell)}.\] \label{item:D_k_sum}

    \item Let \Cref{model:linear} and \Cref{ass:noise_split} hold.
      Let \(k \geq 0\) and \(\ell \in \{0,\ldots,2^k-1\}\).
      Let
      \[
        A_{(k,\ell)} = \prod_{j=1}^{d+p} [a^{j}_{(k,\ell)}, b^{j}_{(k,\ell)}] \subseteq [0,1]^{d+p}
      \]
      be the cell associated to node \((k,\ell)\).
      Assume that \(\lambda_{\text{Leb}}(A_{(k,\ell)}) > 0\).
      If \(j^{\star}_{(k,\ell)} \in \{1,\dots,d\}\), then
      \[
        \lambda_{\text{Leb}}(A_{(k+1,2\ell)}) > 0
        \quad\text{and}\quad
        \lambda_{\text{Leb}}(A_{(k+1,2\ell+1)}) > 0.
      \]
      If \(j^{\star}_{(k, \ell)} \in \{d+1,\dots,d+p\}\), then
      \[
        \lambda_{\text{Leb}}(A_{(k+1, 2\ell)}) = \varepsilon_{(k,\ell)}\,\lambda_{\text{Leb}}(A_{(k,\ell)})
        \quad\text{and}\quad
        \lambda_{\text{Leb}}(A_{(k+1, 2\ell+1)}) = (1 - \varepsilon_{(k,\ell)})\,\lambda_{\text{Leb}}(A_{(k,\ell)}),
      \]
      where \(\varepsilon_{(k,\ell)} \sim \operatorname{Bern}(1/2)\) as in \Cref{ass:noise_split}.
      In particular, exactly one of the two children has zero Lebesgue measure.
      \label{item:lebesgue}
  \end{enumerate}
\end{lemma}

\begin{proof}
  \begin{enumerate}[label=(\roman*)]
    \item
      Let \((k,\ell)\) be a generic node in a noisy tree \(\mathcal{T}^p\).
      Let \(j \in \{1,\dots,d\}\).
      For \(m \in \{0,\dots,k\}\), let
      \[
        \delta_{m} = b^{j}_{\tau_{(k,\ell)}(m)} - a^{j}_{\tau_{(k,\ell)}(m)}
      \]
      be the length of the \(j\)-th interval at the ancestor of \((k,\ell)\) at depth \(m\).
      By \Cref{thm:scornet_linear}, together with the convention of \Cref{sec:noisy_tree_complexity} for cells of zero Lebesgue measure, a split on feature \(j\) occurs at the center of its interval and thus halves it.
      On the other hand, a split on any other feature leaves coordinate \(j\) unchanged.
      Hence, for all \(m \in \{0,\dots,k-1\}\),
      \[
        \delta_{m+1} = 2^{-\ind{j = j^{\star}_{\tau_{(k,\ell)}(m)}}} \delta_{m}.
      \]
      Unrolling this recursion, we get
      \[
        \delta_{k} = \delta_{0} \prod_{m=0}^{k-1} 2^{-\ind{j = j^{\star}_{\tau_{(k,\ell)}(m)}}}.
      \]
      Since \(A_{(0,0)} = [0,1]^{d+p}\), we have \(\delta_{0} = 1\).
      Therefore, using \Cref{def:noisy_tree_complexity}, we conclude that
      \begin{align*}
        b^{j}_{(k,\ell)} - a^{j}_{(k,\ell)}
        &= \delta_{k} \\
        &= 2^{-\sum_{m=0}^{k-1} \ind{j = j^{\star}_{\tau_{(k,\ell)}(m)}}} \\
        &= 2^{-G^{j}_{(k,\ell)}}.
      \end{align*}

    \item Let \(k \geq 1\), \(\ell \in \{0,\ldots,2^k-1\}\) and \(j \in \{1,\dots,d\}\).
      Write \(\ell' = \lfloor \ell/2 \rfloor\), so that \((k-1, \ell')\) is the parent of \((k,\ell)\).
      For all \(m \in \{0,\dots,k-1\}\),
      \[
        \tau_{(k,\ell)}(m) = \left(m,\ \left\lfloor \frac{\ell}{2^{k-m}} \right\rfloor\right) = \left(m,\ \left\lfloor \frac{\lfloor \ell/2 \rfloor}{2^{k-1-m}} \right\rfloor\right) = \tau_{(k-1,\ell')}(m),
      \]
      so the ancestors of \((k,\ell)\) up to depth \(k-1\) coincide with those of \((k-1,\ell')\). In particular, \(\tau_{(k,\ell)}(k-1) = (k-1,\ell')\).
      Unwrapping \Cref{def:noisy_tree_complexity}, we get
      \begin{align*}
        G^{j}_{(k,\ell)}
        &= \sum_{m=0}^{k-1} \ind{j = j^{\star}_{\tau_{(k,\ell)}(m)}} \\
        &= \sum_{m=0}^{k-2} \ind{j = j^{\star}_{\tau_{(k,\ell)}(m)}} + \ind{j = j^{\star}_{\tau_{(k,\ell)}(k-1)}} \\
        &= \sum_{m=0}^{k-2} \ind{j = j^{\star}_{\tau_{(k-1,\ell')}(m)}} + \ind{j = j^{\star}_{(k-1, \ell')}} \\
        &= G^{j}_{(k-1, \ell')} + \ind{j = j^{\star}_{(k-1, \ell')}}.
      \end{align*}

    \item Let \((k,\ell)\) be a generic node in a noisy tree \(\mathcal{T}^p\).
      At node \((k,\ell)\), the split index \(j_{(k, \ell)}^{\star}\) is a single element of \(\{1,\dots,d+p\}\).
      Therefore, for all \(i,j \in \{1,\dots,d\}\) such that \(i \neq j\), the events \(\{i = j_{(k, \ell)}^{\star}\}\) and \(\{j = j_{(k, \ell)}^{\star}\}\) are mutually exclusive. Thus,
      \begin{align*}
        \sum_{j=1}^{d} \ind{j = j_{(k, \ell)}^{\star}}
        &= \ind{\bigcup_{j=1}^{d} \{j = j_{(k, \ell)}^{\star}\}} \\
        &= \ind{j^{\star}_{(k, \ell)} \in \{1,\dots,d\}} \\
        &= \ind{\mathcal{M}_{\text{try}}\left(k,\ell\right) \cap \{1,\dots,d\} \neq \emptyset},
      \end{align*}
      where we concluded using \Cref{lem:no_noise_split}. It follows that
      \begin{align*}
        \sum^{d}_{j=1} G^j_{(k,\ell)} &= \sum^{d}_{j=1} \sum^{k-1}_{m=0} \ind{j = j^{\star}_{\tau_{(k,\ell)}(m)}} \\
        &= \sum^{k-1}_{m=0} \sum^{d}_{j=1} \ind{j = j^{\star}_{\tau_{(k,\ell)}(m)}} \\
        &= \sum^{k-1}_{m=0} \ind{\mathcal{M}_{\text{try}}\left(\tau_{(k,\ell)}(m)\right) \cap \{1,\dots,d\} \neq \emptyset} \\
        &= D_{(k,\ell)}.
      \end{align*}

    \item
      Let \((k,\ell)\) be a node of \(\mathcal{T}^p\) with \(\lambda_{\text{Leb}}(A_{(k,\ell)}) > 0\), cut along a signal variable \(j^{\star}_{(k,\ell)} \in \{1,\dots,d\}\).
      Write \(a = a^{j^{\star}}_{(k,\ell)}\) and \(b = b^{j^{\star}}_{(k,\ell)}\).
      By \Cref{thm:scornet_linear}, the cut occurs at the midpoint \(z_{(k,\ell)} = (a + b)/2\), splitting \([a, b]\) into \([a, z_{(k,\ell)}]\) and \([z_{(k,\ell)}, b]\), each of length \((b - a)/2\).
      Every other coordinate factor of \(A_{(k,\ell)}\) is left untouched.
      By the product structure of the Lebesgue measure, each child thus has Lebesgue measure \(\lambda_{\text{Leb}}(A_{(k,\ell)})/2\).
      Since \(\lambda_{\text{Leb}}(A_{(k,\ell)}) > 0\), we obtain
      \[
        \lambda_{\text{Leb}}(A_{(k+1,2\ell)}) > 0
        \quad\text{and}\quad
        \lambda_{\text{Leb}}(A_{(k+1,2\ell+1)}) > 0.
      \]

      Let \((k,\ell)\) be a node of \(\mathcal{T}^p\) with \(\lambda_{\text{Leb}}(A_{(k,\ell)}) > 0\), cut along a noise variable \(j \in \{d+1,\dots,d+p\}\).
      Let \(A_{(k+1, 2\ell)}\) and \(A_{(k+1, 2\ell+1)}\) be its left and right children.
      For any node \((k',\ell')\) of \(\mathcal{T}^p\) and any \(i \in \{1,\dots,d+p\}\), let \(A_{i,(k',\ell')} = [a^{i}_{(k',\ell')}, b^{i}_{(k',\ell')}]\) denote the \(i\)-th coordinate factor of the cell \(A_{(k',\ell')}\).
      Since the split acts only on coordinate \(j\), every other coordinate is left untouched.
      Hence, for \(n \in \{0,1\}\),
      \[
        A^{(-j)}_{(k+1, 2\ell+n)} = A^{(-j)}_{(k, \ell)}.
      \]
      By the product structure of the Lebesgue measure, for \(n \in \{0,1\}\),
      \[
        \lambda_{\text{Leb}}(A_{(k+1, 2\ell+n)}) = \lambda_{\text{Leb}}(A_{j,(k+1, 2\ell+n)})\,\lambda_{\text{Leb}}(A^{(-j)}_{(k, \ell)}).
      \]
      By \Cref{ass:noise_split}, the cut occurs at the edge \(z_{(k,\ell)} = a^{j}_{(k,\ell)} + \varepsilon_{(k,\ell)}(b^{j}_{(k,\ell)} - a^{j}_{(k,\ell)})\), which splits the interval \([a^{j}_{(k,\ell)}, b^{j}_{(k,\ell)}]\) into
      \[
        A_{j,(k+1, 2\ell)} = [a^{j}_{(k,\ell)}, z_{(k,\ell)}]
        \quad\text{and}\quad
        A_{j,(k+1, 2\ell+1)} = [z_{(k,\ell)}, b^{j}_{(k,\ell)}].
      \]
      These two intervals have respective lengths \(z_{(k,\ell)} - a^{j}_{(k,\ell)} = \varepsilon_{(k,\ell)}(b^{j}_{(k,\ell)} - a^{j}_{(k,\ell)})\) and \(b^{j}_{(k,\ell)} - z_{(k,\ell)} = (1 - \varepsilon_{(k,\ell)})(b^{j}_{(k,\ell)} - a^{j}_{(k,\ell)})\).
      Since \(\lambda_{\text{Leb}}(A_{(k,\ell)}) = (b^{j}_{(k,\ell)} - a^{j}_{(k,\ell)})\,\lambda_{\text{Leb}}(A^{(-j)}_{(k,\ell)})\), we obtain
      \[
        \lambda_{\text{Leb}}(A_{(k+1, 2\ell)}) = \varepsilon_{(k,\ell)}\,\lambda_{\text{Leb}}(A_{(k,\ell)})
        \quad\text{and}\quad
        \lambda_{\text{Leb}}(A_{(k+1, 2\ell+1)}) = (1 - \varepsilon_{(k,\ell)})\,\lambda_{\text{Leb}}(A_{(k,\ell)}).
      \]
      Since \(\varepsilon_{(k,\ell)} \in \{0,1\}\) and \(\lambda_{\text{Leb}}(A_{(k,\ell)}) > 0\), exactly one of the two children has zero Lebesgue measure.
  \end{enumerate}
\end{proof}

\begin{lemma}[Noise-interval dichotomy]\label{lem:noise_interval_dichotomy}
  Let \Cref{ass:noise_split} hold.
  Let \(p \in \mathbb{N}\).
  Let \(\mathcal{T}^p\) be a noisy CART as in \Cref{def:noisy_tree}.
  Let \((k,\ell)\) be a node of \(\mathcal{T}^p\).
  Let \(A = \prod_{j=1}^{d+p} [a^{j}, b^{j}] \subseteq [0,1]^{d+p}\) be the cell associated to node \((k,\ell)\).
  Then, for all \(j \in \{d+1,\dots,d+p\}\),
  \[
    \bigl[a^{j}, b^{j}\bigr] \in \bigl\{ [0,1], \{0\}, \{1\} \bigr\}.
  \]
\end{lemma}
\begin{proof}
  Let \(j \in \{d+1,\dots,d+p\}\).
  For \(m \in \{0,\dots,k\}\), let
  \[
    I_{m} = [a^{j}_{\tau_{(k,\ell)}(m)}, b^{j}_{\tau_{(k,\ell)}(m)}]
  \]
  be the \(j\)-th interval of the ancestor of \((k,\ell)\) at depth \(m\).
  We show by induction on \(m\) that \(I_{m} \in \bigl\{[0,1], \{0\}, \{1\}\bigr\}\).
  For \(m = 0\), \(\tau_{(k,\ell)}(0) = (0,0)\) and \(A_{(0,0)} = [0,1]^{d+p}\), so \(I_{0} = [0,1]\).
  Let \(m \in \{0,\dots,k-1\}\) and assume \(I_{m} \in \bigl\{[0,1], \{0\}, \{1\}\bigr\}\).
  If \(j^{\star}_{\tau_{(k,\ell)}(m)} \neq j\), the split acts on another coordinate, so \(I_{m+1} = I_{m}\).
  Let \(j^{\star}_{\tau_{(k,\ell)}(m)} = j\).
  Write \(I_{m} = [a,b]\).
  By \Cref{ass:noise_split}, the cut occurs at the edge
  \[
    z = a + \varepsilon_{\tau_{(k,\ell)}(m)}\,(b - a), \qquad \varepsilon_{\tau_{(k,\ell)}(m)} \in \{0,1\}.
  \]
  The interval \(I_{m} = [a, b]\) is thus split into the two children \([a, z]\) and \([z, b]\), one of which is \(I_{m+1}\).
  If \(\varepsilon_{\tau_{(k,\ell)}(m)} = 0\), then \(z = a\), so the two children are \(\{a\}\) and \([a, b] = I_{m}\).
  If \(\varepsilon_{\tau_{(k,\ell)}(m)} = 1\), then \(z = b\), so the two children are \([a, b] = I_{m}\) and \(\{b\}\).
  In both cases,
  \[
    I_{m+1} \in \bigl\{\, I_{m},\ \{a\},\ \{b\} \,\bigr\}.
  \]
  If \(I_{m} = [0,1]\), then \(a = 0\), \(b = 1\) and thus \(I_{m+1} \in \bigl\{[0,1], \{0\}, \{1\}\bigr\}\).
  If \(I_{m}\) equals \(\{0\}\) or \(\{1\}\), then \(a = b\), so \(\{a\} = \{b\} = I_{m}\) and \(I_{m+1} = I_{m}\).
  In every case, \(I_{m+1} \in \bigl\{[0,1], \{0\}, \{1\}\bigr\}\).
  Taking \(m = k\), \(\tau_{(k,\ell)}(k) = (k,\ell)\), so \([a^{j}, b^{j}] = I_{k} \in \bigl\{[0,1], \{0\}, \{1\}\bigr\}\).
\end{proof}

\begin{lemma}\label{lem:noise_cell_indicator}
  Let \Cref{ass:noise_split} hold.
  Let \(p \in \mathbb{N}\).
  Let \(\mathcal{T}^p\) be a noisy CART as in \Cref{def:noisy_tree}.
  Let \((k,\ell)\) be a node of \(\mathcal{T}^p\).
  Let \(A = \prod_{j=1}^{d+p} [a^{j}, b^{j}]\) be the cell associated to node \((k,\ell)\), and let \(A^{Z} = \prod_{j=d+1}^{d+p} \bigl[a^{j}, b^{j}\bigr]\) be its noise part.
  Then, almost surely,
  \[
    \ind{\mathbf{Z} \in A^{Z}} = \lambda_{\text{Leb}}\bigl(A^{Z}\bigr).
  \]
\end{lemma}
\begin{proof}
  Let \(E = \bigcap_{j=d+1}^{d+p} \{Z^{(j)} \in \,]0,1[\,\}\).
  Let \(j \in \{d+1,\dots,d+p\}\).
  We first show that, on the event \(E\), \[\ind{Z^{(j)} \in [a^{j}, b^{j}]} = \lambda_{\text{Leb}}\bigl([a^{j}, b^{j}]\bigr).\]
  By \Cref{lem:noise_interval_dichotomy}, \([a^{j}, b^{j}] \in \bigl\{[0,1], \{0\}, \{1\}\bigr\}\).
  If \([a^{j}, b^{j}] = [0,1]\), then, on \(E\), \(Z^{(j)} \in \,]0,1[\, \subseteq [0,1]\).
  Therefore, \[\ind{Z^{(j)} \in [a^{j}, b^{j}]} = 1 = \lambda_{\text{Leb}}([0,1]).\]
  If \([a^{j}, b^{j}] \in \bigl\{\{0\}, \{1\}\bigr\}\), then, on \(E\), \(Z^{(j)} \notin \{0,1\}\).
  Thus,
  \[
    \ind{Z^{(j)} \in [a^{j}, b^{j}]} = 0 = \lambda_{\text{Leb}}\bigl([a^{j}, b^{j}]\bigr).
  \]
  Taking the product over \(j \in \{d+1,\dots,d+p\}\), on the event \(E\),
  \[
    \ind{\mathbf{Z} \in A^{Z}}
    = \prod_{j=d+1}^{d+p} \ind{Z^{(j)} \in [a^{j}, b^{j}]}
    = \prod_{j=d+1}^{d+p} \lambda_{\text{Leb}}\bigl([a^{j}, b^{j}]\bigr)
    = \lambda_{\text{Leb}}\bigl(A^{Z}\bigr).
  \]
  It remains to check that \(\mathbb{P}(E) = 1\).
  By \Cref{def:noisy_tree}, the noise variables \(Z^{(d+1)}, \dots, Z^{(d+p)}\) admit a density supported on \([0,1]\).
  Hence, for all \(j \in \{d+1,\dots,d+p\}\), \(\mathbb{P}(Z^{(j)} \in \,]0,1[\,) = 1\), so \(\mathbb{P}(E) = 1\).
  Therefore, the identity holds almost surely.
\end{proof}

\begin{lemma}[Noise-cell measure along a path]\label{lem:noise_measure_product}
  Let \Cref{ass:noise_split} hold.
  Let \(p \in \mathbb{N}\).
  Let \(\mathcal{T}^p\) be a noisy CART as in \Cref{def:noisy_tree}.
  Let \(k \geq 0\) and \(\ell \in \{0,\dots,2^{k}-1\}\).
  Let \(A^{Z}_{(k,\ell)} = \prod_{i=d+1}^{d+p} \bigl[a^{i}_{(k,\ell)}, b^{i}_{(k,\ell)}\bigr]\) be the noise part of the cell \(A_{(k,\ell)}\).
  Let \(d_{(k,\ell)}(\cdot)\) be the direction function of \eqref{eq:direction_function}.
  Let
  \[
    \mathcal{P}^{Z}_{(k,\ell)} = \bigl\{ \tau_{(k,\ell)}(m) \mid 0 \leq m \leq k-1,\ j^{\star}_{\tau_{(k,\ell)}(m)} \in \{d+1,\dots,d+p\} \bigr\}
  \]
  be the set of noise splits on the path from the root to \((k,\ell)\).
  Then,
  \[
    \lambda_{\text{Leb}}\bigl(A^{Z}_{(k,\ell)}\bigr)
    = \prod_{\tau_{(k,\ell)}(m) \in \mathcal{P}^{Z}_{(k,\ell)}} \ind{\varepsilon_{\tau_{(k,\ell)}(m)} = 1 - d_{(k,\ell)}(m)}.
  \]
\end{lemma}
\begin{proof}
  For all \(m \in \{0,\dots,k\}\), let \(\mu_{m} = \lambda_{\text{Leb}}(A^{Z}_{\tau_{(k,\ell)}(m)})\) be the noise-cell measure at the ancestor of \((k,\ell)\) at depth \(m\).
  For all \(m \in \{0,\dots,k-1\}\), let
  \[
    g_{(k,\ell)}(m) =
    \begin{cases}
      \ind{\varepsilon_{\tau_{(k,\ell)}(m)} = 1 - d_{(k,\ell)}(m)} & \text{if } j^{\star}_{\tau_{(k,\ell)}(m)} \in \{d+1,\dots,d+p\}, \\
      1 & \text{if } j^{\star}_{\tau_{(k,\ell)}(m)} \in \{1,\dots,d\}.
    \end{cases}
  \]
  We show that, for all \(m \in \{0,\dots,k-1\}\), \(\mu_{m+1} = g_{(k,\ell)}(m)\, \mu_{m}\).
  Let \(m \in \{0,\dots,k-1\}\).
  The node \(\tau_{(k,\ell)}(m+1)\) is the child of \(\tau_{(k,\ell)}(m)\) in direction \(d_{(k,\ell)}(m)\).
  If \(j^{\star}_{\tau_{(k,\ell)}(m)} \in \{1,\dots,d\}\), the split acts on a signal coordinate, so every noise coordinate is left untouched.
  In this case, \[A^{Z}_{\tau_{(k,\ell)}(m+1)} = A^{Z}_{\tau_{(k,\ell)}(m)},\] hence \(\mu_{m+1} = \mu_{m} = g_{(k,\ell)}(m)\,\mu_{m}\).
  If \(j^{\star}_{\tau_{(k,\ell)}(m)} \in \{d+1,\dots,d+p\}\), let \(j = j^{\star}_{\tau_{(k,\ell)}(m)}\), \(a = a^{j}_{\tau_{(k,\ell)}(m)}\) and \(b = b^{j}_{\tau_{(k,\ell)}(m)}\).
  By \Cref{ass:noise_split}, the cut occurs at \(z = a + \varepsilon_{\tau_{(k,\ell)}(m)}(b - a)\).
  The left child thus has \(j\)-th interval \([a, z]\), of length \(\varepsilon_{\tau_{(k,\ell)}(m)}(b - a)\).
  The right child has \(j\)-th interval \([z, b]\), of length \((1 - \varepsilon_{\tau_{(k,\ell)}(m)})(b - a)\).
  Every other noise coordinate is left untouched.
  By the product structure of the Lebesgue measure, the left child has noise measure \(\varepsilon_{\tau_{(k,\ell)}(m)}\,\mu_{m}\) and the right child has noise measure \((1 - \varepsilon_{\tau_{(k,\ell)}(m)})\,\mu_{m}\).
  Since \(\tau_{(k,\ell)}(m+1)\) is the left child when \(d_{(k,\ell)}(m) = 0\) and the right child when \(d_{(k,\ell)}(m) = 1\), we get
  \[
    \mu_{m+1} = \ind{d_{(k,\ell)}(m) = 0}\,\varepsilon_{\tau_{(k,\ell)}(m)}\,\mu_{m} + \ind{d_{(k,\ell)}(m) = 1}\,\bigl(1 - \varepsilon_{\tau_{(k,\ell)}(m)}\bigr)\,\mu_{m}.
  \]
  Since \(\varepsilon_{\tau_{(k,\ell)}(m)} \in \{0,1\}\), both cases read \[\mu_{m+1} = \ind{\varepsilon_{\tau_{(k,\ell)}(m)} = 1 - d_{(k,\ell)}(m)}\,\mu_{m}.\]
  Thus, for all \(m \in \{0,\dots,k-1\}\), \(\mu_{m+1} = g_{(k,\ell)}(m)\,\mu_{m}\).
  Moreover, \(A^{Z}_{(0,0)} = [0,1]^{p}\), so \(\mu_{0} = 1\).
  Unrolling the recursion, we get
  \begin{align*}
    \lambda_{\text{Leb}}\bigl(A^{Z}_{(k,\ell)}\bigr)
    = \mu_{k}
    &= \mu_{0} \prod_{m=0}^{k-1} g_{(k,\ell)}(m) \\
    &= \prod_{\substack{0 \leq m \leq k-1 \\ j^{\star}_{\tau_{(k,\ell)}(m)} \in \{1,\dots,d\}}} g_{(k,\ell)}(m)
    \prod_{\substack{0 \leq m \leq k-1 \\ j^{\star}_{\tau_{(k,\ell)}(m)} \in \{d+1,\dots,d+p\}}} g_{(k,\ell)}(m) \\
    &= \prod_{\tau_{(k,\ell)}(m) \in \mathcal{P}^{Z}_{(k,\ell)}} \ind{\varepsilon_{\tau_{(k,\ell)}(m)} = 1 - d_{(k,\ell)}(m)},
  \end{align*}
  where the last equality holds because every signal factor equals \(1\) and the remaining indices are exactly those of \(\mathcal{P}^{Z}_{(k,\ell)}\).
\end{proof}

\begin{lemma}\label{lem:GD_measurable}
  Let \Cref{model:linear} hold.
  Let \(p \in \mathbb{N}\).
  Let \(\mathcal{T}^p\) be a noisy CART as in \Cref{def:noisy_tree}.
  Let \(k \geq 1\).
  Let \(\mathcal{J}^{\star}_{k} = (j^{\star}_{(k',\ell')})_{(k',\ell') \in \mathcal{N}_{k-1}}\) be the split indices of \(\mathcal{T}^p_{k}\).
  For any \(\ell \in \{0,\dots,2^{k}-1\}\), let \(G_{(k,\ell)}\) and \(D_{(k, \ell)}\) be as in \Cref{def:noisy_tree_complexity}.
  For any \(\ell \in \{0,\dots,2^{k}-1\}\), let \(A^{X}_{(k,\ell)} = \prod_{i=1}^{d} [a^{i}_{(k,\ell)}, b^{i}_{(k,\ell)}]\) be the signal part of the cell associated to node \((k,\ell)\).
  Then, \(G_{(k,\ell)}\), \(D_{(k,\ell)}\) and \(A^{X}_{(k,\ell)}\) are \(\mathcal{J}^{\star}_{k}\)-measurable.
\end{lemma}
\begin{proof}
  Let \(\ell \in \{0,\dots,2^{k}-1\}\).
  For any \(m \in \{0,\dots,k-1\}\), \(\tau_{(k,\ell)}(m) \in \mathcal{N}_{k-1}\), so that \(j^{\star}_{\tau_{(k,\ell)}(m)} \in \mathcal{J}^{\star}_{k}.\)
  Let \(j \in \{1,\dots,d\}\).
  As
  \[
    G^{j}_{(k,\ell)} = \sum_{m=0}^{k-1}\mathbf{1}\left[j = j^{\star}_{\tau_{(k,\ell)}(m)}\right]
  \]
  is a function of the split indices \(j^{\star}_{\tau_{(k,\ell)}(m)}\), it is \(\mathcal{J}^{\star}_{k}\)-measurable.
  Therefore,
  \[
    G_{(k, \ell)} = \left(G^{1}_{(k, \ell)}, \dots, G^{d}_{(k, \ell)}\right)
  \]
  is \(\mathcal{J}^{\star}_{k}\)-measurable.
  By \Cref{lem:noisy_tree_technical}~\ref{item:D_k_sum},
  \[
    D_{(k,\ell)} = \sum_{j=1}^{d} G^{j}_{(k,\ell)},
  \]
  which is a finite sum of \(\mathcal{J}^{\star}_{k}\)-measurable quantities, hence \(\mathcal{J}^{\star}_{k}\)-measurable.

  It remains to show that \(A^{X}_{(k,\ell)}\) is \(\mathcal{J}^{\star}_{k}\)-measurable.
  Let \(d_{(k,\ell)}\) be the direction function of \eqref{eq:direction_function}.
  Let \(m \in \{0,\dots,k-1\}\).
  Let us express \(A^{X}_{\tau_{(k,\ell)}(m+1)}\) as a function of \(A^{X}_{\tau_{(k,\ell)}(m)}\), \(j^{\star}_{\tau_{(k,\ell)}(m)}\) and \(d_{(k,\ell)}(m)\).
  Assume first that \(j^{\star}_{\tau_{(k,\ell)}(m)} = i \in \{1,\dots,d\}\).
  By \Cref{thm:scornet_linear}, together with the convention of \Cref{sec:noisy_tree_complexity} for cells of zero Lebesgue measure, the node \(\tau_{(k,\ell)}(m)\) is split at the center \(c\) of \([a^{i}_{\tau_{(k,\ell)}(m)}, b^{i}_{\tau_{(k,\ell)}(m)}]\).
  Hence, \(A^{X}_{\tau_{(k,\ell)}(m+1)}\) is obtained from \(A^{X}_{\tau_{(k,\ell)}(m)}\) by replacing its \(i\)-th side with \([a^{i}_{\tau_{(k,\ell)}(m)}, c]\) if \(d_{(k,\ell)}(m) = 0\), and with \([c, b^{i}_{\tau_{(k,\ell)}(m)}]\) if \(d_{(k,\ell)}(m) = 1\).
  Assume now that \(j^{\star}_{\tau_{(k,\ell)}(m)} \in \{d+1,\dots,d+p\}\).
  A split along a noise variable only modifies a noise side of the cell.
  Hence, \(A^{X}_{\tau_{(k,\ell)}(m+1)} = A^{X}_{\tau_{(k,\ell)}(m)}\).
  In both cases, \(A^{X}_{\tau_{(k,\ell)}(m+1)}\) is a deterministic function of \(A^{X}_{\tau_{(k,\ell)}(m)}\), \(j^{\star}_{\tau_{(k,\ell)}(m)}\) and \(d_{(k,\ell)}(m)\).
  The direction function \(d_{(k,\ell)}\) is deterministic, and \(A^{X}_{\tau_{(k,\ell)}(0)} = [0,1]^{d}\).
  By induction on \(m\), \(A^{X}_{(k,\ell)} = A^{X}_{\tau_{(k,\ell)}(k)}\) is a function of \((j^{\star}_{\tau_{(k,\ell)}(m)})_{0 \leq m \leq k-1}\).
  Since \(\tau_{(k,\ell)}(m) \in \mathcal{N}_{k-1}\) for all \(m \in \{0,\dots,k-1\}\), we conclude that \(A^{X}_{(k,\ell)}\) is \(\mathcal{J}^{\star}_{k}\)-measurable.
\end{proof}

\begin{lemma}\label{lem:var_subsets}
  Let \(d \in \mathbb{N}^{*}\).
  Let \(p \in \mathbb{N}\).
  Let \(\texttt{mtry} \in \{1,\dots,d+p\}\).
  Let \(\mathcal{S}_{\texttt{mtry}} = \bigl\{ S \subseteq \{1,\dots,d+p\} : |S| = \texttt{mtry} \bigr\}\).
  For any \(S \in \mathcal{S}_{\texttt{mtry}}\), write \(S^{X} = S \cap \{1,\dots,d\}\) and \(S^{Z} = S \cap \{d+1,\dots,d+p\}\), so that \(S = S^{X} \sqcup S^{Z}\), with \(\{d+1,\dots,d+p\} = \emptyset\) if \(p = 0\).
  Then, the following statements hold, with the convention \(\binom{n}{i} = 0\) for \(i < 0\) or \(i > n\):
  \begin{enumerate}[label=(\roman*)]
    \item
      \[
        |\mathcal{S}_{\texttt{mtry}}| = \binom{ d+p }{ \texttt{mtry} }.
      \] \label{item:card_E}
    \item For all \(S' \subseteq \{1,\dots,d\}\) such that \(|S'| \leq \texttt{mtry}\),
      \[
        |\{S \in \mathcal{S}_{\texttt{mtry}} : S^{X} = S'\}| = \binom{ p }{ \texttt{mtry} - |S'| }.
      \] \label{item:card_fiber}
    \item For all \(j \in \{1,\dots,d+p\}\),
      \[
        |\{S \in \mathcal{S}_{\texttt{mtry}} : j \in S\}| = \binom{ d+p-1 }{ \texttt{mtry} - 1 }.
      \] \label{item:card_containing}
  \end{enumerate}
\end{lemma}

\begin{proof}
  \begin{enumerate}[label=(\roman*)]
    \item Applying \Cref{lem:binom_count} with \(E = \{1,\dots,d+p\}\) and \(k = \texttt{mtry}\),
      \[
        |\mathcal{S}_{\texttt{mtry}}| = \#\bigl\{ S \subseteq \{1,\dots,d+p\} : |S| = \texttt{mtry} \bigr\} = \binom{ d+p }{ \texttt{mtry} }.
      \]

    \item Fix \(S' \subseteq \{1,\dots,d\}\) with \(|S'| \leq \texttt{mtry}\).
      We show that the map
      \begin{align*}
        \varphi : \bigl\{ S \in \mathcal{S}_{\texttt{mtry}} : S^{X} = S' \bigr\} &\to \bigl\{ T \subseteq \{d+1,\dots,d+p\} : |T| = \texttt{mtry} - |S'| \bigr\} \\
        S &\mapsto S^{Z}
      \end{align*}
      is a bijection.
      Let \(S\) be in the domain of \(\varphi\).
      Note that \(S^{Z} \subseteq \{d+1,\dots,d+p\}\).
      Moreover, \(|S^{Z}| = |S| - |S^{X}| = \texttt{mtry} - |S'|\).
      Hence \(\varphi(S)\) belongs to the target set.
      Thus \(\varphi\) is well defined.
      Next, consider the map
      \begin{align*}
        \varphi^{-1} : \bigl\{ T \subseteq \{d+1,\dots,d+p\} : |T| = \texttt{mtry} - |S'| \bigr\} &\to \bigl\{ S \in \mathcal{S}_{\texttt{mtry}} : S^{X} = S' \bigr\} \\
        T &\mapsto S' \sqcup T.
      \end{align*}
      Let \(T\) be in the domain of $\varphi^{-1}$.
      Note that \(S' \subseteq \{1,\dots,d\}\) and \(T \subseteq \{d+1,\dots,d+p\}\).
      Therefore, \(S' \cap T = \emptyset\) and
      \[
        |S' \sqcup T| = |S'| + |T| = |S'| + (\texttt{mtry} - |S'|)= \texttt{mtry}.
      \]
      Hence, \(S' \sqcup T \in \mathcal{S}_{\texttt{mtry}}\).
      Moreover, \((S' \sqcup T)^{X} = S'\).
      Hence \(S' \sqcup T\) belongs to the target set.
      Thus \(\varphi^{-1}\) is well defined.
      Finally, \(\varphi^{-1}(\varphi(S)) = S' \sqcup S^{Z} = S^{X} \sqcup S^{Z} = S\).
      Likewise, \(\varphi(\varphi^{-1}(T)) = (S' \sqcup T)^{Z} = T\).
      Thus the two maps are mutually inverse, and \(\varphi\) is a bijection.
      Finally, applying \Cref{lem:binom_count} with \(E = \{d+1,\dots,d+p\}\) and \(k = \texttt{mtry} - |S'|\) gives
      \begin{align*}
        |\{S \in \mathcal{S}_{\texttt{mtry}} : S^{X} = S'\}|
        &= \#\bigl\{ T \subseteq \{d+1,\dots,d+p\} : |T| = \texttt{mtry} - |S'| \bigr\} \\
        &= \binom{ p }{ \texttt{mtry} - |S'| }.
      \end{align*}

    \item Fix \(j \in \{1,\dots,d+p\}\).
      Let \(E_{j} = \{1,\dots,d+p\} \setminus \{j\}\).
      We show that the map
      \begin{align*}
        \psi : \bigl\{ S \in \mathcal{S}_{\texttt{mtry}} : j \in S \bigr\} &\to \bigl\{ T \subseteq E_{j} : |T| = \texttt{mtry} - 1 \bigr\} \\
        S &\mapsto S \setminus \{j\}
      \end{align*}
      is a bijection.
      Let \(S\) be in the domain of \(\psi\).
      Note that \(S \setminus \{j\} \subseteq E_{j}\).
      Moreover, since \(j \in S\), \(|S \setminus \{j\}| = |S| - 1 = \texttt{mtry} - 1\).
      Hence \(\psi(S)\) belongs to the target set.
      Thus \(\psi\) is well defined.
      Next, consider the map
      \begin{align*}
        \psi^{-1} : \bigl\{ T \subseteq E_{j} : |T| = \texttt{mtry} - 1 \bigr\} &\to \bigl\{ S \in \mathcal{S}_{\texttt{mtry}} : j \in S \bigr\} \\
        T &\mapsto T \sqcup \{j\}.
      \end{align*}
      Let \(T\) be in the domain of \(\psi^{-1}\).
      Note that \(j \notin T\), since \(T \subseteq E_{j}\).
      Therefore, \(|T \sqcup \{j\}| = |T| + 1 = \texttt{mtry}\).
      Hence, \(T \sqcup \{j\} \in \mathcal{S}_{\texttt{mtry}}\).
      Moreover, \(j \in T \sqcup \{j\}\).
      Hence \(T \sqcup \{j\}\) belongs to the target set.
      Thus \(\psi^{-1}\) is well defined.
      Finally, \(\psi^{-1}(\psi(S)) = (S \setminus \{j\}) \sqcup \{j\} = S\), since \(j \in S\).
      Likewise, \(\psi(\psi^{-1}(T)) = (T \sqcup \{j\}) \setminus \{j\} = T\), since \(j \notin T\).
      Thus the two maps are mutually inverse, and \(\psi\) is a bijection.
      Finally, applying \Cref{lem:binom_count} with \(E = E_{j}\), which has \(d+p-1\) elements, and \(k = \texttt{mtry} - 1\) gives
      \begin{align*}
        |\{S \in \mathcal{S}_{\texttt{mtry}} : j \in S\}|
        &= \#\bigl\{ T \subseteq E_{j} : |T| = \texttt{mtry} - 1 \bigr\} \\
        &= \binom{ d+p-1 }{ \texttt{mtry} - 1 }.
      \end{align*}
  \end{enumerate}
\end{proof}

\begin{theorem}[Linear model, \cite{biau2012analysis}, \citet{scornet2023trees}]
  \label{thm:scornet_linear}
  Let \Cref{model:linear} hold.
  For any cell \(A = \prod_{\ell=1}^{d}[a_\ell, b_\ell] \subseteq [0, 1]^{d}\), the coordinate \(j^\star\) which maximizes the population CART-split criterion as per \eqref{eq:cart_split_criterion}
  satisfies
  \begin{equation}\label{eq:argmax_linear}
    j^{\star} \in \argmax_{\ell \in \{1,\ldots,d\}} \alpha_\ell^2(b_\ell - a_\ell)^2,
  \end{equation}
  and the splitting position \(z^{\star} = (a_{j^{\star}} + b_{j^{\star}}) / 2\) is the center of the cell. The associated variance reduction is

  \begin{equation}\label{eq:var_red_linear}
    L_{A}(j^{\star}, z^\star) = \frac{\alpha_{j^\star}^2}{4} \left[ \frac{b_{j^\star} - a_{j^\star}}{2} \right]^2.
  \end{equation}
\end{theorem}

\clearpage
\section{Empirical Random Forest Procedure}\label{app:empirical}

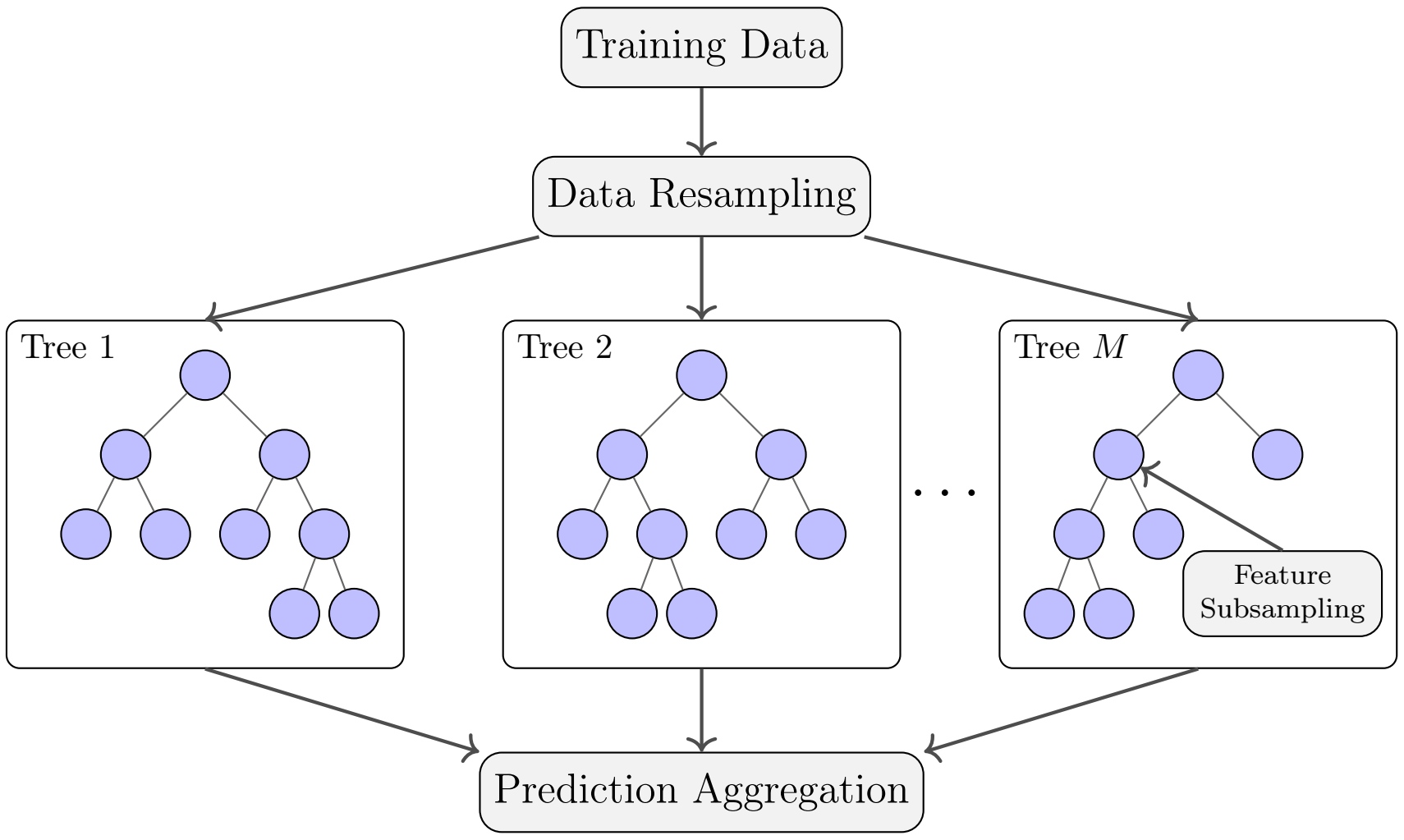
\begin{figure}[htbp]
  \centering
  \begin{tikzpicture}[
        scale=0.8, transform shape,
        node distance=0.5cm,
        box/.style={rectangle, draw, rounded corners=5pt, minimum width=2.5cm, minimum height=0.8cm, align=center, fill=gray!10},
        tree_box/.style={rectangle, draw, rounded corners=3pt, minimum width=4cm, minimum height=3.5cm, fill=white},
        tree_node/.style={circle, draw, fill=blue!25, minimum size=0.5cm, font=\tiny},
        arrow/.style={->, thick, black!70},
        tree_edge/.style={draw, black!60, thin}
    ]

    \node[box] (training) at (0, 7) {Training Data};

    \node[box] (resampling) at (0, 5.5) {Data Resampling};

    \draw[arrow] (training) -- (resampling);

    \node[tree_box] (tree1_box) at (-5, 2.5) {};
    \node[tree_box] (tree2_box) at (0, 2.5) {};
    \node[tree_box] (tree3_box) at (5, 2.5) {};

    \node[anchor=north west] at (tree1_box.north west) {\footnotesize Tree 1};
    \node[anchor=north west] at (tree2_box.north west) {\footnotesize Tree 2};
    \node[anchor=north west] at (tree3_box.north west) {\footnotesize Tree $M$};

    \coordinate (tree1_root) at (-5, 3.7);
    \coordinate (tree2_root) at (0, 3.7);
    \coordinate (tree3_root) at (5, 3.7);

    \node[tree_node] (t1_root) at (tree1_root) {};
    \node[tree_node] (t1_l) at ([shift={(-0.8,-0.8)}]tree1_root) {};
    \node[tree_node] (t1_r) at ([shift={(0.8,-0.8)}]tree1_root) {};
    \node[tree_node] (t1_ll) at ([shift={(-1.2,-1.6)}]tree1_root) {};
    \node[tree_node] (t1_lr) at ([shift={(-0.4,-1.6)}]tree1_root) {};
    \node[tree_node] (t1_rl) at ([shift={(0.4,-1.6)}]tree1_root) {};
    \node[tree_node] (t1_rr) at ([shift={(1.2,-1.6)}]tree1_root) {};
    \node[tree_node] (t1_rrl) at ([shift={(0.9,-2.4)}]tree1_root) {};
    \node[tree_node] (t1_rrr) at ([shift={(1.5,-2.4)}]tree1_root) {};

    \draw[tree_edge] (t1_root) -- (t1_l);
    \draw[tree_edge] (t1_root) -- (t1_r);
    \draw[tree_edge] (t1_l) -- (t1_ll);
    \draw[tree_edge] (t1_l) -- (t1_lr);
    \draw[tree_edge] (t1_r) -- (t1_rl);
    \draw[tree_edge] (t1_r) -- (t1_rr);
    \draw[tree_edge] (t1_rr) -- (t1_rrl);
    \draw[tree_edge] (t1_rr) -- (t1_rrr);

    \node[tree_node] (t2_root) at (tree2_root) {};
    \node[tree_node] (t2_l) at ([shift={(-0.8,-0.8)}]tree2_root) {};
    \node[tree_node] (t2_r) at ([shift={(0.8,-0.8)}]tree2_root) {};
    \node[tree_node] (t2_ll) at ([shift={(-1.2,-1.6)}]tree2_root) {};
    \node[tree_node] (t2_lr) at ([shift={(-0.4,-1.6)}]tree2_root) {};
    \node[tree_node] (t2_rl) at ([shift={(0.4,-1.6)}]tree2_root) {};
    \node[tree_node] (t2_rr) at ([shift={(1.2,-1.6)}]tree2_root) {};
    \node[tree_node] (t2_lrl) at ([shift={(-0.7,-2.4)}]tree2_root) {};
    \node[tree_node] (t2_lrr) at ([shift={(-0.1,-2.4)}]tree2_root) {};

    \draw[tree_edge] (t2_root) -- (t2_l);
    \draw[tree_edge] (t2_root) -- (t2_r);
    \draw[tree_edge] (t2_l) -- (t2_ll);
    \draw[tree_edge] (t2_l) -- (t2_lr);
    \draw[tree_edge] (t2_r) -- (t2_rl);
    \draw[tree_edge] (t2_r) -- (t2_rr);
    \draw[tree_edge] (t2_lr) -- (t2_lrl);
    \draw[tree_edge] (t2_lr) -- (t2_lrr);

    \node[tree_node] (t3_root) at (tree3_root) {};
    \node[tree_node] (t3_l) at ([shift={(-0.8,-0.8)}]tree3_root) {};
    \node[tree_node] (t3_r) at ([shift={(0.8,-0.8)}]tree3_root) {};
    \node[tree_node] (t3_ll) at ([shift={(-1.2,-1.6)}]tree3_root) {};
    \node[tree_node] (t3_lr) at ([shift={(-0.4,-1.6)}]tree3_root) {};
    \node[tree_node] (t3_lll) at ([shift={(-1.5,-2.4)}]tree3_root) {};
    \node[tree_node] (t3_llr) at ([shift={(-0.9,-2.4)}]tree3_root) {};

    \draw[tree_edge] (t3_root) -- (t3_l);
    \draw[tree_edge] (t3_root) -- (t3_r);
    \draw[tree_edge] (t3_l) -- (t3_ll);
    \draw[tree_edge] (t3_l) -- (t3_lr);
    \draw[tree_edge] (t3_ll) -- (t3_lll);
    \draw[tree_edge] (t3_ll) -- (t3_llr);

    \node at (2.5, 2.5) {\Large $\cdots$};

    \draw[arrow] (resampling) -- (tree1_box.north);
    \draw[arrow] (resampling) -- (tree2_box.north);
    \draw[arrow] (resampling) -- (tree3_box.north);

    \node[box, font=\scriptsize, minimum width=2cm] (subsampling) at (5.85 , 1.5) {Feature \\ Subsampling};
    \draw[arrow] (subsampling.north) -- (t3_l);

    \node[box] (combination) at (0, -0.5) {Prediction Aggregation};

    \draw[arrow] (tree1_box.south) -- (combination.north west);
    \draw[arrow] (tree2_box.south) -- (combination.north);
    \draw[arrow] (tree3_box.south) -- (combination.north east);

\end{tikzpicture}
  \caption{Illustration of a random forest.}
  \label{fig:random_forest_workflow}
\end{figure}

This appendix collects the description of the empirical random forest procedure, deferred from \Cref{sec:theoretical_framework}.
A schematic of the random forest algorithm is depicted in \Cref{fig:random_forest_workflow}.
For a more in-depth description of the empirical procedure, see \citet{biau2016random} and \citet{scornet2026}.

\paragraph{Data resampling.}
Trees are built on independent bootstrap samples of the original data.
A bootstrap sample is obtained by randomly drawing \(n\) observations out of the original \(n\) observations with replacement.
\paragraph{Impurity reduction.}
Let \(\mathcal{A}\) denote the set of hyper-rectangular cells included in \([0,1]^{d}\).
For any cell \(A \in \mathcal{A}\) and any split \((j,z) \in \mathcal{C}_{A}\), we denote by \(A_{L}(j,z) = \{\mathbf{x} \in A : x^{(j)} < z\}\) and \(A_{R}(j,z) = \{\mathbf{x} \in A : x^{(j)} \geq z\}\) the two nodes resulting from the split.
Given an impurity criterion \(\operatorname{Imp} \colon \mathcal{A} \to \mathbb{R}_{+}\), the impurity reduction associated with a node \(A\) and a split \((j,z)\) takes the form
\[
  \hat{L}_{A}(j,z) = \operatorname{Imp}(A) - p_{L}\operatorname{Imp}(A_{L}(j,z)) - p_{R}\operatorname{Imp}(A_{R}(j,z)),
\]
where \(p_{L}\) and \(p_{R}\) represent the fraction of observations in \(A\) that fall into \(A_{L}(j,z)\) and \(A_{R}(j,z)\) respectively.
Common impurity measures include empirical variance and mean absolute deviation around the median for regression, and Gini index and entropy for classification.
Impurity criteria are further studied in \citet{louppe2013understanding} and \citet{ishwaran2015effect}.

\paragraph{Stopping criteria.}
The tree's growth is controlled by several stopping criteria.
A common rule is to stop splitting a cell when it contains at most \texttt{nodesize} samples (defaults to 1 for classification and 5 for regression).
The recursive process can also stop if no available split can further reduce the impurity, although this is not activated by default.
Other hyperparameters can also act as stopping rules.
For instance, splitting is prevented if a cell contains fewer than \texttt{min-samples-split} samples (defaults to 2), or if a potential split would result in a leaf node with fewer than \texttt{min-samples-leaf} samples (defaults to 1).
Finally, the overall depth of the tree can be limited by the \texttt{maxdepth} parameter (defaults to \(+\infty\)).

\paragraph{Tree Prediction.}
To predict the output for a query point \(\mathbf{x} \in [0,1]^d\), the tree assigns \(\mathbf{x}\) to a leaf by starting at the root and following the split decisions at each node.
The prediction \(\hat{y}\) is then computed by aggregating the response values of all training data points that fall into that leaf, as illustrated in \Cref{fig:cart_illustration}.
The aggregation is either a majority vote for classification or an average for regression.
We use the latter throughout this paper.

\paragraph{Random Forest prediction.}
\Cref{alg:rf_main} describes the training of a random forest, including the recursive training of each decision tree.
Storing the splits of a tree amounts to storing the partition of the input space defined by its leaves.
The forest therefore needs to be trained only once.
Given a query point \(\mathbf{x} \in [0,1]^d\), each tree predicts the value attached to the leaf containing \(\mathbf{x}\).
The prediction of the forest at \(\mathbf{x}\) is then the aggregation of the tree predictions.

\begin{algorithm}[H]
  \small
  \caption{Random Forest Training}
  \label{alg:rf_main}
  \begin{algorithmic}[1]
    \State \textbf{Input:} Training set $\mathcal{D}_n = \{(\mathbf{x}_1, y_1), \ldots, (\mathbf{x}_n, y_n)\}$, number of trees $M > 0$, $\texttt{mtry} \in \{1,\dots,d\}$ and $\texttt{nodesize} \in \{1,\dots,n\}$.
    \State \textbf{Output:} Trees $T_1, \dots, T_M$.
    \Statex \vspace{-0.4em}
\Statex \makebox[\linewidth]{\hrulefill\ \textsc{Decision Tree training}\ \hrulefill}
    \Function{TrainTree}{$A$}
    \If{$A$ contains at most \texttt{nodesize} samples}
    \State \Return aggregation$\{y : (\mathbf{x},y) \in A\}$. \Comment{majority vote or averaging}
    \Else
    \State Select uniformly without replacement a subset $\mathcal{M}_{\text{try}} \subset \{1, \ldots, d\}$ of cardinality $\texttt{mtry}$.
    \State Find the optimal split $(j^\star, z^\star) \in \argmax_{(j,z) \in \mathcal{C}_A(\mathcal{M}_{\text{try}})} \hat{L}_A(j,z)$.
    \State Split $A$ into sub-cells $A_L = \{(\mathbf{x}, y) \in A \mid \mathbf{x}^{(j^\star)} < z^\star\}$ and $A_R = \{(\mathbf{x}, y) \in A \mid \mathbf{x}^{(j^\star)} \geq z^\star\}$.
    \State Let $T$ be a new node.
    \State $T.\text{split} \leftarrow (j^\star, z^\star)$.
    \State $T.\text{left} \leftarrow \Call{TrainTree}{A_L}$.
    \State $T.\text{right} \leftarrow \Call{TrainTree}{A_R}$.
    \State \Return $T$.
    \EndIf
    \EndFunction
    \Statex \vspace{-0.4em}
\Statex \makebox[\linewidth]{\hrulefill\ \textsc{Forest training}\ \hrulefill}
    \For{$m = 1,\dots, M$}
    \State Select $n$ observations with replacement uniformly in $\mathcal{D}_{n}$.
    \State Let $A_{\text{root}}$ be the root cell containing these observations.
    \State $T_m \leftarrow \Call{TrainTree}{A_{\text{root}}}$.
    \EndFor
    \State \Return $(T_1, \dots, T_M)$.
  \end{algorithmic}
\end{algorithm}

\paragraph{Random forest hyperparameters.}
Beyond structural modifications, Breiman's original design is itself adaptive through the tuning of its hyperparameters.
The number of trees \(M\) is a straightforward parameter to tune.
It is well-established that a large \(M\) does not cause the model to overfit \citep{breiman2001random}, so its value is typically set as high as computational resources and training time constraints allow.
The complexity of the trees in the forest, in terms of depth and number of splits, is controlled by the same stopping criteria as for CART, such as \texttt{nodesize}, \texttt{maxdepth}, \texttt{min-samples-split} or \texttt{min-samples-leaf}.
When these hyperparameters are set for the random forest, they are inherited by all trees in the ensemble.

\clearpage
\section{Additional Simulations}\label{app:simulations}

\subsection{Markov Chain Simulations}

\begin{figure}[htbp]
  \centering
  \includegraphics[width=\linewidth]{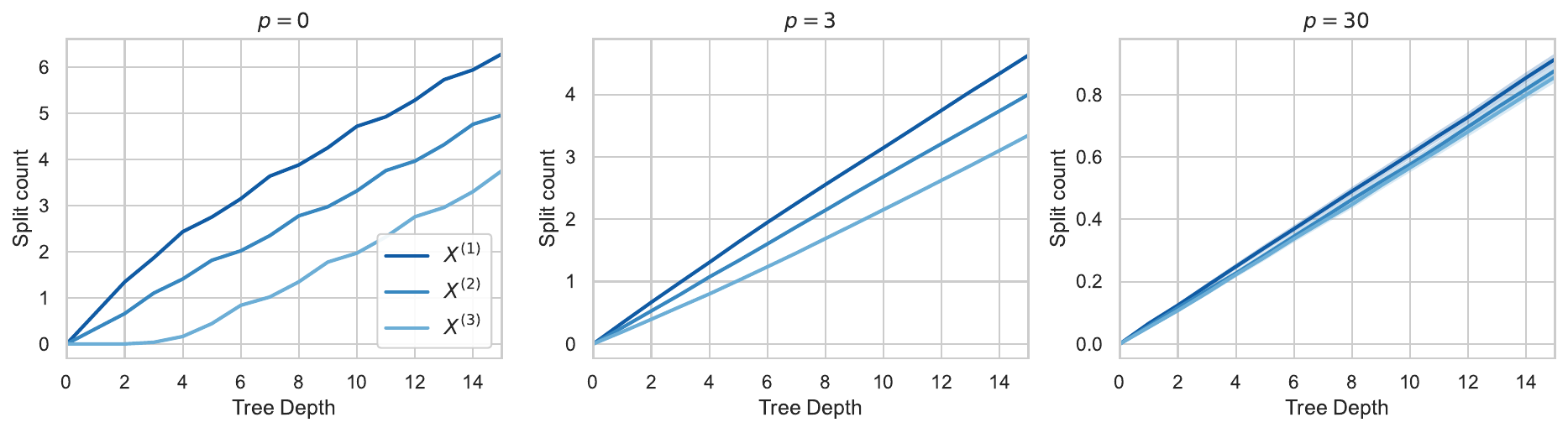}
  \caption{A comparison of the number of cuts \(G_{(k,0)}\) defined as in \Cref{def:noisy_tree_complexity} for signal features in a noisy CART \(\mathcal{T}^p\) with \(\texttt{mtry}=2\) and varying levels of \(p\).}
  \label{fig:markov_p_comparison}
\end{figure}

\begin{figure}[htbp]
  \centering
  \includegraphics[width=\linewidth]{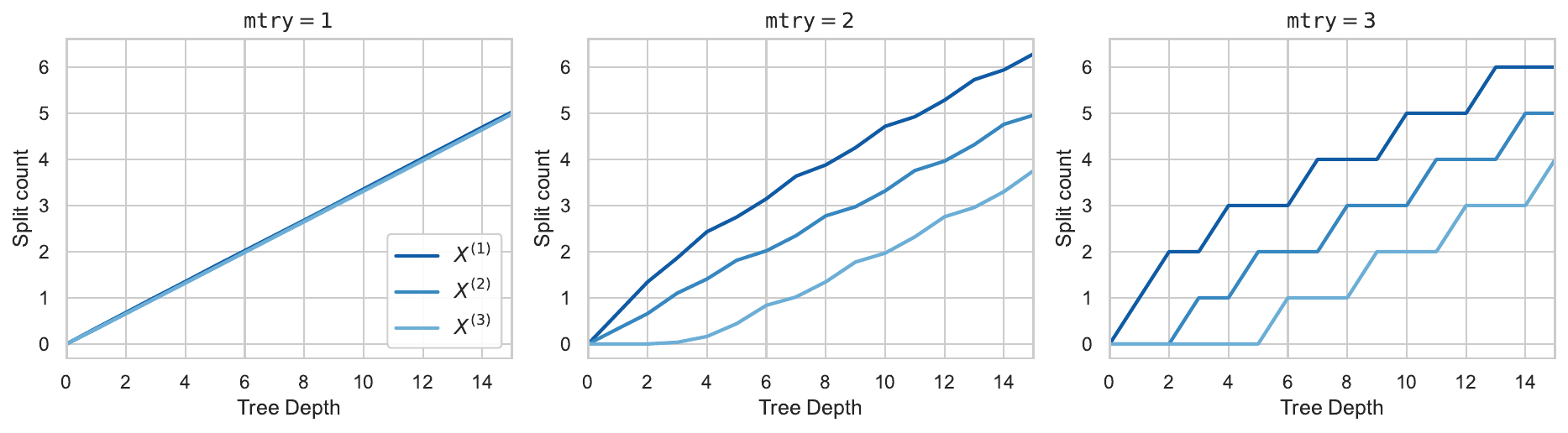}
  \caption{A comparison of the number of cuts \(G_{(k,0)}\) defined as in \Cref{def:noisy_tree_complexity} for signal features in a signal-only CART \(\mathcal{T}^0\) with varying levels of \(\texttt{mtry}\).}
  \label{fig:markov_mtry_comparison}
\end{figure}

An implementation of the Markov chain of \Cref{thm:markov_chain} is available at \url{https://github.com/fsoonaye/noisy-rf}.
Markov chain simulations are averaged over \(10\,000\) runs and accompanied by 95\% confidence intervals computed using the standard error of the mean.
\Cref{fig:markov_p_comparison} displays the evolution of \(G_{(k,0)}\) across tree depth for \(p \in \{0,3,30\}\) and \(\texttt{mtry}=2\).
\Cref{fig:markov_mtry_comparison} displays the same evolution for \(p=0\) and \(\texttt{mtry} \in \{1,2,3\}\).

Both figures use the toy model \eqref{eq:linear_model_exp} of \Cref{subsec:sim_toy}, with \(d=3\) and \(\alpha = (-81, 31, 14)\).
The transition kernel \(P\) of \Cref{thm:markov_chain} does not depend on the node, so every branch gives the same curves as the leftmost branch \((k,0)\).

\Cref{fig:markov_mtry_comparison} shows how \(\texttt{mtry}\) shapes the competition between signal features in a signal-only CART.
With \(\texttt{mtry}=1\), a single feature is eligible at each node, and it is split whatever its coefficient.
Each split count then follows a \(\operatorname{Bin}(k, 1/3)\) distribution, and the three curves coincide with the line \(k/3\).
With \(\texttt{mtry}=3\), every feature is eligible at each node, and \Cref{lem:CART_indicators} makes the split at each node deterministic.
The split counts thus follow a staircase, and the count of \(X^{(3)}\) stays at zero up to depth \(K^\star_3 = 5\), as predicted by \Cref{thm:mdi_signal_only_tree_mtry}.
Beyond this depth, the three staircases rise by one split every three levels, and the gaps between them stay constant, as set by the thresholds \(\phi_{12}\) and \(\phi_{23}\) of \eqref{eq:thresholds}.
The case \(\texttt{mtry}=2\) lies in between.
The count of \(X^{(3)}\) stays at zero up to depth \(K^\star_2 = 2\), and the random draw of the eligible pair smooths the staircase into increasing curves with the same ordering.
Hence, a larger \(\texttt{mtry}\) delays the first split on the weakest feature and strengthens the masking effect.

\Cref{fig:markov_p_comparison} shows the effect of noise features for \(\texttt{mtry}=2\).
The vertical scales differ across panels, because noise splits take up a growing share of the nodes.
By \Cref{prop:noisy_tree_complexity}, the number of signal splits along a branch follows a \(\operatorname{Bin}(k, 1-\gamma_\emptyset)\) distribution, with \(\gamma_\emptyset = 0\), \(1/5\) and \(435/528 \approx 0.82\) for \(p = 0\), \(3\) and \(30\).
At depth \(15\), the three split counts therefore add up to about \(15\), \(12\) and \(2.6\).
With \(p=3\), \(X^{(3)}\) can be drawn alongside a noise feature, so it is split from the root onward, and all three counts grow almost linearly.
With \(p=30\), the three curves nearly coincide, although the ordering \(X^{(1)}, X^{(2)}, X^{(3)}\) is preserved.

This convergence follows from the two probabilities in \Cref{thm:bounds}.
At each node, a signal feature \(X^{(j)}\) is split with probability at least \(\gamma_1\), which is the probability that it is drawn with \(\texttt{mtry}-1\) noise features only, and at most \(\gamma\), which is the probability that it is drawn.
Hence, \(k\gamma_1 \leq \mathbb{E}[G^j_{(k,0)}] \leq k\gamma\) for all \(k \geq 0\).
At depth \(15\), this interval is \([3, 5]\) for \(p=3\) and \([0.85, 0.91]\) for \(p=30\), and it contains all the curves of \Cref{fig:markov_p_comparison}.
As \(p\) grows, \(\gamma_1/\gamma\) tends to \(1\), and the split counts of all signal features grow at the same linear rate.
This is the mechanism behind the linear and feature-independent rescaled MDI curves of \Cref{fig:mdi_comparison}.

\subsection{Synthetic Models}\label{app:synthetic_models}

\Cref{tab:synthetic_models} lists all the regression functions of the synthetic study of \Cref{subsec:sim_beyond}.
Model \texttt{linear} is the one of \citet{mentch2022getting}, and models \texttt{model1} to \texttt{model7} are taken from \citet{biau2016cobra}.
Except for \texttt{linear} and \texttt{model0}, each model is run twice, with i.i.d.\ \(\mathcal{U}([-1,1])\) features and with \(\mathcal{N}(0,\Sigma)\) features, where \(\Sigma_{ij} = 0.35^{\lvert i-j \rvert}\).
Models \texttt{model2} and \texttt{model7} with uniform features are \Cref{model:sim_interactions,model:sim_mixed} of the main text.

\begin{table}[htbp]
  \centering
  \small
  \begin{tabular}{lcll}
    \toprule
    Model & \(d\) & \(f(\mathbf{X})\) & Features \\
    \midrule
    \texttt{linear} & 5  & \(X^{(1)} + X^{(2)} + X^{(3)} + X^{(4)} + X^{(5)}\) & \(\mathcal{N}(0,\Sigma)\) \\
    \texttt{model0} & 5  & \(13X^{(1)} + 11X^{(2)} + 7X^{(3)} + 5X^{(4)} + 3X^{(5)}\) & \(\mathcal{U}([0,1])\) \\
    \texttt{model1} & 2  & \((X^{(1)})^2 + e^{-(X^{(2)})^2}\) & \(\mathcal{U}([-1,1])\), \(\mathcal{N}(0,\Sigma)\) \\
    \texttt{model2} & 8  & \(X^{(1)}X^{(2)} + (X^{(3)})^2 - X^{(4)}X^{(6)} + X^{(7)}X^{(8)} - (X^{(5)})^2\) & \(\mathcal{U}([-1,1])\), \(\mathcal{N}(0,\Sigma)\) \\
    \texttt{model3} & 4  & \(-\sin(2X^{(1)}) + (X^{(2)})^2 + X^{(3)} - e^{-X^{(4)}}\) & \(\mathcal{U}([-1,1])\), \(\mathcal{N}(0,\Sigma)\) \\
    \texttt{model4} & 4  & \(X^{(1)} + (2X^{(2)} - 1)^2 + \frac{\sin(2\pi X^{(3)})}{2 - \sin(2\pi X^{(3)})} + \sin(2\pi X^{(4)})\) & \(\mathcal{U}([-1,1])\), \(\mathcal{N}(0,\Sigma)\) \\
    &    & \(\quad + 2\cos(2\pi X^{(4)}) + 3\sin^2(2\pi X^{(4)}) + 4\cos^2(2\pi X^{(4)})\) & \\
    \texttt{model5} & 7  & \(\ind{X^{(1)} > 0} + (X^{(2)})^3 + e^{-(X^{(2)})^2}\) & \(\mathcal{U}([-1,1])\), \(\mathcal{N}(0,\Sigma)\) \\
    &    & \(\quad + \ind{X^{(3)} + X^{(4)} - X^{(5)} - X^{(6)} > 1 + X^{(7)}}\) & \\
    \texttt{model6} & 10 & \(\sum_{j=1}^{10} \ind{(X^{(j)})^3 < 0} - \ind{Z > 1.25}\), \(Z \sim \mathcal{N}(0,1)\) & \(\mathcal{U}([-1,1])\), \(\mathcal{N}(0,\Sigma)\) \\
    \texttt{model7} & 6  & \((X^{(1)})^2 + (X^{(2)})^2 X^{(3)} e^{-\lvert X^{(4)} \rvert} + X^{(5)} - X^{(6)}\) & \(\mathcal{U}([-1,1])\), \(\mathcal{N}(0,\Sigma)\) \\
    \bottomrule
  \end{tabular}
  \caption{Summary of the synthetic regression models. The covariance matrix is defined by \(\Sigma_{ij} = 0.35^{\lvert i-j \rvert}\). Models with two feature distributions are run once with each.}
  \label{tab:synthetic_models}
\end{table}

\subsection{Complete Results for \Cref{subsec:sim_beyond}}

\begin{figure}[htbp]
  \centering
  \includegraphics[width=0.75\textwidth,trim={0 2156bp 0 0},clip]{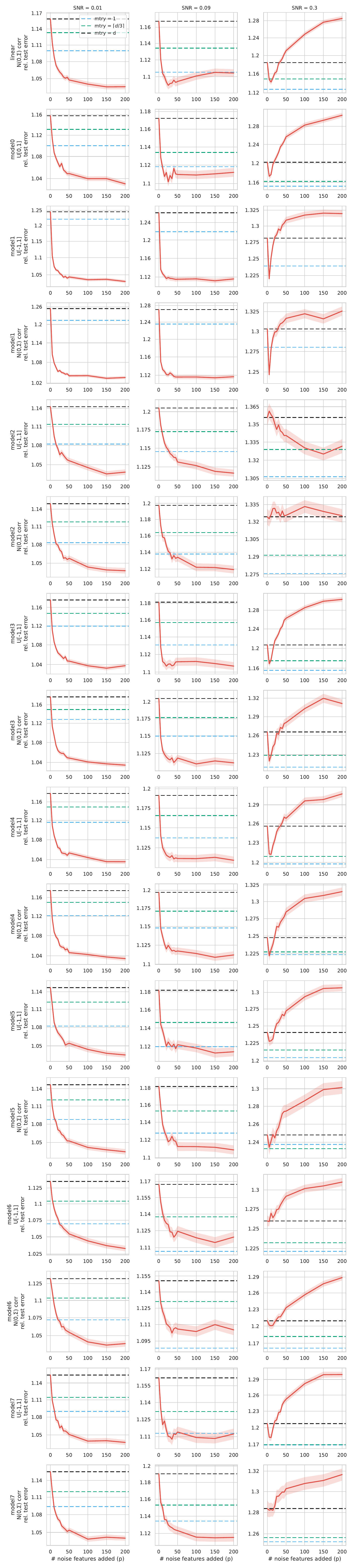}
  \caption{Relative test error of random forests with \(\texttt{mtry} = d\) on all synthetic models of \Cref{tab:synthetic_models} (first part) with varying numbers of added noise features \(p\). Each column corresponds to an SNR level.}
  \label{fig:beyond_synthetic_full_1}
\end{figure}

\begin{figure}[htbp]
  \centering
  \includegraphics[width=0.75\textwidth,trim={0 1089bp 0 1300bp},clip]{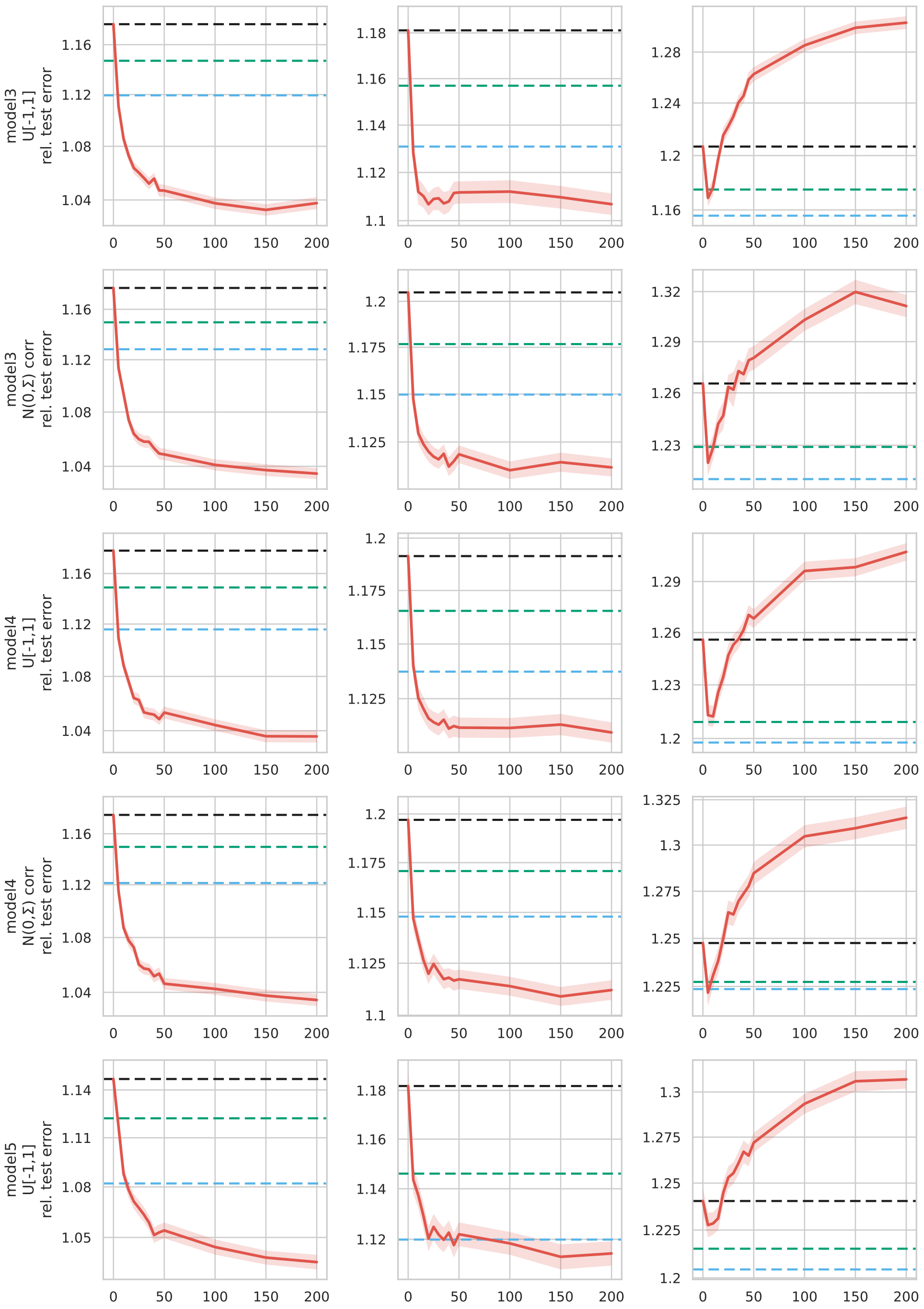}
  \caption{Relative test error of random forests with \(\texttt{mtry} = d\) on all synthetic models of \Cref{tab:synthetic_models} (second part) with varying numbers of added noise features \(p\). Each column corresponds to an SNR level.}
  \label{fig:beyond_synthetic_full_2}
\end{figure}

\begin{figure}[htbp]
  \centering
  \includegraphics[width=0.75\textwidth,trim={0 0 0 2367bp},clip]{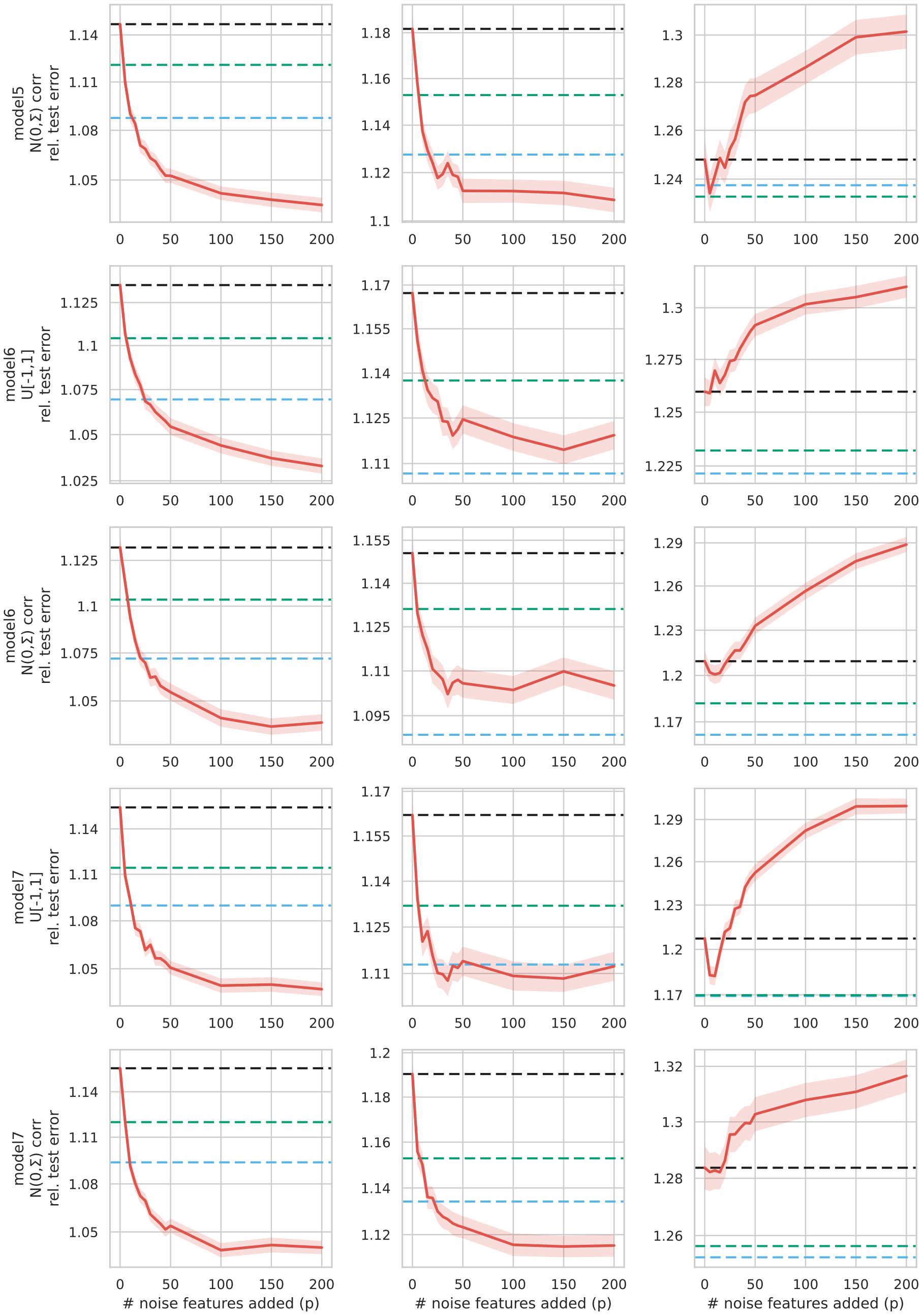}
  \caption{Relative test error of random forests with \(\texttt{mtry} = d\) on all synthetic models of \Cref{tab:synthetic_models} (third part) with varying numbers of added noise features \(p\). Each column corresponds to an SNR level.}
  \label{fig:beyond_synthetic_full_3}
\end{figure}

\Cref{fig:beyond_synthetic_full_1,fig:beyond_synthetic_full_2,fig:beyond_synthetic_full_3} extend \Cref{fig:beyond_synthetic} to all the synthetic models of \Cref{tab:synthetic_models} and to the SNR values \(\{0.01, 0.09, 0.30\}\).

\clearpage
\bibliographystyle{plainnat}
\bibliography{references}
\end{document}